\pdfoutput=1
\RequirePackage{fix-cm}
\documentclass{article}

\usepackage[preprint]{icml2027}

\usepackage{amsmath,amssymb,amsthm,mathtools}
\usepackage{graphicx}
\usepackage{booktabs}
\usepackage{multirow}
\usepackage{array}
\usepackage{tabularx}
\newcolumntype{L}{>{\raggedright\arraybackslash}X}
\usepackage{enumitem}
\usepackage{placeins}
\usepackage{microtype}
\usepackage[table]{xcolor}
\definecolor{tblhead}{HTML}{F1F5F9}
\definecolor{tblnote}{HTML}{4A5568}
\definecolor{promptbg}{HTML}{F7F9FB}
\definecolor{promptbd}{HTML}{CBD5E1}
\definecolor{goodcol}{HTML}{246A68}
\definecolor{badcol}{HTML}{B3502D}
\newcommand{\na}{\textcolor{black!28}{\textendash}}
\newcommand{\tblnote}[1]{\par\vspace{3pt}\raggedright\footnotesize\textcolor{tblnote}{#1}\par}
\newcommand{\Pass}{\textcolor{goodcol}{\textbf{Pass}}}
\newcommand{\Fail}{\textcolor{badcol}{\textbf{Fail}}}
\usepackage{hyperref}

\hypersetup{
  colorlinks=true,
  linkcolor=blue!55!black,
  citecolor=blue!55!black,
  urlcolor=blue!55!black
}

\newcommand{\R}{\mathbb{R}}
\newcommand{\E}{\mathbb{E}}
\newcommand{\Var}{\mathrm{Var}}
\newcommand{\MSE}{\mathrm{MSE}}
\newcommand{\CRPS}{\mathrm{CRPS}}

\newcommand{\Gin}{G_{\mathrm{in}}}
\newcommand{\Wctx}{W_{\mathrm{ctx}}}
\newcommand{\Wmem}{W_{\mathrm{mem}}}
\newcommand{\Weff}{W_{\mathrm{eff}}}
\newcommand{\Vexact}{V_{\mathrm{exact}}}
\newcommand{\KL}{\mathrm{KL}}
\newcommand{\Rec}{\mathrm{Rec}}
\newtheorem{proposition}{Proposition}

\renewcommand{\topfraction}{0.99}
\renewcommand{\bottomfraction}{0.99}
\renewcommand{\textfraction}{0.01}
\icmltitlerunning{Emergent Effective Physics Inside Frozen Neural World Models}

\begin{document}

\twocolumn[
\icmltitle{Emergent Effective Physics Inside Frozen Neural World Models}

\icmlsetsymbol{equal}{*}

\begin{icmlauthorlist}
\icmlauthor{Teng Cao}{equal,aiml,hessian,cs}
\icmlauthor{Yu Deng}{equal,aiml,hessian,cs}
\icmlauthor{Kristian Kersting}{aiml,hessian,cs,dfki,cogsci}
\end{icmlauthorlist}

\icmlaffiliation{aiml}{Artificial Intelligence and Machine Learning Lab, Technical University of Darmstadt, Germany}
\icmlaffiliation{hessian}{Hessian Center for Artificial Intelligence (hessian.AI), Germany}
\icmlaffiliation{cs}{Department of Computer Science, Technical University of Darmstadt, Germany}
\icmlaffiliation{dfki}{German Research Center for Artificial Intelligence (DFKI), Germany}
\icmlaffiliation{cogsci}{Centre for Cognitive Science, Technical University of Darmstadt, Germany}

\icmlcorrespondingauthor{Teng Cao}{teng.cao@tu-darmstadt.de}
\icmlcorrespondingauthor{Yu Deng}{yu.deng@tu-darmstadt.de}

\icmlkeywords{World Models, Emergent Physics, Uncertainty Calibration, Spacetime Locality, Autonomous Scientific Discovery, DreamerV3, DIAMOND}

\vskip 0.3in
]

\printAffiliationsAndNotice{\icmlEqualContribution}

\begin{abstract}
If an AI scientist lived inside a frozen world model, what physics would it discover---and could it tell when the simulator was lying? We embed blind LLM scientists inside frozen recurrent, Transformer, and diffusion world models, pairing an exact physical laboratory with pretrained Atari benchmarks. \emph{We show that a world model's engineering choices silently become the laws of physics inside its simulated universe---governing memory, uncertainty, and locality.} First, finite memory imposes a sharp precision floor, whereas stateless sliding windows carry evicted history through generated pixels with a phase lag. Second, imbalanced losses and unscaled diffusion samplers create \emph{silent calibration illusions} that appear accurate inside yet collapse in reality; balancing training losses, or rescaling the sampler without retraining, rescues scientific transfer whenever uncertainty is learned. Third, global mixing breaks locality by leaking faster-than-cone signals that persist under scaling, whereas sparse factorized conduits suppress early leakage, learn physical wave speed from pixels, and let frozen gate swaps causally rewrite the speed of light. Visual realism is not enough: trustworthy world models must be audited for the physics they invent.
\end{abstract}

\section{Introduction}
\label{sec:intro}

\textbf{A frozen neural world model is more than a pixel predictor: it is a self-contained universe governed by its own emergent physics.} Modern simulators---spanning recurrent state-space models like DreamerV3 \citep{hafner2025dreamerv3}, sliding-window Transformers like IRIS and Genie \citep{micheli2023iris,bruce2024genie}, and pixel-diffusion engines like DIAMOND \citep{alonso2024diamond}---increasingly serve as virtual laboratories for planning and discovery. Each model learns from partial, noisy views of physical reality---the \emph{upper world}. Once frozen, however, its open-loop rollouts generate a stochastic \emph{lower world} that need not inherit the same physics. Standard metrics such as FVD or one-step MSE miss these fractures: they cannot tell if a simulator distorts past memory, masks risk behind false confidence, or breaks the physical speed limit.

\textbf{Separating physical fidelity from architectural artifacts requires a ``hydrogen-atom'' laboratory with exact ground truth.} On natural videos, true conditional uncertainty and long-range causal boundaries are intractable, blurring limited memory, miscalibration, and spurious coupling together. We therefore build a deterministic nearest-neighbor oscillator chain in linear and strongly nonlinear quartic (Duffing) regimes. World models observe it only through noisy $64\times 64$ grayscale videos of one site or two separated sites, leaving all intervening oscillators hidden. This controlled upper world supplies exact Kalman filtering on the linear chain, localized ensemble Kalman references on Duffing dynamics, and a Lieb--Robinson effective propagation cone between distant sites.

\textbf{Embedding blind scientists inside frozen worlds turns architectural choices into testable scientific laws.} Alongside our external Bayesian rulers, we place autonomous LLM scientists and non-LLM statistical baselines inside frozen simulators with zero hints about oscillators, Hamiltonians, or world models. Each agent actively designs interventions, writes a predictive theory from raw trajectories, and is scored both within its native simulator and upon transfer to reality. Across five paradigms (GRU-RSSMs, RoPE Transformers, DreamerV3, DIAMOND, and factorized sparse-delay models) and $26$ pretrained Atari~100k games, we examine each simulator through a unified predictive-filter lens: how it \emph{retains} history, \emph{represents} uncertainty, and \emph{transmits} spatial signals. This lens reveals three laws (Figure~\ref{fig:overview}):

\begin{figure*}[t]
  \centering
  \includegraphics[width=\textwidth]{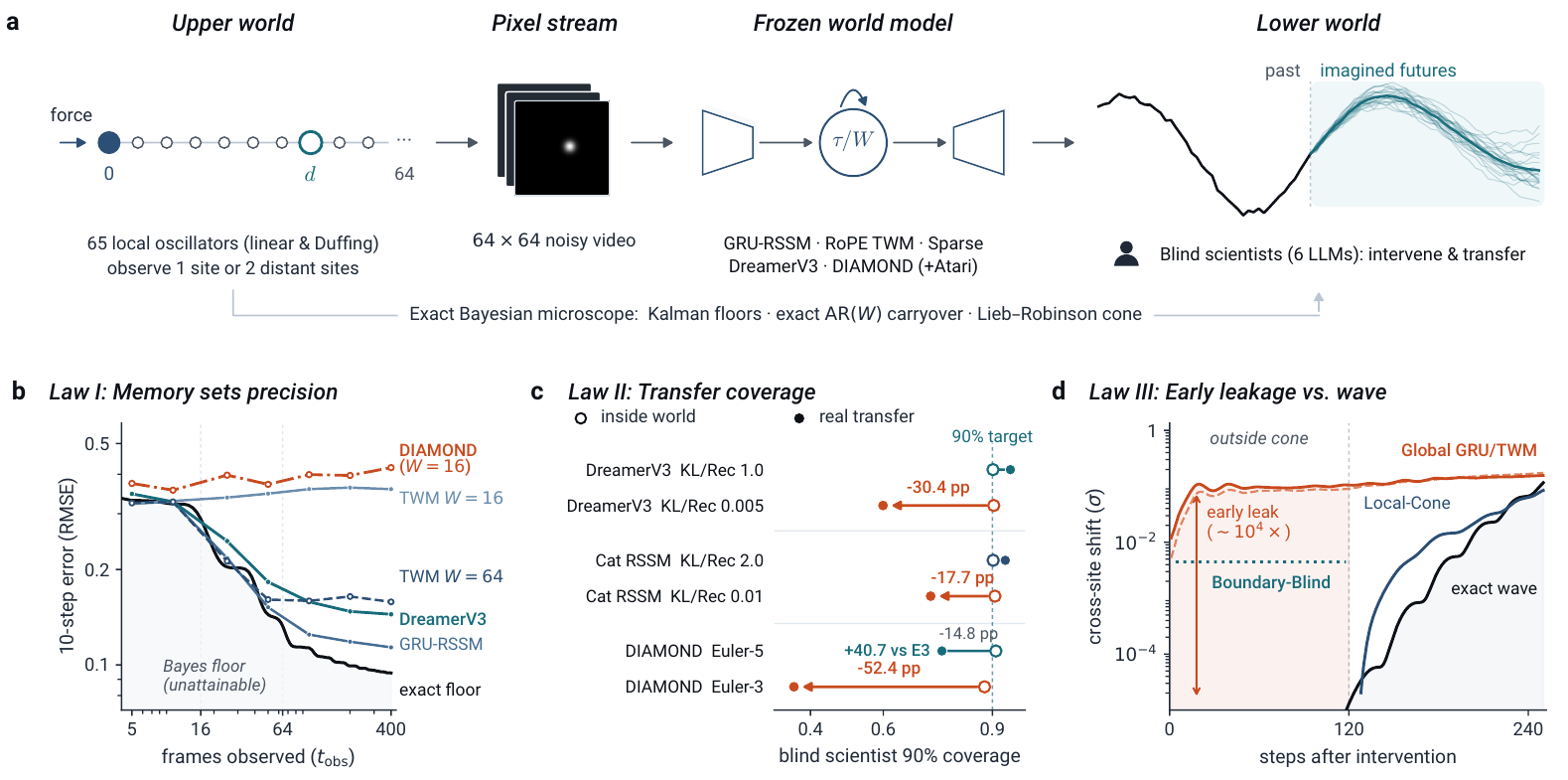}
  \vspace{-6pt}
  \caption{\textbf{The hydrogen-atom microscope shows how a world model's architecture and inference rules write its effective physics.}
  \textbf{a}, Local $65$-oscillator chains observed only through noisy single- or two-site videos enable exact Bayesian and blind-scientist audits across five paradigms plus $26$ Atari~100k models.
  \textbf{b}, \emph{Law~I:} every paradigm is bounded by the exact Kalman floor, with error governed by retained history.
  \textbf{c}, \emph{Law~II:} underdispersed worlds look $\approx 90\%$ calibrated inside ($\circ$) yet collapse on transfer ($\bullet$); tuning loss balance or sampler noise restores transfer.
  \textbf{d}, \emph{Law~III:} global mixing leaks early signals outside the cone, whereas factorized conduits suppress leakage (dotted: \texttt{Boundary-Blind} early RMS, also matching exact waves at slope $0.66$--$1.02$) and preserve the wave (blue: \texttt{Local-Cone}) at $d=16$ ($s0$).}
  \label{fig:overview}
  \vspace{-6pt}
\end{figure*}

\begin{enumerate}[leftmargin=1.25em,itemsep=2pt,topsep=3pt]
  \item \textbf{Law I: Finite memory sets a precision floor, while sliding windows carry history through pixels.} A memory law predicts recurrent error across an $8\times$ noise range and bounds blind scientists, while sliding windows carry history through generated frames on oscillators (with a phase lag) and Atari.
  \item \textbf{Law II: Loss balance and sampler noise govern silent calibration illusions.} Underdispersed worlds look calibrated inside yet collapse on transfer; $\KL/\Rec$ toggles this in DreamerV3 and categorical RSSMs, while rescaling DIAMOND's sampler rescues oscillators and lifts coverage on all $26$ Atari games.
  \item \textbf{Law III: Global mixing breaks locality, whereas sparse conduits learn wave speed.} Global latent mixing leaks faster-than-cone signals across architectures, DreamerV3, DIAMOND, and massive data and compute scaling. Factorized sparse-delay conduits suppress early leakage and learn physical wave speed from pixels. Swapping only the frozen conduit gates causally reverses the speed of light discovered by blind scientists.
\end{enumerate}

\textbf{These laws share a single theoretical root and carry direct consequences for control.} Formally, all three follow from the multi-step predictive filter induced by a frozen simulator, summarized in three closed-form propositions (Appendix~\ref{app:theory}). Practically, Law~II underdispersion drives severe safety failures in risk-sensitive planning while Law~III leakage triggers wasted faster-than-cone actuation, and both are rescued by the same switches (Appendix~\ref{app:control}).

\section{Experimental Microscope}
\label{sec:setup}

\textbf{Our upper worlds pair an exactly solvable chain with a nonlinear stress test.} Consider a one-dimensional chain of $65$ coupled oscillators governed by the Hamiltonian
\begin{equation}
  H = \sum_{i=0}^{64}\!\frac{p_i^2}{2m} + \frac{k_{\mathrm{on}}}{2}\!\sum_{i=0}^{64}\!q_i^2 + \frac{k_{\mathrm{cp}}}{2}\!\sum_{i=0}^{63}\!(q_{i+1}\!-\!q_i)^2 - \!\sum_{a}\!u_t^{(a)} q_{i_a},
  \label{eq:ham_lin}
\end{equation}
where each site interacts only with its immediate neighbors (exact parameters in Appendix~\ref{app:math}). Crucially, a world model never sees the full chain. It receives only noisy grayscale videos of one site (or two distant sites, Alice and Bob) while every oscillator in between stays hidden. Those unseen sites act as a hidden environment, turning deterministic physics into a genuine partial-observation problem.

\begin{figure*}[t]
  \centering
  \includegraphics[width=\textwidth]{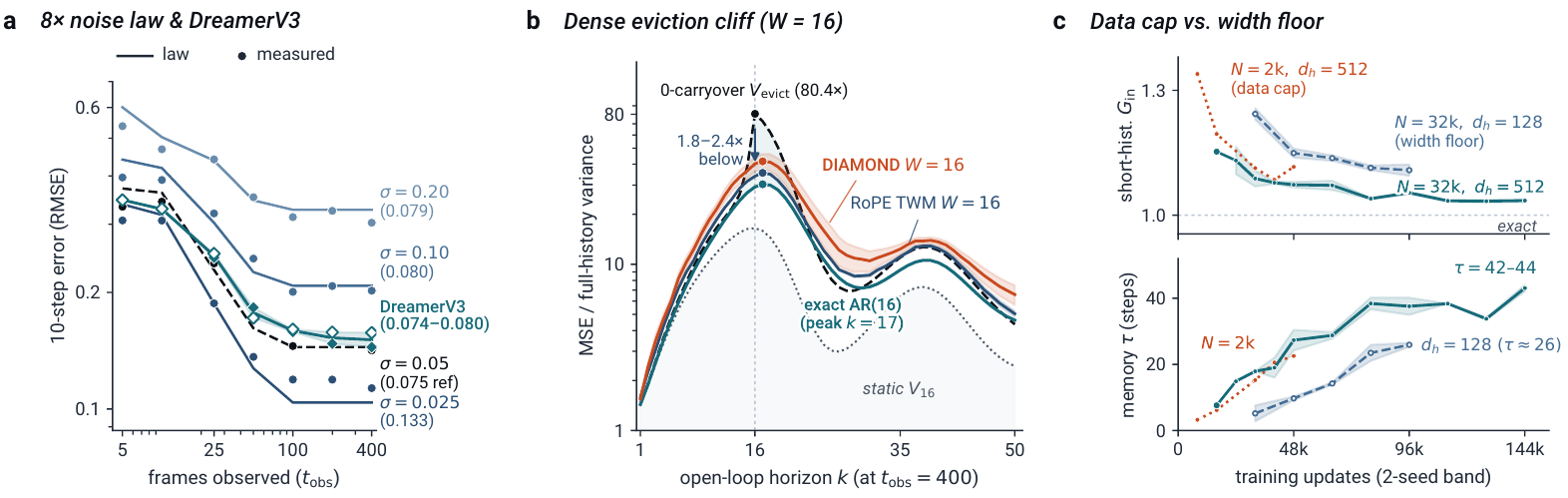}
  \vspace{-6pt}
  \caption{\textbf{Law~I: Finite memory bounds recurrent precision, while sliding windows carry evicted history with an autoregressive phase lag.}
  \textbf{a}, \emph{Predictive memory law:} calibrated at one noise level ($\sigma=0.05$, dashed), the GRU law predicts an $8\times$ noise sweep without refitting, and DreamerV3 (two seeds) tracks the same floor (log-RMS in parentheses).
  \textbf{b}, \emph{Eviction cliff shows pixel carryover:} at $W=16, t_{\rm obs}=400$, zero-carryover eviction separates from exact $\mathrm{AR}(16)$ by $2.75\times$ at $k=16$; RoPE Transformer and DIAMOND (two-seed means and bands) break below eviction yet peak with $\mathrm{AR}(16)$ at $k=17$.
  \textbf{c}, \emph{Two resource ceilings:} scarce data imposes a data cap ($\Gin$, top) while narrow width imposes a width floor ($\tau$, bottom); scaling both approaches exact Bayes.}
  \label{fig:law1}
  \vspace{-4pt}
\end{figure*}

\textbf{This simple system gives us two exact rulers that natural videos lack.} First, because the linear chain is exactly solvable, Kalman filtering \citep{kalman1960new} gives the exact Bayes lower bound for any observation history and closed-form finite-memory references. Second, because forces act only between nearest neighbors, continuous-time lattice dynamics obey an effective causal speed limit, known as a Lieb--Robinson propagation cone \citep{lieb1972finite}: nudging Alice leaves Bob effectively unaffected ($\le 3.4\times 10^{-6}\sigma$ across lags $1$--$120$) before a slow traveling wave arrives. To test beyond linear physics, we add a strongly nonlinear quartic Duffing chain where linear filtering breaks down by over an order of magnitude (Appendix Table~\ref{tab:app_nl}).

\textbf{We freeze and audit five pixel-trained world-model paradigms, spanning controlled architectures and two official codebases.} Every model trains strictly on raw noisy video frames and actions before being frozen for controlled auditing (full details in Appendix~\ref{app:impl}):
\begin{itemize}[leftmargin=1.25em,itemsep=0.2pt,topsep=0.5pt]
  \item \textbf{Recurrent GRU-RSSMs:} Continuous Gaussian and discrete-categorical state-space models, varied across model width, training data scale, and loss balance.
  \item \textbf{RoPE Sliding-Window Transformers:} Stateless causal Transformers \citep{su2024roformer} operating over a fixed frame window with no recurrent memory.
  \item \textbf{Official DreamerV3:} The Nature~2025 JAX codebase \citep{hafner2025dreamerv3}, tested across single-site loss balances and the two-site world.
  \item \textbf{Official DIAMOND:} The NeurIPS~2024 pixel-diffusion model \citep{alonso2024diamond}, probed across zero-retraining ODE samplers \citep{karras2022elucidating}, the two-site locality world, and all $26$ pretrained Atari~100k models against real Atari~2600.
  \item \textbf{Factorized \& Boundary-Blind Two-Site Models:} Strict architectural controls (\texttt{Split} and \texttt{Local-Cone}) contrasted against \texttt{Boundary-Blind}, which gives each site a private encoder connected only through eight symmetric delay channels with sparse gates and \emph{zero} knowledge of the true speed limit.
\end{itemize}

\textbf{We unify all three laws through the induced predictive filter and audit it with Bayesian rulers and blind scientists.} Formally, any frozen simulator induces a multi-step predictive filter $p_\theta(y_{t+1:t+K}\mid y_{1:t}, a_{1:t+K-1})$ whose temporal conditioning, dispersion operator, and spatial mixing topology directly govern precision floors, transfer calibration, and effective locality (Propositions~\ref{prop:carryover}--\ref{prop:bath}, Appendix~\ref{app:theory}). Externally, we audit linear forecasts against exact Kalman references, Duffing dynamics against a localized EnKF, two-site propagation via paired interventions, and Atari checkpoints against the Atari~2600 emulator. Internally, sandboxed blind LLM scientists work alongside non-LLM Ridge and sparse-FDR baselines: each agent designs paired interventions under a fixed budget and submits executable prediction code scored on unseen episodes. Unlike fixed Ridge or FDR baselines, zero-hint agents probe without pre-specified impulse amplitudes or lag cutoffs, fit arbitrary nonlinear theories (ruling out linear misspecification), and directly test how autonomous AI scientists behave inside frozen simulators. Zero-hint trials remain separate from windowed probes ($1$--$120$ vs.\ $121$--$250$) across six models (\texttt{gpt-5.3-codex}, \texttt{gpt-5.6-sol}, \texttt{gpt-6-astra}, \texttt{claude-opus-5-5}, \texttt{Qwen4-35B-A3B}, \texttt{DeepSeek-V4.1-Flash}; full preregistered protocol in Appendix~\ref{app:prereg}).

\section{Law I: Information Floors and Open-Loop Context Eviction}
\label{sec:law1}

\textbf{Every recurrent world model lives under a finite-memory precision floor fixed by how much history it retains.} Because the hidden oscillators continually feed past motion back into the observed site, optimal forecasting improves steadily as more observations accumulate. A frozen recurrent simulator, however, holds only a finite effective memory. Across history lengths $t_{\mathrm{obs}}$ and forecast horizons $k$, its error therefore factorizes as
\begin{equation}
  \MSE_{\mathrm{model}}(t_{\mathrm{obs}}, k) \approx \bigl(1 + \varepsilon_k\bigr)\,\Vexact\bigl(t_{\mathrm{obs}}, k \mid \mathrm{info}\bigr),
  \label{eq:info_law}
\end{equation}
where $\Vexact$ is the exact Kalman variance under an exponentially fading memory $\tau$ (or window $W$), $\varepsilon_k$ captures horizon-specific excess error, and the full-history Bayes variance $V_{\rm full}$ bounds expected MSE. To test whether Eq.~\eqref{eq:info_law} is predictive, we calibrate it on a $\sigma=0.05$ GRU and extrapolate with zero refitting to separately trained GRUs across an $8\times$ noise range: GRU errors match the prediction within $8$--$13\%$ log-RMS, with $0/140$ cells breaching $V_{\rm full}$ (Figure~\ref{fig:law1}a, Appendix Table~\ref{tab:app_noise}). DreamerV3 obeys the same law within $8\%$ log-RMS, never beating the exact Kalman floor ($0/70$).

\textbf{Scaling data and capacity uncovers two separate ceilings behind that floor: a data cap and a width floor.} To diagnose what keeps recurrent simulators above $V_{\rm full}$, we separate the short-history MSE-to-Kalman ratio ($\Gin$) from exponential-fade memory ($\tau$; Figure~\ref{fig:law1}c, Appendix Table~\ref{tab:app_scale}). This decomposition shows that training resources do not act as a single knob: when training data is scarce, even a wide network hits an overfitting data cap (opening a train--test gap), whereas when data is abundant, a narrow hidden state stalls at a capacity-limited width floor even with zero overfitting. Only scaling data, updates, and width together drives error near the exact bound ($\Gin\approx 1.03$), extending memory past $40$ frames.

\textbf{Stateless sliding windows break naive context eviction by carrying history inside their own generated pixels.} Recurrent models store the past in a hidden state, raising a natural question: what happens in a sliding-window simulator (RoPE Transformer or DIAMOND) with no recurrent state at all? During open-loop rollout, each generated frame evicts one real frame, leaving a clamped effective history of
\begin{equation}
  \Weff(k) = \max\bigl(1,\; \min(t_{\mathrm{obs}},\, \Wctx - k + 1)\bigr)
  \label{eq:eviction}
\end{equation}
real observations (clamped at $1$ once $k>\Wctx$ so the zero-carryover reference $V_{\mathrm{evict}}$ retains the final real frame). If generated frames forget evicted history, error follows $V_{\mathrm{evict}}$ (Eq.~\eqref{eq:eviction}); if they pass history forward step by step, error tracks recursive $\mathrm{AR}(\Wctx)$. Resolving $k=1,\ldots,50$ at $\Wctx=16$ splits these curves by $2.75\times$ at $k=16$, just before the last real frame exits (a coarse grid misses this peak; Figure~\ref{fig:law1}b, Appendix Table~\ref{tab:app_evict}). All four Transformer and DIAMOND checkpoints fall cleanly below $V_{\mathrm{evict}}$ at $k=16$, peak one step later with $\mathrm{AR}(16)$ at $k=17$, and never surpass the exact $\mathrm{AR}(16)$ floor at any horizon.

\begin{figure}[t]
  \centering
  \includegraphics[width=\columnwidth]{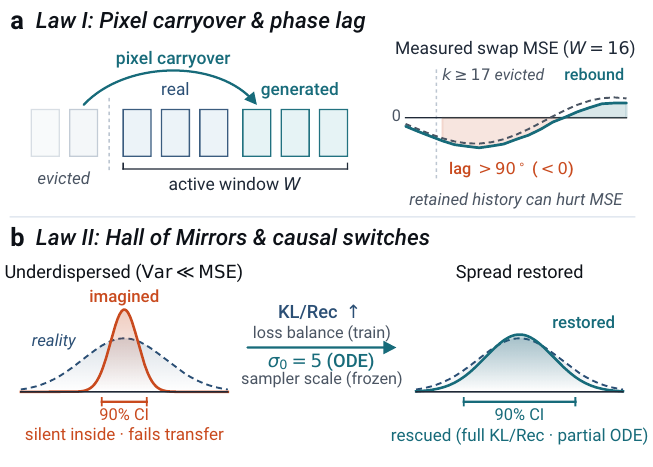}
  \vspace{-6pt}
  \caption{\textbf{Mechanistic origin of Laws~I and~II.}
  \textbf{a}, \emph{Law~I carryover:} generated pixels carry evicted history forward; measured $W{=}16$ swap MSE (dashed $\mathrm{AR}(16)$, solid TWM) dips negative ($k{=}17$--$24$) before rebounding ($k{=}25$--$32$, Proposition~\ref{prop:carryover}).
  \textbf{b}, \emph{Law~II Hall of Mirrors:} underdispersion ($\Var\ll\MSE$) looks calibrated inside yet fails transfer; balancing $\KL/\Rec$ or scaling $\sigma_0=5$ restores spread and rescues transfer (Proposition~\ref{prop:law2_theory}).}
  \label{fig:law12_mech}
  \vspace{-6pt}
\end{figure}

\textbf{Paired history interventions confirm that evicted frames survive, yet arrive with an autoregressive phase lag.} Because error curves alone cannot prove causal carryover, we intervene directly at $W=16$: fixing the recent half of the window, future actions, and rollout noise, we redraw only the earliest frames from their exact conditional Gaussian (a placebo outside the window has negligible effect; Appendix~\ref{app:law1}). Even after every original frame exits the window, all four checkpoints still depend significantly on that erased prefix. Yet replacing the true prefix with a fresh redraw first \emph{reduces} MSE before later \emph{raising} it, matching the sign flip of $\mathrm{AR}(16)$. Formally, prefix retention measures the squared magnitude of the model's carried-over prefix weights, whereas swap MSE gain measures their inner product with the Bayes-optimal weights; once recursive phase lag rotates the two past $90^\circ$, the inner product flips sign even while the carried signal stays strictly positive (Figure~\ref{fig:law12_mech}a, Proposition~\ref{prop:carryover}). Running the analogous prefix swap on six pretrained DIAMOND Atari~100k checkpoints ($W=4$) confirms that pixel carryover extends to real visual domains: even after all original frames exit, all $12/12$ game--sampler pairs retain positive pixel contrast, with $11/12$ strictly positive at the $95\%$ confidence level (details in Appendix Figure~\ref{fig:app_atari_carryover} and Appendix~\ref{app:law1}).

\begin{figure*}[t]
  \centering
  \includegraphics[width=\textwidth]{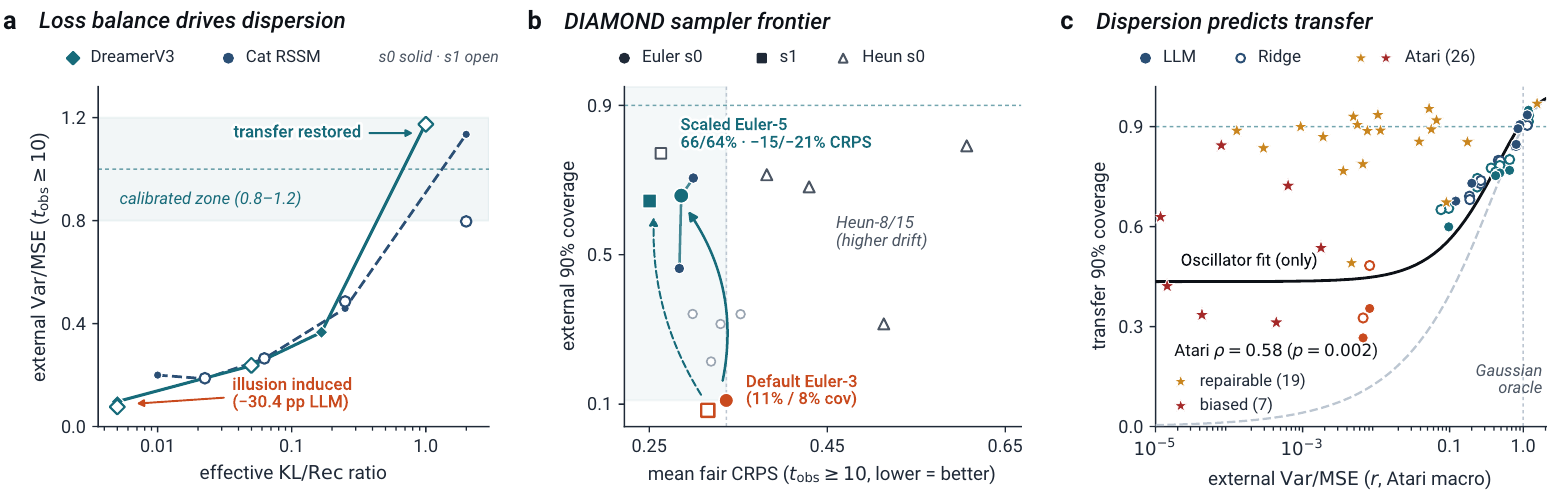}
  \vspace{-6pt}
  \caption{\textbf{Law~II: Loss balance and sampler noise act as causal switches governing silent calibration illusions across oscillators and 26 Atari games.}
  \textbf{a}, \emph{Bidirectional $\KL/\Rec$ switch:} loss balance (not latent discreteness) controls dispersion, inducing $-30.4$\,pp collapse in DreamerV3 and rescuing our categorical RSSM (Appendix Table~\ref{tab:app_klrec}).
  \textbf{b}, \emph{Calibration--drift frontier:} across $13$ frozen DIAMOND $s0$ schedules ($12$ shown; Heun-3 $\sigma_0=5$ off-scale at $0.944$; three on $s1$, Appendix Table~\ref{tab:app_diamond}), scaled Euler-5 rescues coverage and CRPS on both seeds while Heun-8 amplifies drift.
  \textbf{c}, \emph{Cross-domain dispersion--transfer link:} external $\Var/\MSE$ tracks real-world transfer coverage across $33$ oscillator pairs (filled LLM, open Ridge; solid fit $f(r{+}\delta)$ absorbs cross-context observer error vs.\ dashed Gaussian oracle) and all $26$ Atari~100k games (stars, $\rho=0.578, p=0.0020$; gold repairable, red biased).}
  \label{fig:law2}
  \vspace{-6pt}
\end{figure*}

\textbf{Blind scientists living inside these worlds inherit the exact same temporal ceiling.} To test whether these external floors constrain internal discovery, we place blind scientists inside short- and long-memory worlds without physical hints. At long histories, blind agents incur roughly double the continuous ranked probability score (CRPS) in short- versus long-memory simulators across both GRUs ($2.02\times$) and sliding-window Transformers ($1.94\times$; Appendix Table~\ref{tab:app_sci_single}). Law~I thus shows that temporal architecture writes an observer-independent precision law: recurrent memory bounds how far back a world reaches, while sliding windows carry evicted history forward through generated pixels with a predictable autoregressive phase lag.

\section{Law II: Loss Balance, Diffusion Noise, and Silent Calibration Illusions}
\label{sec:law2}

\textbf{Severe underdispersion traps blind scientists in a hall of mirrors: calibrated inside, yet shattered in reality.} A simulator's uncertainty is well-calibrated when its imagined rollout variance matches its actual squared error against reality ($r = \Var/\MSE \approx 1$). In Gaussian GRUs and RoPE Transformers, $r$ sits near unity, so theories learned inside the simulator retain near-$90\%$ coverage upon transfer to the upper world (Figure~\ref{fig:law2}c, Appendix Table~\ref{tab:law2}). When a simulator severely understates its rollout spread ($r \ll 1$), however, a blind scientist sees only those tight rollouts and fits artificially narrow $90\%$ intervals. Those intervals still achieve $\approx 90\%$ coverage inside the simulator, giving no internal warning, yet shatter when tested on real upper-world trajectories. Across $33$ linear and Duffing audits, this transfer drop tracks the Gaussian dispersion curve $f(r)=\mathrm{erf}(z_{0.95}\sqrt{r/2})$, with time-varying error pulling some worlds lower (Figures~\ref{fig:law12_mech}b and~\ref{fig:law2}c, Appendix~\ref{app:law2}).

\textbf{Loss balance, not discrete latents, acts as the first causal switch.} In contrast to continuous Gaussian GRUs, our base categorical RSSM suffered steep transfer collapses across observers on both linear and Duffing worlds (Figure~\ref{fig:overview}c, Appendix Table~\ref{tab:law2}). Testing DreamerV3 ruled out discrete latents as the culprit: its default $\KL/\Rec=1.0$ model self-calibrated out of the box and transferred cleanly. To isolate the true mechanism, we swept the balance between dynamics KL regularization and pixel reconstruction ($\KL/\Rec$) bidirectionally across both codebases (Figure~\ref{fig:law2}a, Appendix Table~\ref{tab:app_klrec}). Starving the dynamics term ($\KL/\Rec=0.005$) \emph{induces} a $-30.4$\,pp silent collapse even inside DreamerV3, whereas restoring balance ($\KL/\Rec=2.0$) fully restores transfer calibration in our categorical RSSM. Analytically, shrinking the effective $\KL/\Rec$ weight collapses the variational posterior toward a point mass and starves prior-dispersion learning (Proposition~\ref{prop:law2_theory}).

\textbf{Unscaled diffusion sampling drives an even sharper illusion, rescued without retraining along a calibration--drift frontier.} Diffusion world models have no $\KL/\Rec$ loss, yet DIAMOND collapsed even more severely under its default sampler, inflicting $52$--$62$\,pp transfer drops on blind scientists (Figure~\ref{fig:overview}c, Appendix Table~\ref{tab:law2}). Inspecting the sampler revealed why: to curb autoregressive drift, the default schedule starts denoising at unit noise ($\sigma_0=1$) instead of the full schedule scale ($\sigma_{\max}=5$), starving rollouts of variance. Under exact probability-flow integration, $\Var(x(0)) = v\sigma_0^2/(v+\sigma_{\max}^2)$ contracts variance roughly $25\times$ at $\sigma_0=1$, whereas restoring $\sigma_0=\sigma_{\max}$ recovers it with zero weight updates (Proposition~\ref{prop:law2_theory}). Scanning ODE schedules on frozen weights (Figure~\ref{fig:law2}b, Appendix Table~\ref{tab:app_diamond}) exposes a multi-step trade-off beyond single-step theory: aggressive higher-order sampling (Heun-8) amplifies long-horizon drift and hurts CRPS, whereas scaled $5$-step Euler ($\sigma_0=5$) restores dispersion, cuts external CRPS, and partially rescues blind scientist transfer coverage by $+41$--$49$\,pp (to $\approx 76\%$) across both seeds (Figure~\ref{fig:overview}c, Appendix Table~\ref{tab:law2}).

\textbf{Auditing all $26$ pretrained Atari~100k models separates sampler-repairable underdispersion from deterministic bias.} To test whether these illusions and fixes generalize beyond oscillators to real visual simulators, we audited all $26$ pretrained DIAMOND Atari~100k checkpoints against real Atari~2600 (Figure~\ref{fig:law2}c, Appendix Table~\ref{tab:app_atari}). Tracking six macro observables (full-frame and quadrant intensity means plus frame differences) under $W=4$ partial observability, internal Ridge coverage stays near or above $90\%$ in every game, yet transfer coverage falls sharply in underdispersed worlds ($\rho=0.578, p=0.0020$; every valid trial in a commercial LLM pilot likewise drops on transfer, with a single uncalibrated outlier resolved under cross-validation below, Appendix Table~\ref{tab:app_atari_llm}). Switching to scaled Euler-5 improves pixel dispersion, pixel NLL, and macro coverage on all $26/26$ games, and lowers pixel CRPS on $23/26$. Crucially, pre-intervention Euler-3 dispersion already predicts Euler-5 coverage gain ($\rho=0.775, p=3.3\times 10^{-6}$), separating stochastic games with learned uncertainty (\texttt{Hero}, \texttt{Boxing}, \texttt{Assault}) from biased games (\texttt{Freeway}, \texttt{Kangaroo}, \texttt{Breakout}) whose systematic mean drift simple noise rescaling cannot erase (Appendix~\ref{app:law2}).

\textbf{Independent open-weight blind scientists replicate both causal switches and the Atari regime split.} To verify that our internal audits do not depend on commercial frontier models, we repeated key blind experiments with two open-weight LLMs (Appendix Tables~\ref{tab:app_atari_open}--\ref{tab:app_open_osc}). On oscillators, \texttt{DeepSeek-V4.1-Flash} reproduces the directional transfer rescue of both the $\KL/\Rec$ and DIAMOND sampler switches. Across six representative Atari games, \texttt{Qwen4-35B-A3B} cleanly recovers the same split between repairable stochastic games and deterministically biased ones, with scaled Euler-5 lifting \texttt{Hero} coverage and cutting \texttt{Boxing} CRPS, while spreading multimodal rollouts on \texttt{Hero} and \texttt{Assault}---improving ensemble CRPS yet widening the agents' unimodal Gaussian fits (Appendix Figure~\ref{fig:app_atari_open}, Appendix Table~\ref{tab:app_atari_open}). Law~II thus establishes that loss balance and sampler noise act as causal switches toggling silent calibration illusions whenever uncertainty is learned.

\section{Law III: Global Mixing Leaks Faster-Than-Cone Signals, While Sparse Conduits Learn Wave Speed}
\label{sec:law3}

\begin{figure}[t]
  \centering
  \includegraphics[width=\columnwidth]{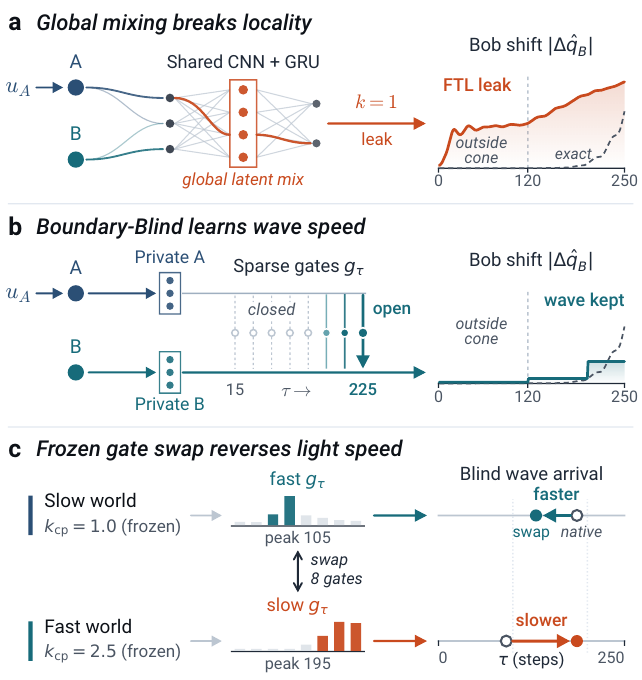}
  \vspace{-6pt}
  \caption{\textbf{Architectural mechanism of Law~III.}
  \textbf{a}, Shared perception or recurrence leaks Alice's action $u_A$ into Bob's prediction $\hat{q}_B$ inside the forbidden cone (sparkline: global GRU vs.\ dashed exact wave).
  \textbf{b}, Private branches communicate via eight $L_1$-sparse delay gates $g_\tau$ ($d=16$), closing early links ($\tau\le 135$) so \texttt{Boundary-Blind}'s windowed early excess stays near zero yet recovers the wave.
  \textbf{c}, Swapping only those eight frozen gates between slow ($k_{\mathrm{cp}}=1.0$) and fast ($k_{\mathrm{cp}}=2.5$) worlds at $d=12$ causally reverses blind wave onsets ($186\to 131$ vs.\ $91\to 186$ steps; $74.5$-step shift, $p=1.25\times 10^{-5}$).}
  \label{fig:conduit_arch}
  \vspace{-6pt}
\end{figure}

\begin{figure*}[t]
  \centering
  \includegraphics[width=\textwidth]{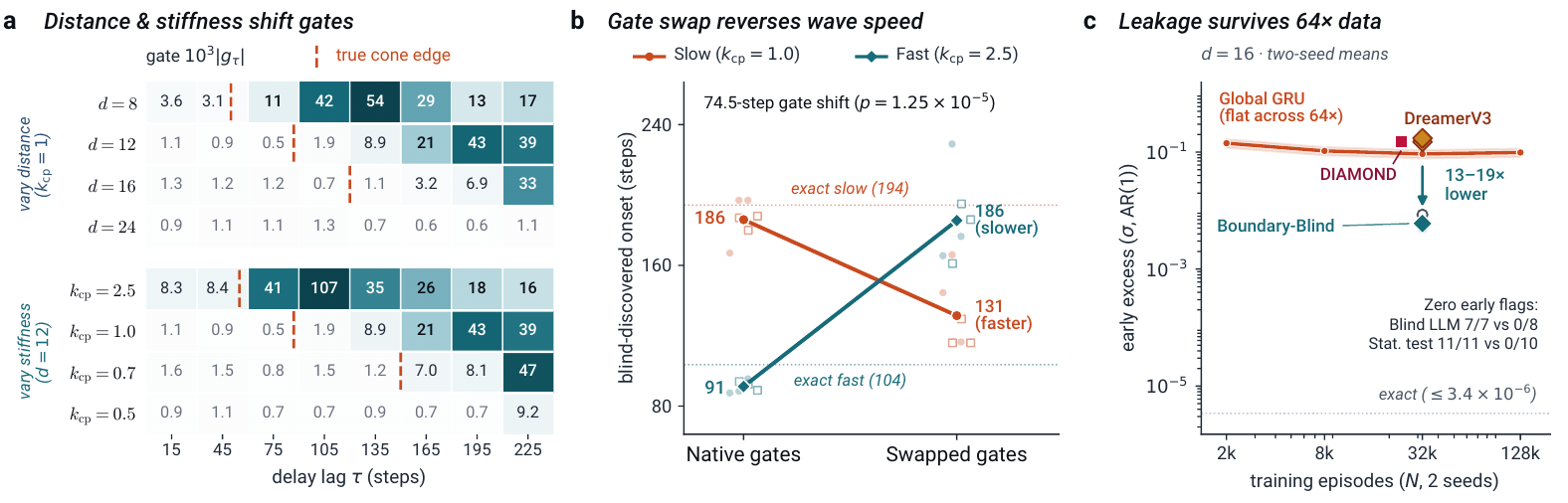}
  \vspace{-6pt}
  \caption{\textbf{Law~III: Sparse factorized conduits learn physical wave speed, reverse it under frozen gate swaps, and eliminate persistent global leakage.}
  \textbf{a}, \emph{Gates learn physics, not fixed geometry:} two-seed mean gate magnitudes ($10^3|g_\tau|$, color capped at $52$) across eight delays shift outward with separation ($d$) and to longer lags as stiffness ($k_{\mathrm{cp}}$) softens, tracking the dashed true cone edge without boundary priors.
  \textbf{b}, \emph{Frozen gate swaps reverse discovered speed:} at fixed $d=12$ across two seeds (circles $s0$, squares $s1$, bold means), swapping eight frozen gates per direction crosses blind onsets over ($74.5$-step shift, $p=1.25\times 10^{-5}$; dotted lines mark exact arrival $t_{\mathrm{bal}}$).
  \textbf{c}, \emph{Global leakage survives $64\times$ data:} early excess plateaus over $64\times$ more data (band spans $t_{\mathrm{obs}}\in\{100,200\}$) and recurs in DreamerV3 and DIAMOND, whereas \texttt{Boundary-Blind} cuts excess $13$--$19\times$ with zero early flags in LLM and statistical audits (Appendix Tables~\ref{tab:app_l3_observers}--\ref{tab:app_l3_fdr}).}
  \label{fig:law3}
  \vspace{-6pt}
\end{figure*}

\textbf{Global latent mixing shatters the physical speed limit, and brute-force scaling does not fix it.} Nearest-neighbor coupling enforces a strict speed limit: nudging Alice leaves Bob untouched ($\le 3.4\times 10^{-6}\sigma$) for over $100$ steps before a slow wave arrives. Yet every globally mixed simulator breaks this limit by four orders of magnitude, because a shared latent state couples both sites immediately at every step (Figure~\ref{fig:conduit_arch}a). Across global GRUs, RoPE Transformers, the nonlinear Duffing chain, DreamerV3, and pixel-diffusion DIAMOND, perturbing one site immediately leaks $0.04$--$0.43\sigma$ of noise-corrected early excess (steps $1$--$120$) while drowning out the delayed wave; switching frozen DIAMOND to its Law~II scaled Euler-5 sampler still leaves early leakage intact (Appendix Tables~\ref{tab:law3} and~\ref{tab:app_l3_global}). Brute-force scaling fails to cure this artifact: enlarging the training set $64\times$ leaves early leakage stuck near $0.10\sigma$ (Figure~\ref{fig:law3}c), and training $4\times$ longer still leaves persistent early leakage across seeds (Appendix Table~\ref{tab:app_w1_ablations}). Four-cell ablations show that separating only the CNN still lets the shared GRU leak, while separating only the GRU breaks open-loop control and leaks via the shared decoder (Appendix Table~\ref{tab:app_w1_ablations}); eliminating early leakage requires factorizing both perception and recurrence.

\textbf{Sparse factorized delay conduits learn physical wave speed directly from pixels without knowing the speed limit.} Since brute-force scaling fails, must a simulator be handed the true propagation time in advance? Disconnecting Alice and Bob completely (\texttt{Split}) removes leakage only by erasing the traveling wave, while hard-coding the true delay (\texttt{Local-Cone}) assumes the answer (Figure~\ref{fig:overview}d, Appendix Table~\ref{tab:law3}). We therefore build \texttt{Boundary-Blind} (Figure~\ref{fig:conduit_arch}b): Alice and Bob each keep a private encoder and GRU, linked only by eight delayed paths (lags $15$--$225$), each scaled by a sparse gate $g_\tau$ (here $\tau$ indexes delay lag, not Law~I fade). Sparsity alone cuts early leakage $13$--$19\times$ below the global GRU while retaining the delayed wave (late slope $0.66$--$1.02$ against exact; Appendix Table~\ref{tab:app_ar1_uniform}). Three tests prove these gates track wave physics rather than a fixed lag (Figure~\ref{fig:law3}a, Appendix Tables~\ref{tab:app_gates} and~\ref{tab:app_wavespeed}). First, moving Alice and Bob farther apart ($d=8\to 24$) pushes the active gate to longer delays, and shuts all gates near zero at $d=24$, where waves arrive past step $250$. Second, even if we deliberately add a $1$-step shortcut link, the model turns it off ($|g_1|<10^{-3}$) while keeping the delayed wave. Third, holding distance fixed ($d=12$) and softening the springs slows the real wave, and the peak learned gate shifts to longer delays in lockstep with the exact theoretical lattice wave speed $v_{\max}$ across all in-horizon regimes, before vanishing near zero once arrival exceeds $250$ steps.

\textbf{Removing spatial slicing and linear assumptions probes the boundaries of learned locality.} Because \texttt{Boundary-Blind} separates Alice and Bob by cropping the top and bottom halves of each frame, we first ask whether locality can emerge directly from unsegmented $64\times 64$ frames. In a proof-of-concept full-frame two-slot model (\texttt{Unseg-2Slot-Blind}, Appendix Table~\ref{tab:app_w1_ablations}), adding straight-through binary slot-action binding lets spatial masks and delayed propagation co-emerge on one of two seeds, keeping early leakage near zero while recovering the delayed wave, though its earliest tap stayed active ($g_{15}=0.098$, missing strict gate sparsity). On the second seed, however, the masks collapse onto a single site, and removing binary action binding turns the shortest delay link into an action relay. These controls show that removing spatial slicing requires robust mask separation and slot-action alignment. Second, on the strongly nonlinear Duffing chain, \texttt{Boundary-Blind} cuts seed-mean early leakage $22$--$36\times$ below the global GRU, while exposing a clear horizon limit: the slower quartic wave peaks at lag $250$, past the default $15$--$225$ delay bank (Appendix Table~\ref{tab:app_w1_ablations}).

\textbf{Swapping eight frozen gates per direction causally reverses the wave speed discovered by blind scientists.} Gates that track $v_{\max}$ still leave a sharper question: do those eight scalars merely correlate with wave speed, or do they actively govern the simulator's speed of light? Numerically, zeroing the gates silences every cross-site response, while transplanting gates across distances shifts energy centroids toward the donor (Appendix Table~\ref{tab:app_intervene}). For the decisive observer-level test, we froze fast and slow worlds at fixed separation ($d=12$) and placed zero-hint blind LLM scientists inside. In native worlds, blind scientists recover the true physical ordering. Swapping only the eight frozen gates per direction, while leaving every other weight untouched, reverses their discovered wave arrival onsets across both seeds (Figures~\ref{fig:conduit_arch}c and~\ref{fig:law3}b), producing a \textbf{$74.5$-step causal gate shift} ($\mathbf{p=1.25\times 10^{-5}}$) and a significant order reversal. Independent replications across different blind LLM families confirm the same directional crossover (pooled $93.6$-step shift, $p=4.2\times 10^{-4}$; Appendix Table~\ref{tab:app_wavespeed}).

\textbf{Both statistical detectors and blind LLM scientists draw the exact same architectural boundary.} Both a non-LLM statistical detector and zero-hint blind LLM scientists separate the models cleanly. The statistical detector flags every globally mixed model while raising zero false alarms on exact or factorized worlds (\textbf{11/11 vs.\ 0/10}, $\mathbf{p=2.8\times 10^{-6}}$), and blind LLM scientists reproduce the same split across both worlds (\textbf{7/7 vs.\ 0/8}, $p=1.6\times 10^{-4}$) and individual trials ($21/34$ vs.\ $0/32$; rank test $p=0.0018$, Appendix Tables~\ref{tab:app_l3_observers}--\ref{tab:app_l3_fdr}). When we further require both zero early leakage and recovery of the real delayed wave, only the factorized delay models pass. Law~III therefore shows that spacetime locality does not emerge from data scale alone: global latent mixing hardwires faster-than-cone artifacts, whereas sparse factorized conduits learn physical wave speed from pixels and let frozen gate swaps causally rewrite the simulator's speed of light.

\section{Related Work}
\label{sec:related}

\textbf{Modern world models span recurrent, Transformer, and diffusion paradigms whose emergent physics lacked exact rulers.} Learned simulators have progressed from recurrent state-space models \citep{ha2018worldmodels,hafner2019planet,hafner2020dreamer,hafner2021dreamerv2,hafner2025dreamerv3} to sliding-window Transformers \citep{micheli2023iris,bruce2024genie} and score/diffusion models \citep{song2021score,karras2022elucidating,alonso2024diamond,valevski2025gamengen}. Parallel interpretability work probes implicit world representations in sequence models \citep{li2023emergent,gurnee2024language,vafa2024evaluating}, while video physics benchmarks test qualitative out-of-distribution rollouts \citep{kang2024worldmodelphysics}. Yet standard visual or probing metrics cannot separate exact finite-memory floors, silent calibration illusions, and physical causal propagation limits.

\textbf{Uncertainty calibration and spatial factorization sit at the core of reliable planning and physical simulation.} In model-based RL, miscalibrated dynamics distort imagination and offline planning \citep{chua2018pets,janner2019mbpo,malik2019calibrated,yu2020mopo,kidambi2020morel}, while variational loss weights directly modulate posterior dispersion \citep{higgins2017betavae}. Structurally, graph, Hamiltonian, object-centric, slot-based, sparse-lag Granger, and Kalman-Transformer models study how architecture encodes locality and filtering \citep{battaglia2016interaction,greydanus2019hamiltonian,sanchez2020learning,kipf2020cswm,locatello2020slot,wu2023slotformer,tank2021neural,goel2024can}. Our oscillator laboratories isolate all three mechanisms from raw pixels against exact Bayesian and causal baselines.

\textbf{We repurpose autonomous scientific discovery as an internal microscope rather than a capability benchmark.} Prior work evaluates probabilistic calibration via proper scoring rules \citep{guo2017calibration,gneiting2007strictly} and builds symbolic or agentic systems that uncover governing laws from trajectories or active experiments \citep{brunton2016sindy,udrescu2020aifeynman,romeraparedes2024funsearch,lu2024aiscientist,cao2026alder}. Unlike passive linear probes or static rollout benchmarks, an embedded agent must actively intervene on a frozen simulator and test whether its induced theory survives real-world transfer. Pairing blind LLM scientists with non-LLM observers \citep{benjamini1995controlling} turns active discovery into a dual-audit instrument measuring how frozen model architectures rewrite effective physics.

\section{Discussion and Future Impact}
\label{sec:discussion}

\textbf{These emergent physical laws directly govern downstream safety and control.} In single-decision open-loop risk-sensitive planning inside frozen simulators (Appendix~\ref{app:control}, Figure~\ref{fig:downstream}), underdispersion hides rare tail excursions from the optimizer: tight categorical models (including DreamerV3) and default DIAMOND approve actions that look safe inside yet fail frequently in reality. Balancing $\KL/\Rec$ or switching to scaled Euler-5 repairs the rollout physics and cuts real safety violations without changing the planner (Cat RSSM $12.5\%\to 1.6$--$3.1\%$, DreamerV3 $7.8\%\to 3.1\%$ pooled, DIAMOND $-31$--$33\%$). Similarly, when steering distant Bob before any wave can arrive under common-random-number planning (cancelling Monte Carlo noise), global GRUs and DreamerV3 waste $\mathrm{RMS}(u_A)=0.44$--$0.65$ for zero real gain, whereas \texttt{Boundary-Blind} achieves exact $0.0000$ wasted actuation across all episodes. Both benchmarks confirm that failures stem from emergent simulator physics rather than planner design.

\textbf{All three laws share one architectural root and yield four practical design principles.} \textbf{(1)~Audit autoregressive carryover:} sliding windows carry evicted history through generated frames with a phase lag, so test history sensitivity instead of assuming a hard cutoff. \textbf{(2)~Balance KL regularization against reconstruction:} low $\KL/\Rec$ triggers silent overconfidence even in DreamerV3, whereas balanced $\KL/\Rec\ge 1$ restores real-world transfer and safe planning. \textbf{(3)~Tune diffusion samplers for both calibration and drift:} switching a frozen diffusion model to scaled $5$-step Euler rescues transfer without retraining and improves dispersion, log-likelihood, and coverage across all $26$ Atari games. \textbf{(4)~Factorize local dynamics with sparse delay conduits:} global mixing leaks faster-than-cone signals even after $64\times$ data and $4\times$ compute scaling, whereas sparse delayed conduits learn physical wave speeds and causal light-cone boundaries directly from pixels.

\textbf{Future impact and open frontiers.} As learned simulators become virtual laboratories for science, robotics, and planning, our dual-audit framework provides a way to certify world models before deployment---pairing blind observers with real-world transfer without closed-form physics---separating visual realism from reliable memory, calibrated uncertainty, and causal locality. Three open frontiers remain. First, Atari macro observables audit global/quadrant dynamics rather than downstream RL reward, stiffness models train per regime, and scaling \texttt{Boundary-Blind} beyond static slots and bounded tap banks (such as Duffing's lag-$250$ wave) to dynamic multi-object video requires stronger object discovery that avoids mask collapse. Second, although open-weight models cleanly reproduce Law~II switches and Atari audits, smaller flash models stayed on weak random actions instead of designing paired step impulses for faint delayed waves (Appendix Table~\ref{tab:app_open_osc}), revealing a gap in active experimental design across agents. Third, deterministic conduits enforce $\mathrm{Cov}(y_{t+k}^{(A)}, y_{t+k}^{(B)}\mid\mathcal{F}_t)\equiv 0$ for $k\le d_{\min}$, missing shared-bath correlations that call for an explicit shared stochastic latent bath (Proposition~\ref{prop:bath}).

\section{Conclusion}
\label{sec:conclusion}

\textbf{When an agent or automated scientist enters a frozen world model, it does not step into a noisy mirror of reality; it enters an emergent universe whose hidden laws were written by the model's architecture and loss.} Across five paradigms and $26$ Atari~100k benchmarks, an internal observer can witness crisp frames and pass every self-consistency check while quietly inheriting phase-shifted memory, phantom certainty, or faster-than-cone causality. None of these distortions vanish with sharper rendering alone, because they belong to the dynamics of prediction rather than the surface of pixels. Yet once exposed by active intervention, these hidden laws prove neither mysterious nor immutable: loss balance, sampler noise, and sparse causal structure measurably reshape them. If learned simulators are to serve as engines of discovery and control rather than persuasive illusions, judging how faithfully they imitate surface appearances will no longer suffice: before we trust what AI discovers inside imagined worlds, we must first learn to measure the physics of imagination itself.

\section*{Acknowledgements}
This work was supported by the European Union (Grant No.~57100467), the Federal Ministry of Research, Technology and Space within the JUPITER AI Factory, and the Federal Ministry of Food and Agriculture within the FarmerSpaceAI project (Grant No.~28DE401E23). This work benefited from the German Research Foundation under Germany's Excellence Strategy (EXC~3066/1 ``The Adaptive Mind'') and (EXC~3057/1 ``Reasonable Artificial Intelligence'').

{\setlength{\bibsep}{4.0pt plus 0.5pt}
\bibliography{references}

\begin{thebibliography}{45}
\providecommand{\natexlab}[1]{#1}
\providecommand{\url}[1]{\texttt{#1}}
\expandafter\ifx\csname urlstyle\endcsname\relax
  \providecommand{\doi}[1]{doi: #1}\else
  \providecommand{\doi}{doi: \begingroup \urlstyle{rm}\Url}\fi

\bibitem[Alonso et~al.(2024)Alonso, Jelley, Micheli, Kanervisto, Storkey, Pearce, and Fleuret]{alonso2024diamond}
Alonso, E., Jelley, A., Micheli, V., Kanervisto, A., Storkey, A., Pearce, T., and Fleuret, F.
\newblock Diffusion for world modeling: Visual details matter in atari.
\newblock In \emph{Advances in Neural Information Processing Systems (NeurIPS)}, 2024.

\bibitem[Battaglia et~al.(2016)Battaglia, Pascanu, Lai, Rezende, and Kavukcuoglu]{battaglia2016interaction}
Battaglia, P., Pascanu, R., Lai, M., Rezende, D.~J., and Kavukcuoglu, K.
\newblock Interaction networks for learning about objects, relations and physics.
\newblock In \emph{Advances in Neural Information Processing Systems (NeurIPS)}, volume~29, 2016.

\bibitem[Benjamini \& Hochberg(1995)Benjamini and Hochberg]{benjamini1995controlling}
Benjamini, Y. and Hochberg, Y.
\newblock Controlling the false discovery rate: A practical and powerful approach to multiple testing.
\newblock \emph{Journal of the Royal Statistical Society: Series B (Methodological)}, 57\penalty0 (1):\penalty0 289--300, 1995.

\bibitem[Bruce et~al.(2024)Bruce, Dennis, Edwards, Parker-Holder, Shi, Hughes, Lai, Mavalankar, Steigerwald, Apps, Aytar, Bechtle, Behbahani, Chan, Heess, Gonzalez, Osindero, Ozair, Reed, Zhang, Zolna, Clune, de~Freitas, Singh, and Rockt{\"a}schel]{bruce2024genie}
Bruce, J., Dennis, M.~D., Edwards, A., Parker-Holder, J., Shi, Y., Hughes, E., Lai, M., Mavalankar, A., Steigerwald, R., Apps, C., Aytar, Y., Bechtle, S., Behbahani, F., Chan, S., Heess, N., Gonzalez, L., Osindero, S., Ozair, S., Reed, S., Zhang, J., Zolna, K., Clune, J., de~Freitas, N., Singh, S., and Rockt{\"a}schel, T.
\newblock Genie: Generative interactive environments.
\newblock In \emph{Proceedings of the 41st International Conference on Machine Learning (ICML)}, 2024.

\bibitem[Brunton et~al.(2016)Brunton, Proctor, and Kutz]{brunton2016sindy}
Brunton, S.~L., Proctor, J.~L., and Kutz, J.~N.
\newblock Discovering governing equations from data by sparse identification of nonlinear dynamical systems.
\newblock \emph{Proceedings of the National Academy of Sciences}, 113\penalty0 (15):\penalty0 3932--3937, 2016.

\bibitem[Cao et~al.(2026)Cao, Deng, Delfosse, and Kersting]{cao2026alder}
Cao, T., Deng, Y., Delfosse, Q., and Kersting, K.
\newblock {ALDER}: Discovering the laws of a world by acting in it.
\newblock \emph{arXiv preprint arXiv:2609.33728}, 2026.

\bibitem[Chua et~al.(2018)Chua, Calandra, McAllister, and Levine]{chua2018pets}
Chua, K., Calandra, R., McAllister, R., and Levine, S.
\newblock Deep reinforcement learning in a handful of trials using probabilistic dynamics models.
\newblock In \emph{Advances in Neural Information Processing Systems (NeurIPS)}, volume~31, 2018.

\bibitem[Evensen(2003)]{evensen2003enkf}
Evensen, G.
\newblock The ensemble {Kalman} filter: Theoretical formulation and practical implementation.
\newblock \emph{Ocean Dynamics}, 53\penalty0 (4):\penalty0 343--367, 2003.

\bibitem[Gneiting \& Raftery(2007)Gneiting and Raftery]{gneiting2007strictly}
Gneiting, T. and Raftery, A.~E.
\newblock Strictly proper scoring rules, prediction, and estimation.
\newblock \emph{Journal of the American Statistical Association}, 102\penalty0 (477):\penalty0 359--378, 2007.

\bibitem[Goel \& Bartlett(2024)Goel and Bartlett]{goel2024can}
Goel, G. and Bartlett, P.~L.
\newblock Can a transformer represent a kalman filter?
\newblock In \emph{Proceedings of the 6th Annual Learning for Dynamics and Control Conference (L4DC)}, volume 242 of \emph{PMLR}, pp.\  1502--1512, 2024.

\bibitem[Greydanus et~al.(2019)Greydanus, Dzamba, and Yosinski]{greydanus2019hamiltonian}
Greydanus, S., Dzamba, M., and Yosinski, J.
\newblock Hamiltonian neural networks.
\newblock In \emph{Advances in Neural Information Processing Systems (NeurIPS)}, volume~32, 2019.

\bibitem[Guo et~al.(2017)Guo, Pleiss, Sun, and Weinberger]{guo2017calibration}
Guo, C., Pleiss, G., Sun, Y., and Weinberger, K.~Q.
\newblock On calibration of modern neural networks.
\newblock In \emph{Proceedings of the 34th International Conference on Machine Learning (ICML)}, 2017.

\bibitem[Gurnee \& Tegmark(2024)Gurnee and Tegmark]{gurnee2024language}
Gurnee, W. and Tegmark, M.
\newblock Language models represent space and time.
\newblock In \emph{International Conference on Learning Representations (ICLR)}, 2024.

\bibitem[Ha \& Schmidhuber(2018)Ha and Schmidhuber]{ha2018worldmodels}
Ha, D. and Schmidhuber, J.
\newblock Recurrent world models facilitate policy evolution.
\newblock \emph{Advances in Neural Information Processing Systems (NeurIPS)}, 31, 2018.

\bibitem[Hafner et~al.(2019)Hafner, Lillicrap, Fischer, Villegas, Ha, Lee, and Davidson]{hafner2019planet}
Hafner, D., Lillicrap, T., Fischer, I., Villegas, R., Ha, D., Lee, H., and Davidson, J.
\newblock Learning latent dynamics for planning from pixels.
\newblock In \emph{Proceedings of the 36th International Conference on Machine Learning (ICML)}, 2019.

\bibitem[Hafner et~al.(2020)Hafner, Lillicrap, Ba, and Norouzi]{hafner2020dreamer}
Hafner, D., Lillicrap, T., Ba, J., and Norouzi, M.
\newblock Dream to control: Learning behaviors by latent imagination.
\newblock In \emph{International Conference on Learning Representations (ICLR)}, 2020.

\bibitem[Hafner et~al.(2021)Hafner, Lillicrap, Norouzi, and Ba]{hafner2021dreamerv2}
Hafner, D., Lillicrap, T., Norouzi, M., and Ba, J.
\newblock Mastering atari with discrete world models.
\newblock In \emph{International Conference on Learning Representations (ICLR)}, 2021.

\bibitem[Hafner et~al.(2025)Hafner, Pasukonis, Ba, and Lillicrap]{hafner2025dreamerv3}
Hafner, D., Pasukonis, J., Ba, J., and Lillicrap, T.
\newblock Mastering diverse control tasks through world models.
\newblock \emph{Nature}, 640:\penalty0 647--653, 2025.
\newblock arXiv:2301.04104.

\bibitem[Higgins et~al.(2017)Higgins, Matthey, Pal, Burgess, Glorot, Botvinick, Mohamed, and Lerchner]{higgins2017betavae}
Higgins, I., Matthey, L., Pal, A., Burgess, C.~P., Glorot, X., Botvinick, M.~M., Mohamed, S., and Lerchner, A.
\newblock $\beta$-{VAE}: Learning basic visual concepts with a constrained variational framework.
\newblock In \emph{International Conference on Learning Representations (ICLR)}, 2017.

\bibitem[Houtekamer \& Mitchell(2001)Houtekamer and Mitchell]{houtekamer2001sequential}
Houtekamer, P.~L. and Mitchell, H.~L.
\newblock A sequential ensemble {Kalman} filter for atmospheric data assimilation.
\newblock \emph{Monthly Weather Review}, 129\penalty0 (1):\penalty0 123--137, 2001.

\bibitem[Janner et~al.(2019)Janner, Fu, Zhang, and Levine]{janner2019mbpo}
Janner, M., Fu, J., Zhang, M., and Levine, S.
\newblock When to trust your model: Model-based policy optimization.
\newblock In \emph{Advances in Neural Information Processing Systems (NeurIPS)}, volume~32, 2019.

\bibitem[Kalman(1960)]{kalman1960new}
Kalman, R.~E.
\newblock A new approach to linear filtering and prediction problems.
\newblock \emph{Journal of Basic Engineering}, 82\penalty0 (1):\penalty0 35--45, 1960.

\bibitem[Kang et~al.(2024)Kang, Yue, Lu, Lin, Zhao, Wang, Huang, and Feng]{kang2024worldmodelphysics}
Kang, B., Yue, Y., Lu, R., Lin, Z., Zhao, Y., Wang, K., Huang, G., and Feng, J.
\newblock How far is video generation from world model: A physical law perspective.
\newblock \emph{arXiv preprint arXiv:2411.02385}, 2024.

\bibitem[Karras et~al.(2022)Karras, Aittala, Aila, and Laine]{karras2022elucidating}
Karras, T., Aittala, M., Aila, T., and Laine, S.
\newblock Elucidating the design space of diffusion-based generative models.
\newblock In \emph{Advances in Neural Information Processing Systems (NeurIPS)}, volume~35, 2022.

\bibitem[Kidambi et~al.(2020)Kidambi, Rajeswaran, Netrapalli, and Joachims]{kidambi2020morel}
Kidambi, R., Rajeswaran, A., Netrapalli, P., and Joachims, T.
\newblock {MOReL}: Model-based offline reinforcement learning.
\newblock In \emph{Advances in Neural Information Processing Systems (NeurIPS)}, volume~33, 2020.

\bibitem[Kipf et~al.(2020)Kipf, van~der Pol, and Welling]{kipf2020cswm}
Kipf, T., van~der Pol, E., and Welling, M.
\newblock Contrastive learning of structured world models.
\newblock In \emph{International Conference on Learning Representations (ICLR)}, 2020.

\bibitem[Kofler \& Brukner(2013)Kofler and Brukner]{kofler2013condition}
Kofler, J. and Brukner, {\v{C}}.
\newblock Condition for macroscopic realism beyond the {Leggett-Garg} inequalities.
\newblock \emph{Physical Review A}, 87\penalty0 (5):\penalty0 052115, 2013.

\bibitem[Leggett \& Garg(1985)Leggett and Garg]{leggett1985quantum}
Leggett, A.~J. and Garg, A.
\newblock Quantum mechanics versus macroscopic realism: Is the flux there when nobody looks?
\newblock \emph{Physical Review Letters}, 54\penalty0 (9):\penalty0 857--860, 1985.

\bibitem[Li et~al.(2023)Li, Hopkins, Bau, Vi{\'e}gas, Pfister, and Wattenberg]{li2023emergent}
Li, K., Hopkins, A.~K., Bau, D., Vi{\'e}gas, F., Pfister, H., and Wattenberg, M.
\newblock Emergent world representations: Exploring a sequence model trained on a synthetic task.
\newblock In \emph{International Conference on Learning Representations (ICLR)}, 2023.

\bibitem[Lieb \& Robinson(1972)Lieb and Robinson]{lieb1972finite}
Lieb, E.~H. and Robinson, D.~W.
\newblock The finite group velocity of quantum spin systems.
\newblock \emph{Communications in Mathematical Physics}, 28\penalty0 (3):\penalty0 251--257, 1972.

\bibitem[Locatello et~al.(2020)Locatello, Weissenborn, Unterthiner, Mahendran, Heigold, Uszkoreit, Dosovitskiy, and Kipf]{locatello2020slot}
Locatello, F., Weissenborn, D., Unterthiner, T., Mahendran, A., Heigold, G., Uszkoreit, J., Dosovitskiy, A., and Kipf, T.
\newblock Object-centric learning with slot attention.
\newblock In \emph{Advances in Neural Information Processing Systems (NeurIPS)}, volume~33, 2020.

\bibitem[Lu et~al.(2024)Lu, Lu, Lange, Foerster, Clune, and Ha]{lu2024aiscientist}
Lu, C., Lu, C., Lange, R.~T., Foerster, J., Clune, J., and Ha, D.
\newblock The {AI} scientist: Towards fully automated open-ended scientific discovery.
\newblock \emph{arXiv preprint arXiv:2408.06292}, 2024.

\bibitem[Malik et~al.(2019)Malik, Kuleshov, Song, Nemer, Seymour, and Ermon]{malik2019calibrated}
Malik, A., Kuleshov, V., Song, J., Nemer, D., Seymour, H., and Ermon, S.
\newblock Calibrated model-based deep reinforcement learning.
\newblock In \emph{Proceedings of the 36th International Conference on Machine Learning (ICML)}, 2019.

\bibitem[Micheli et~al.(2023)Micheli, Alonso, and Fleuret]{micheli2023iris}
Micheli, V., Alonso, E., and Fleuret, F.
\newblock Transformers are sample-efficient world models.
\newblock In \emph{International Conference on Learning Representations (ICLR)}, 2023.

\bibitem[Romera-Paredes et~al.(2024)Romera-Paredes, Barekatain, Novikov, Balog, Kumar, Dupont, Ruiz, Ellenberg, Wang, Fawzi, Kohli, and Fawzi]{romeraparedes2024funsearch}
Romera-Paredes, B., Barekatain, M., Novikov, A., Balog, M., Kumar, M.~P., Dupont, E., Ruiz, F. J.~R., Ellenberg, J.~S., Wang, P., Fawzi, O., Kohli, P., and Fawzi, A.
\newblock Mathematical discoveries from program search with large language models.
\newblock \emph{Nature}, 625:\penalty0 468--475, 2024.

\bibitem[Sanchez-Gonzalez et~al.(2020)Sanchez-Gonzalez, Godwin, Pfaff, Ying, Leskovec, and Battaglia]{sanchez2020learning}
Sanchez-Gonzalez, A., Godwin, J., Pfaff, T., Ying, R., Leskovec, J., and Battaglia, P.
\newblock Learning to simulate complex physics with graph networks.
\newblock In \emph{Proceedings of the 37th International Conference on Machine Learning (ICML)}, 2020.

\bibitem[Song et~al.(2021)Song, Sohl-Dickstein, Kingma, Kumar, Ermon, and Poole]{song2021score}
Song, Y., Sohl-Dickstein, J., Kingma, D.~P., Kumar, A., Ermon, S., and Poole, B.
\newblock Score-based generative modeling through stochastic differential equations.
\newblock In \emph{International Conference on Learning Representations (ICLR)}, 2021.

\bibitem[Spekkens(2007)]{spekkens2007evidence}
Spekkens, R.~W.
\newblock Evidence for the epistemic view of quantum states: A toy theory.
\newblock \emph{Physical Review A}, 75\penalty0 (3):\penalty0 032110, 2007.

\bibitem[Su et~al.(2024)Su, Ahmed, Lu, Pan, Bo, and Liu]{su2024roformer}
Su, J., Ahmed, M., Lu, Y., Pan, S., Bo, W., and Liu, Y.
\newblock {RoFormer}: Enhanced transformer with rotary position embedding.
\newblock \emph{Neurocomputing}, 568:\penalty0 127063, 2024.

\bibitem[Tank et~al.(2022)Tank, Covert, Foti, Shojaie, and Fox]{tank2021neural}
Tank, A., Covert, I., Foti, N., Shojaie, A., and Fox, E.~B.
\newblock Neural granger causality.
\newblock \emph{IEEE Transactions on Pattern Analysis and Machine Intelligence}, 44\penalty0 (8):\penalty0 4267--4279, 2022.

\bibitem[Udrescu \& Tegmark(2020)Udrescu and Tegmark]{udrescu2020aifeynman}
Udrescu, S.-M. and Tegmark, M.
\newblock {AI} feynman: A physics-inspired method for symbolic regression.
\newblock \emph{Science Advances}, 6\penalty0 (16):\penalty0 eaay2631, 2020.

\bibitem[Vafa et~al.(2024)Vafa, Chen, Rambachan, Kleinberg, and Mullainathan]{vafa2024evaluating}
Vafa, K., Chen, J.~Y., Rambachan, A., Kleinberg, J., and Mullainathan, S.
\newblock Evaluating the world model implicit in a generative model.
\newblock In \emph{Advances in Neural Information Processing Systems (NeurIPS)}, volume~37, 2024.

\bibitem[Valevski et~al.(2025)Valevski, Leviathan, Arar, and Fruchter]{valevski2025gamengen}
Valevski, D., Leviathan, Y., Arar, M., and Fruchter, S.
\newblock Diffusion models are real-time game engines.
\newblock In \emph{International Conference on Learning Representations (ICLR)}, 2025.
\newblock arXiv:2408.14837.

\bibitem[Wu et~al.(2023)Wu, Dvornik, Greff, Kipf, and Garg]{wu2023slotformer}
Wu, Z., Dvornik, N., Greff, K., Kipf, T., and Garg, A.
\newblock {SlotFormer}: Unsupervised visual dynamics simulation with object-centric models.
\newblock In \emph{International Conference on Learning Representations (ICLR)}, 2023.

\bibitem[Yu et~al.(2020)Yu, Thomas, Yu, Ermon, Zou, Levine, Finn, and Ma]{yu2020mopo}
Yu, T., Thomas, G., Yu, L., Ermon, S., Zou, J., Levine, S., Finn, C., and Ma, T.
\newblock {MOPO}: Model-based offline policy optimization.
\newblock In \emph{Advances in Neural Information Processing Systems (NeurIPS)}, volume~33, 2020.

\end{thebibliography}
\bibliographystyle{icml2027}}

\clearpage
\appendix
\counterwithin{table}{section}
\counterwithin{figure}{section}
\counterwithin{proposition}{section}
\renewcommand{\thetable}{\thesection.\arabic{table}}
\renewcommand{\thefigure}{\thesection.\arabic{figure}}
\renewcommand{\theproposition}{\thesection.\arabic{proposition}}
\renewcommand{\theHtable}{\thesection.\arabic{table}}
\renewcommand{\theHfigure}{\thesection.\arabic{figure}}
\renewcommand{\theHproposition}{\thesection.\arabic{proposition}}
\onecolumn
\raggedbottom
\makeatletter\setlength{\@fptop}{0pt}\setlength{\@fpsep}{12pt}\makeatother
\renewcommand{\topfraction}{0.92}
\renewcommand{\bottomfraction}{0.92}
\renewcommand{\textfraction}{0.06}
\renewcommand{\floatpagefraction}{0.75}
\setlength{\intextsep}{9pt plus 2pt minus 2pt}
\setlength{\textfloatsep}{11pt plus 2pt minus 2pt}
\renewcommand{\na}{\textcolor{black!55}{\textendash}}
\newcommand{\panelnote}[2]{%
  \par\noindent\hangindent=1.6em\hangafter=1\textcolor{tblnote}{\makebox[1.6em][l]{\textbf{#1}}#2}\par}

\noindent\textbf{Guide to the Appendix.} These appendices serve as a self-contained technical companion to the main paper. Appendix~\ref{app:math} derives the exact upper-world equations, finite-information Kalman floors, nonlinear Duffing reference, and unified predictive-filter theory (Propositions~\ref{prop:carryover}--\ref{prop:bath}, Figure~\ref{fig:app_theory}). Appendix~\ref{app:impl} documents all five frozen world-model architectures, evaluation metrics, and the blind-scientist sandbox together with its verbatim zero-hint prompt. Appendices~\ref{app:law1}--\ref{app:law3} present the complete quantitative evidence for Laws~I--III across oscillators and all $26$ pretrained Atari~100k games, Appendix~\ref{app:control} details the downstream risk-sensitive planning and interventional control benchmarks, and Appendix~\ref{app:prereg} archives the full preregistration ledger across all ten experimental campaigns.

\section{Exact Upper-World Equations, Information Floors, and Nonlinear Reference}
\label{app:math}

This appendix provides the mathematical foundation for our oscillator laboratories. We first specify the exact linear chain dynamics (Section~\ref{app:math_lin}) and the five finite-information Kalman rulers used in Law~I (Section~\ref{app:math_floors}), then describe the strongly nonlinear Duffing reference (Section~\ref{app:math_nl}), and finally derive three closed-form propositions unifying Laws~I--III through the induced predictive filter (Section~\ref{app:theory}).

\subsection{Linear 65-Oscillator Chain and Exact Matrix-Exponential Flow}
\label{app:math_lin}
In the single-site linear upper world, $N=65$ coupled oscillators ($64$ hidden bath sites plus visible site $0$) evolve in phase space $x_t = [q_0,\dots,q_{64}, p_0,\dots,p_{64}]^\top \in \R^{130}$ under Eq.~\eqref{eq:ham_lin} with mass $m=1.0$, onsite stiffness $k_{\mathrm{on}}=1.0$, nearest-neighbor coupling $k_{\mathrm{cp}}=1.0$, step size $\Delta t=0.1$, and temperature $T=1.0$. Defining the tridiagonal spring matrix $K\in\R^{65\times 65}$ with diagonal entries $K_{ii}=k_{\mathrm{on}} + (2 - \mathbf{1}_{i\in\{0,64\}})k_{\mathrm{cp}}$ and off-diagonal couplings $K_{i,i\pm 1}=-k_{\mathrm{cp}}$, the continuous-time generator is
\[
  A_c = \begin{pmatrix} 0 & I/m \\ -K & 0 \end{pmatrix}, \qquad B_c = e_{66} = [0_{65}, e_1]^\top \in \R^{130},
\]
and zero-order-hold discretization over $\Delta t$ is computed to machine precision via the block matrix exponential
\[
  \exp\!\left[\Delta t \begin{pmatrix} A_c & B_c \\ 0 & 0 \end{pmatrix}\right] = \begin{pmatrix} A & B \\ 0 & 1 \end{pmatrix}, \qquad x_{t+1} = A x_t + B u_t.
\]
Initial states are drawn from the stationary thermal Gibbs distribution $\mathcal{N}(0, \Sigma_0)$ with covariance $\Sigma_0 = \mathrm{blockdiag}(T K^{-1}, T m I)$. Because free evolution preserves this equilibrium ($A\Sigma_0 A^\top = \Sigma_0$), any gain in forecast accuracy comes purely from accumulating observations rather than transient drift. In the two-site chain, $B_c\in\R^{130\times 2}$ drives momenta $p_0$ (Alice) and $p_d$ (Bob, with default separation $d=16$ and sweep values $d\in\{8, 12, 16, 24\}$), while $C\in\R^{2\times 130}$ observes $(q_0, q_d)$ under isotropic Gaussian observation noise $R = \sigma^2 I_2$ ($\sigma=0.05$).

\subsection{Exact Finite-Information Kalman Floors}
\label{app:math_floors}
Given linear observations $y_t = C x_t + \eta_t$ with $\eta_t \sim \mathcal{N}(0, R_t)$, the Riccati recursion yields the exact posterior covariance $P_{t|t}$ and the $k$-step predictive MSE $V(t_{\mathrm{obs}}, k) = C P_{t_{\mathrm{obs}}-1+k \mid t_{\mathrm{obs}}-1} C^\top + R$. To isolate distinct memory mechanisms, we evaluate five exact Bayesian rulers:
\begin{enumerate}[leftmargin=1.5em,itemsep=2pt]
  \item \textbf{Full history} ($V_{\mathrm{full}}$): keeps constant observation noise $R_s = \sigma^2 I$ across all $s\in\{0,\dots,t_{\mathrm{obs}}-1\}$, establishing the absolute Bayes-optimal lower bound.
  \item \textbf{Hard window} ($V_{\rm win}(t_{\rm obs},k;W)$): conditions only on the last $\min(t_{\rm obs},W)$ noisy observations. When past actions are known or zero (\texttt{all}), the recursion starts from the stationary prior $\Sigma_0$ at $s_0=\max(0,t_{\rm obs}-W)$. To match pixel-level sliding-window models under stochastic AR(1) forcing (\texttt{window}, Figure~\ref{fig:law1}b), earlier actions follow $u_t=0.9u_{t-1}+0.5\sqrt{1-0.9^2}\,\xi_t$ and remain unobserved; we propagate the augmented $131$-dimensional state $[x_t,u_{t-1}]$ to $s_0$, then condition on $u_{s_0-1}$ together with the in-window observations and actions.
  \item \textbf{One-step autoregressive carryover} ($V_{\rm AR}(W,k)$): models a Gaussian $\mathrm{AR}(W)$ predictor that feeds each one-step conditional mean back into its own window, allowing generated frames to carry information about evicted observations forward. At the critical horizon $k=W=16$, autoregressive carryover strongly outperforms memoryless eviction ($0.2381$ vs.\ $0.5441$ under zero forcing, and $29.22\times$ vs.\ $80.44\times V_{\rm full}$ under in-window AR(1) forcing at $t_{\rm obs}=400$; Table~\ref{tab:app_evict}).
  \item \textbf{Zero-carryover evicted window} ($V_{\rm evict}$): assumes generated frames retain no information about evicted observations, evaluating $V_{\rm win}(t_{\rm obs},k;\Weff(k))$ at the remaining real-frame count \mbox{$\Weff(k)=\max(1,\min(t_{\rm obs},\Wctx-k+1))$} (Eq.~\eqref{eq:eviction}). On the coarse grid \mbox{$k\in\{1,5,10,25,50\}$} at $t_{\rm obs}=400, W=16$, $V_{\rm evict}$ and $V_{\rm AR}$ stay within $10.6\%$ of each other (peaking at $9.6$--$10.6\%$ at $k=25$) (normalized by $V_{\rm full}$ below), explaining why resolving the dense cliff near $k=W$ is essential to expose pixel carryover:
  \[
  \setlength{\arraycolsep}{7pt}\renewcommand{\arraystretch}{1.08}
  \begin{array}{@{}lrrrrr@{}}
  \toprule
  \text{Forecast step }k & 1 & 5 & 10 & 25 & 50\\ \midrule
  V_{\rm evict}\ \text{(all)} & 1.405 & 4.302 & 12.214 & 7.478 & 3.362\\
  V_{\rm evict}\ \text{(window)} & 1.435 & 4.768 & 14.315 & 9.641 & 4.357\\
  V_{\rm AR}\ \text{(window)} & 1.435 & 4.590 & 13.284 & 10.665 & 4.616\\ \bottomrule
  \end{array}
  \]
  \item \textbf{Exponential fade} ($V_{\mathrm{fade}}(t_{\mathrm{obs}}, k; \tau)$): models finite recurrent memory by inflating older observation variances as \mbox{$R_s = \sigma^2 \exp\bigl((t_{\mathrm{obs}}-1-s)/\tau\bigr)$} inside the exact Riccati recursion.
\end{enumerate}
For each learned simulator, we fit its effective memory parameter ($\tau$ or $W$) and horizon excess terms $\varepsilon_k$ by minimizing mean squared log-error over the $35$ $(t_{\mathrm{obs}}, k)$ grid cells ($t_{\mathrm{obs}}\in\{5,10,25,50,100,200,400\}$, $k\in\{1,5,10,25,50\}$). As a numerical consistency check, direct batch Gaussian conditioning agrees with closed-form Riccati variances to $<10^{-14}$ relative error (and $<8\times 10^{-15}$ across the $8\times$ noise sweep), alongside Monte Carlo $z$-score calibration checks.

\subsection{Strongly Nonlinear Duffing Chain and Localized EnKF Reference}
\label{app:math_nl}
To confirm that our laws are not artifacts of linear Gaussian physics, we add onsite quartic anharmonicity $\frac{1}{4}\lambda_{\mathrm{nl}}\sum_{i=0}^{64} q_i^4$ ($\lambda_{\mathrm{nl}}=1.0$) to Eq.~\eqref{eq:ham_lin}. The resulting non-Gaussian dynamics are integrated by $4$-substep symplectic Velocity Verlet ($\delta t = 0.025$, conserving energy to $<10^{-4}$ over $500$-step episodes), with stationary initial positions drawn via $350$ vectorized checkerboard Metropolis sweeps and momenta drawn independently from $\mathcal{N}(0, T m)$. Because exact filtering is intractable in this nonlinear regime, we construct our single-site reference using a stochastic Ensemble Kalman Filter \citep{houtekamer2001sequential,evensen2003enkf} ($M=256$ members) on the exact symplectic flow with Gaussian spatial covariance localization ($\ell_{\mathrm{loc}}=18$ sites, unit inflation). As Table~\ref{tab:app_nl} shows, linearized Kalman filtering breaks down sharply as history grows (lagging the localized EnKF by $15.91\times$ at $t_{\mathrm{obs}}=100$ and $56.48\times$ at $t_{\mathrm{obs}}=400$), whereas the localized EnKF completes all $35$ evaluation cells with zero divergences.

\begin{table}[ht]
  \centering
  \caption{\textbf{Linearized Kalman and localized EnKF errors on the Duffing chain.} Each column gives MSE at $k=10$ for one observed history length ($\lambda_{\rm nl}=1$, $N=200$). Ratios use unrounded errors.}
  \label{tab:app_nl}
  \vspace{4pt}
  \footnotesize
  \renewcommand{\arraystretch}{1.15}
  \begin{tabularx}{\textwidth}{@{}Lccccccc@{}}
    \toprule
    \textbf{Reference Estimator} & $t_{\mathrm{obs}}=5$ & $t_{\mathrm{obs}}=10$ & $t_{\mathrm{obs}}=25$ & $t_{\mathrm{obs}}=50$ & $t_{\mathrm{obs}}=100$ & $t_{\mathrm{obs}}=200$ & $t_{\mathrm{obs}}=400$ \\
    \midrule
    Linearized Kalman MSE & 0.0802 & 0.0756 & 0.0526 & 0.1003 & 0.1322 & 0.2344 & 0.4270 \\
    Localized EnKF MSE ($M=256$) $\downarrow$ & 0.0603 & 0.0563 & 0.0189 & 0.0110 & \textcolor{goodcol}{\textbf{0.0083}} & \textcolor{goodcol}{\textbf{0.0065}} & \textcolor{goodcol}{\textbf{0.0076}} \\
    \midrule
    \textbf{Kalman / EnKF ratio} & $1.33\times$ & $1.34\times$ & $2.79\times$ & $9.16\times$ & \textcolor{badcol}{\textbf{$15.91\times$}} & \textcolor{badcol}{\textbf{$36.32\times$}} & \textcolor{badcol}{\textbf{$56.48\times$}} \\
    \bottomrule
  \end{tabularx}
\end{table}

\subsection{Unified Predictive-Filter Theory (Propositions A.1--A.3)}
\label{app:theory}
\begin{figure}[!ht]
  \centering
  \includegraphics[width=\textwidth]{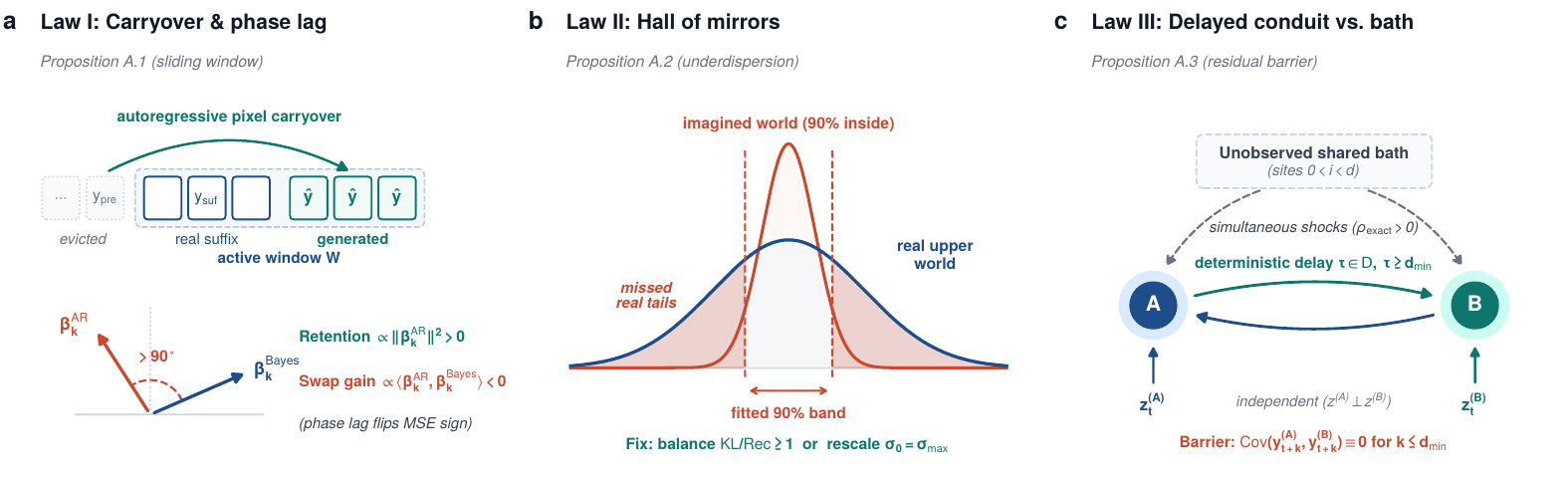}
  \vspace{-6pt}
  \caption{\textbf{Visual summary of the three closed-form mechanisms unifying Laws~I--III (Propositions~\ref{prop:carryover}--\ref{prop:bath}).}
  \textbf{a}, \emph{Law~I:} recursive sliding-window rollouts carry evicted observations forward through generated frames; once phase lag rotates $\beta_k^{\mathrm{AR}}$ past $90^\circ$ from $\beta_k^{\mathrm{Bayes}}$, swap MSE gain turns negative even while prefix retention remains strictly positive.
  \textbf{b}, \emph{Law~II:} an underdispersed simulator traps blind scientists in a hall of mirrors whose narrow $90\%$ intervals stay calibrated inside while missing real upper-world tails, repaired by balancing $\KL/\Rec$ or rescaling $\sigma_0=\sigma_{\max}$.
  \textbf{c}, \emph{Law~III:} deterministic delayed conduits recover delayed waves while blocking early leakage, yet conditionally independent private innovations cannot capture simultaneous common-cause shocks from the unobserved shared bath ($0<i<d$) within $k\le d_{\min}$.}
  \label{fig:app_theory}
\end{figure}

All three laws arise from structural properties of the multi-step predictive filter $p_\theta(y_{t+1:t+K}\mid y_{1:t}, a_{1:t+K-1})$ induced by a frozen simulator (illustrated in Figure~\ref{fig:app_theory}). Each closed-form proposition below is verified numerically to machine precision ($<3.5\times 10^{-15}$) against direct matrix algebra and high-resolution ODE integration.

\begin{proposition}[Autoregressive Pixel Carryover vs.\ Zero-Carryover Eviction (Law~I)]
\label{prop:carryover}
Let $(y_s)$ be a stationary zero-mean Gaussian process with positive-definite $W$-step covariance $\Sigma_W \succ 0$ (guaranteed by observation noise $\sigma>0$), exact one-step $\mathrm{AR}(W)$ coefficients $\phi\in\R^W$ ($\phi_W \neq 0$) and companion matrix $\Phi\in\R^{W\times W}$, where recursive open-loop rollout predicts $\hat y_{t+k} = e_1^\top \Phi^k y_{t:t-W+1} = \alpha_k^\top y_{\mathrm{suf}} + (\beta_k^{\mathrm{AR}})^\top y_{\mathrm{pre}}$ for prefix $y_{\mathrm{pre}} = y_{t-W+m:t-W+1}$ ($m < W$) and suffix $y_{\mathrm{suf}} = y_{t:t-W+m+1}$. Let $\tilde y_{\mathrm{pre}}$ be an independent conditional redraw of $y_{\mathrm{pre}}$ given $y_{\mathrm{suf}}$ with conditional covariance $\Sigma_{\mathrm{pre}\mid\mathrm{suf}}$, and let $\beta_k^{\mathrm{Bayes}}$ denote the direct multi-step $W$-window Bayes prefix weight (conditioning on $y_{t:t-W+1}$). Then:
\begin{enumerate}[leftmargin=1.5em,itemsep=1pt,topsep=1pt]
  \item Any memoryless eviction rule conditioning only on $\max(1, W-k+1)$ real frames has identically zero prefix contrast $\E[(\hat y_{t+k} - \tilde y_{t+k})^2] \equiv 0$ and swap cost $\Delta_{\mathrm{swap}}(k) \equiv 0$ for all $k > m$ (i.e., $k \ge m+1$, once all $m$ prefix frames have exited).
  \item Under recursive $\mathrm{AR}(W)$ rollout, prefix retention equals the squared norm $\E[(\hat y_{t+k} - \tilde y_{t+k})^2] = 2\,(\beta_k^{\mathrm{AR}})^\top \Sigma_{\mathrm{pre}\mid\mathrm{suf}}\,\beta_k^{\mathrm{AR}}$ (strictly positive past eviction $k > W$ whenever $\beta_k^{\mathrm{AR}}\neq 0$, since observation noise $\sigma>0$ ensures $\Sigma_{\mathrm{pre}\mid\mathrm{suf}}\succ 0$), whereas the symmetric MSE swap cost equals the inner product
  \begin{equation}
    \Delta_{\mathrm{swap}}(k) \triangleq \E\bigl[(y_{t+k}-\tilde y_{t+k})^2\bigr] - \E\bigl[(y_{t+k}-\hat y_{t+k})^2\bigr] = 2\,(\beta_k^{\mathrm{AR}})^\top \Sigma_{\mathrm{pre}\mid\mathrm{suf}}\,\beta_k^{\mathrm{Bayes}}.
    \label{eq:prop1_inner}
  \end{equation}
  For direct multi-step Bayes ($\beta_k = \beta_k^{\mathrm{Bayes}}$), $\Delta_{\mathrm{swap}}(k) = 2\|\beta_k^{\mathrm{Bayes}}\|_{\Sigma_{\mathrm{pre}\mid\mathrm{suf}}}^2 \ge 0$ at every $k$; for recursive $\mathrm{AR}(W)$, phase lag can rotate $\beta_k^{\mathrm{AR}}$ past $90^\circ$ from $\beta_k^{\mathrm{Bayes}}$, turning $\Delta_{\mathrm{swap}}(k) < 0$ even while retention remains strictly positive.
\end{enumerate}
\end{proposition}
\begin{proof}
\textbf{Part (1) and prefix retention.} Because $(y_{\mathrm{pre}}, \tilde y_{\mathrm{pre}})$ are conditionally i.i.d.\ given $y_{\mathrm{suf}}$, any memoryless rule depending only on $y_{\mathrm{suf}}$ cancels identically once $k > m$. For recursive $\mathrm{AR}(W)$, the $y_{\mathrm{suf}}$ terms cancel and the contrast reduces to $\hat y_{t+k} - \tilde y_{t+k} = (\beta_k^{\mathrm{AR}})^\top (y_{\mathrm{pre}} - \tilde y_{\mathrm{pre}})$, whose expected square is
\[
  \E\bigl[(\hat y_{t+k} - \tilde y_{t+k})^2\bigr] = 2\,(\beta_k^{\mathrm{AR}})^\top \Sigma_{\mathrm{pre}\mid\mathrm{suf}}\,\beta_k^{\mathrm{AR}}.
\]

\noindent\textbf{Part (2): Swap MSE gain as an inner product.} Because $\hat y_{t+k}$ and $\tilde y_{t+k}$ have identical marginal second moments ($\E[\tilde y_{t+k}^2] = \E[\hat y_{t+k}^2]$) and $\tilde y_{\mathrm{pre}} \perp y_{t+k} \mid y_{\mathrm{suf}}$, expanding $\Delta_{\mathrm{swap}}(k)$ yields
\[
  \Delta_{\mathrm{swap}}(k) = 2\,\E\bigl[y_{t+k}(\hat y_{t+k} - \tilde y_{t+k})\bigr] = 2\,(\beta_k^{\mathrm{AR}})^\top \mathrm{Cov}(y_{\mathrm{pre}}, y_{t+k}\mid y_{\mathrm{suf}}) = 2\,(\beta_k^{\mathrm{AR}})^\top \Sigma_{\mathrm{pre}\mid\mathrm{suf}}\,\beta_k^{\mathrm{Bayes}},
\]
which gives Eq.~\eqref{eq:prop1_inner} identically.

\noindent\textbf{Numerical verification.} On the stationary zero-forcing $65$-oscillator linear chain ($W=16, m=8$), Eq.~\eqref{eq:prop1_inner} matches direct matrix algebra to $9.5\times 10^{-16}$, confirming $\min_{k\in[17,32]} \E[(\hat y_{t+k}-\tilde y_{t+k})^2] = +1.19\times 10^{-4} > 0$ even while $\overline{\Delta}_{\mathrm{swap}}(17..24) = -0.0162 < 0$ before rebounding to $+0.0107 > 0$ over $k\in[25,32]$.
\end{proof}

\begin{proposition}[ELBO Dispersion Control and EDM Probability-Flow ODE Variance Contraction (Law~II)]
\label{prop:law2_theory}
\begin{enumerate}[leftmargin=1.5em,itemsep=1pt,topsep=1pt]
  \item \textbf{Variational loss balance.} Consider a Gaussian latent-variable world model with matched target prior $p(z)=\mathcal{N}(0, v_y I)$, decoder $p(y\mid z)=\mathcal{N}(z, \sigma_{\mathrm{px}}^2 I)$, and ELBO objective $\frac{1}{2\sigma_{\mathrm{px}}^2}\E_q[\|y-z\|^2] + \beta_{\mathrm{dyn}}\KL(q(z\mid y)\|p(z))$ with effective balance $\gamma \triangleq 2\beta_{\mathrm{dyn}}\sigma_{\mathrm{px}}^2$. At the unique Gaussian variational optimum $q^*(z\mid y)=\mathcal{N}(\mu_q, s_q^2 I)$, the posterior variance fraction $s_q^2 / v_y = \gamma / (\gamma + 2 v_y)$ is strictly increasing in $\gamma$: as $\gamma\to 0$, the variational posterior collapses toward a deterministic point mass ($\mu_q\to y$, $s_q^2\to 0$) while the dynamics KL gradient weight relative to reconstruction vanishes as $O(\gamma)$, starving prior-dispersion learning in finite-budget RSSMs.
  \item \textbf{EDM PF-ODE variance contraction.} Let the target distribution be $x_0 \sim \mathcal{N}(\mu, v I)$ and let $D^*(x; \sigma) = \frac{v}{v+\sigma^2}x + \frac{\sigma^2}{v+\sigma^2}\mu$ be the exact MMSE denoiser under Karras EDM noise level $\sigma \in [0, \sigma_{\max}]$ \citep{karras2022elucidating,song2021score}. Integrating the exact probability-flow ODE $\frac{dx}{d\sigma} = \frac{x - D^*(x;\sigma)}{\sigma}$ from $\sigma_{\max}$ to $0$ starting at $x(\sigma_{\max}) \sim \mathcal{N}(0, \sigma_0^2 I)$ yields exact per-coordinate predictive variance
  \begin{equation}
    \Var\bigl(x(0)\bigr) = \frac{v\,\sigma_0^2}{v + \sigma_{\max}^2}.
    \label{eq:edm_contraction}
  \end{equation}
  Setting $\sigma_0 = 1$ with $\sigma_{\max}=5$ (default DIAMOND) contracts variance by $\approx \sigma_{\max}^{-2} = 1/25$ ($0.0399\,v$ at $v=0.05$), whereas matching $\sigma_0 = \sigma_{\max} = 5$ restores $0.9980\,v$ with zero retraining; empirically, multi-step autoregressive drift and mode collapse induce the nontrivial calibration--drift frontier (Figure~\ref{fig:law2}b) and Atari regime split (Table~\ref{tab:app_atari}) beyond single-step Gaussian theory.
\end{enumerate}
\end{proposition}
\begin{proof}
\textbf{Part (1): Variational loss balance.} Differentiating the $s_q^2$-dependent terms of the Gaussian ELBO, $\frac{1}{2\sigma_{\mathrm{px}}^2} s_q^2 + \frac{\beta_{\mathrm{dyn}}}{2}\!\bigl(\frac{s_q^2}{v_y} - 1 - \log\frac{s_q^2}{v_y}\bigr)$, with respect to $s_q^2$ (while the mean optimum satisfies $\mu_q^* = \frac{2v_y}{2v_y+\gamma}y \to y$) sets the optimality condition
\[
  \frac{1}{s_q^2} = \frac{1}{v_y} + \frac{1}{\beta_{\mathrm{dyn}}\sigma_{\mathrm{px}}^2} = \frac{1}{v_y} + \frac{2}{\gamma}
  \quad\Longrightarrow\quad
  \frac{s_q^2}{v_y} = \frac{\gamma}{\gamma + 2 v_y},
\]
while the gradient weight of the KL term relative to pixel reconstruction scales as $O(\gamma)$.

\noindent\textbf{Part (2): EDM PF-ODE variance contraction.} Substituting the exact MMSE denoiser $D^*(x;\sigma)$ into the probability-flow ODE yields the separable linear equation
\[
  \frac{d(x-\mu)}{d\sigma} = \frac{\sigma}{v+\sigma^2}(x-\mu)
  \quad\Longrightarrow\quad
  \frac{x(\sigma)-\mu}{\sqrt{v+\sigma^2}} = \text{const}.
\]
Evaluating this invariant at $\sigma=0$ and $\sigma=\sigma_{\max}$ gives $x(0)-\mu = \sqrt{\frac{v}{v+\sigma_{\max}^2}}\,(x(\sigma_{\max})-\mu)$, immediately yielding Eq.~\eqref{eq:edm_contraction}. Against $10{,}000$-step RK4 numerical integration, Eq.~\eqref{eq:edm_contraction} agrees to $3.3\times 10^{-15}$ across $\sigma_0\in\{1, 2, 3.5, 5\}$.
\end{proof}

\begin{proposition}[Factorized Deterministic Conduit Zero-Bath-Correlation Barrier (Law~III)]
\label{prop:bath}
Let a two-site world model factorize into private branches $(h_t^{(A)}, z_t^{(A)})$ and $(h_t^{(B)}, z_t^{(B)})$ with deterministic private recurrent updates $h_s^{(p)} = f_p(h_{s-1}^{(p)}, z_{s-1}^{(p)}, a_{s-1}^{(p)}, m_s^{(p)})$, conditionally independent prior innovations $p(z_t^{(A)}, z_t^{(B)} \mid h_t^{(A)}, h_t^{(B)}) = p(z_t^{(A)}\mid h_t^{(A)})\,p(z_t^{(B)}\mid h_t^{(B)})$, and private decoders $p(y_s^{(A)}, y_s^{(B)}\mid h_s, z_s) = p(y_s^{(A)}\mid h_s^{(A)}, z_s^{(A)})\,p(y_s^{(B)}\mid h_s^{(B)}, z_s^{(B)})$, coupled solely via deterministic delayed conduits $m_{t}^{(A\to B)} = \psi(\{(h_{t-\tau}^{(A)}, z_{t-\tau}^{(A)})\}_{\tau\in\mathcal{D}})$ (and symmetrically $B\to A$) with minimum delay $d_{\min} = \min\mathcal{D} \ge 1$. Let $\mathcal{F}_t = \sigma(h_{1:t}^{(A)}, h_{1:t}^{(B)}, z_{1:t}^{(A)}, z_{1:t}^{(B)}, a_{1:t+K-1})$ denote the pre-rollout filtered latent history (reducing to the observation filtration when encoder filtering is deterministic). Then for every horizon $1 \le k \le d_{\min}$, the open-loop $k$-step predictive covariance vanishes identically: $\mathrm{Cov}(y_{t+k}^{(A)}, y_{t+k}^{(B)} \mid \mathcal{F}_{t}) \equiv 0$, regardless of conduit weights or training scale. Conversely, in the exact $d=16$ linear chain, unobserved shared bath oscillators at $0 < i < d$ induce common-cause predictive residual correlation reaching $|\rho_{\mathrm{exact}}| = 0.038$ inside $k\in[1, 120]$ and $0.152$ over $k\in[121, 250]$ (mean $+0.124$ over $k\in[201, 250]$).
\end{proposition}
\begin{proof}
\textbf{Vanishing covariance inside $k \le d_{\min}$.} Consider an open-loop rollout initiated after conditioning on $\mathcal{F}_{t}$. At every open-loop step $t+j$ with $1 \le j \le d_{\min}$, every delayed conduit input $m_{t+j}^{(A\to B)}$ and $m_{t+j}^{(B\to A)}$ reads latent states from times $\le t + j - d_{\min} \le t$, which are strictly $\mathcal{F}_{t}$-measurable. The two open-loop trajectories $(h_{t+1:t+d_{\min}}^{(A)}, z_{t+1:t+d_{\min}}^{(A)})$ and $(h_{t+1:t+d_{\min}}^{(B)}, z_{t+1:t+d_{\min}}^{(B)})$ are therefore driven by conditionally independent innovation sequences and decoded through disjoint decoders, forcing
\[
  \mathrm{Cov}\!\bigl(y_{t+k}^{(A)}, y_{t+k}^{(B)} \mid \mathcal{F}_{t}\bigr) = 0 \qquad \forall\, 1 \le k \le d_{\min}
\]
(for example, $k \le 125$ in \texttt{Local-Cone}). Even for $k > d_{\min}$, deterministic conduits transmit only past private branch innovations rather than simultaneous common-cause bath shocks.

\noindent\textbf{Exact chain benchmark.} Propagating the exact Riccati posterior covariance $S_k = C A^k P_{99|99}(A^k)^\top C^\top + R$ on the $d=16$ linear chain gives residual correlation $\rho_{\mathrm{exact}}(k) = S_{k,01}/\sqrt{S_{k,00} S_{k,11}}$ reaching $0.038$ before step $120$ and peaking at $0.152$ once shared bath waves reach both sites. Recovering these correlations therefore requires a shared stochastic latent bath rather than purely deterministic delayed conduits.
\end{proof}

\FloatBarrier
\clearpage
\section{Architectures, Third-Party Commits, and Blind-Scientist Sandbox}
\label{app:impl}

This appendix documents the five frozen world-model architectures and their pinned third-party codebases (Section~\ref{app:impl_arch}), defines all external metrics and non-LLM statistical baselines (Section~\ref{app:metrics}), and details the blind-scientist sandbox protocol together with the verbatim zero-hint prompt (Section~\ref{app:impl_sandbox}).

\subsection{World Model Architectures and Pinned Third-Party Codebases}
\label{app:impl_arch}
All oscillator-chain observations are rendered as $64\times 64$ grayscale frames with Gaussian blob width $\sigma_{\mathrm{blob}}=1.5$\,px spanning $q\in[-5.0, 5.0]$. Our PyTorch models train with AdamW at base learning rates of $2\times10^{-4}$ for GRUs and $3\times10^{-4}$ for RoPE Transformers, while external baselines run unmodified from the pinned revisions listed below. Table~\ref{tab:app_arch} summarizes all five model paradigms.

\begin{table}[ht]
  \centering
  \caption{\textbf{Overview of the five frozen world-model families and training budgets.} Oscillator models train on $64\times 64$ frames and continuous actions; all $26$ pretrained Atari checkpoints are evaluated without retraining.}
  \label{tab:app_arch}
  \vspace{3pt}
  \footnotesize
  \setlength{\tabcolsep}{3pt}
  \renewcommand{\arraystretch}{1.13}
  \begin{tabular*}{\textwidth}{@{\extracolsep{\fill}}lllll@{}}
    \toprule
    \textbf{Model Family} & \textbf{Code / Revision} & \textbf{State / Context} & \textbf{Latent / Sampler} & \textbf{Training / Scale} \\
    \midrule
    GRU-RSSM & Self-built PyTorch & GRU $d_h=128$--$1024$ & $32$-d Gauss / $32{\times}32$ Cat & $L\le 250$, $N\le 128\text{k}$ \\
    RoPE Transformer & Self-built PyTorch & 4-L Pre-LN, $\Wctx\in\{16,64\}$ & $32$-d Gauss tok. & $60\text{k}$ upd., $N{=}32\text{k}$ \\
    Split, Local-Cone, Blind & Self-built PyTorch & Private $d_h{=}256$ GRUs & 8 taps (Blind only) & $d{\in}\{8,12,16,24\}$, $\lambda{\le}0.02$ \\
    \midrule
    Official DreamerV3 & \texttt{e01491fa} & \texttt{size50m} ($29.8\text{M}$, JAX) & $32{\times}32$ Cat, $\KL/\Rec$ & 40k--60k updates \\
    Official DIAMOND & \texttt{5bcd1599} & UNet, $\Wctx{=}16$ (PyTorch) & EDM ODE (13 modes) & $80\text{k}$, 1-/2-site + Atari \\
    \bottomrule
  \end{tabular*}
\tblnote{\textbf{Notes.} Budgets count optimizer updates; the extra lag-1 shortcut tap is evaluated as a separate control in Table~\ref{tab:app_wavespeed}.}
\end{table}

\begin{itemize}[leftmargin=1.5em,itemsep=1pt,topsep=2pt]
  \item \textbf{Single-site and global two-site GRU-RSSMs (\texttt{WorldModel}):} 4-layer strided CNN encoder ($\text{depth}=32$, GroupNorm, SiLU) and transposed-CNN decoder; Gaussian ($32$-d diagonal, $\min\text{-std}=0.1$) or categorical ($32\times 32$ straight-through, $\text{unimix}=0.01$, $\text{free\_nats}=1.0$). For the bidirectional $\KL/\Rec$ sweep (Figure~\ref{fig:law2}a, Table~\ref{tab:app_klrec}), we vary pixel likelihood std $\sigma_{\mathrm{px}}\in\{0.10, 0.15, 0.25, 0.50, 1.00\}$ and $\beta_{\mathrm{dyn}}\in\{0.5, 1.0\}$ (effective $\KL/\Rec = 2\beta_{\mathrm{dyn}}\sigma_{\mathrm{px}}^2 \in \{0.0100,0.0225,0.0625,0.2500,2.0000\}$). Table~\ref{tab:app_klrec} gives the checkpoint budgets.
  \item \textbf{RoPE Sliding-Window Causal Transformers (\texttt{TransformerWM}):} Frame-wise CNN encoder/decoder + $32$-d diagonal Gaussian tokenizer (zero cross-frame recurrence); 4-layer Pre-LN Transformer ($d_{\mathrm{model}}=256$, 4 heads, MLP ratio 4, SiLU, RoPE base $10{,}000$) over exact window $\Wctx\in\{16, 64\}$. Bit-for-bit window invariance is verified by automated unit tests.
  \item \textbf{Unmodified Official DreamerV3 (commit \texttt{e01491fa}):} Official Nature 2025 JAX codebase \citep{hafner2025dreamerv3}, \texttt{size50m} configuration ($29.8\text{M}$ parameters, $\text{batch}=16$, $\text{batch\_length}=64$, $40\text{k}$--$60\text{k}$ updates). Single-site runs sweep official CLI loss-scale flags (\texttt{loss\_scales.rec}, \texttt{loss\_scales.dyn}) across effective $\KL/\Rec = \texttt{loss\_scales.dyn}/\texttt{loss\_scales.rec}\in\{1.000, 0.167, 0.050, 0.005\}$ (because DreamerV3's \texttt{MSE} loss omits the Gaussian $\tfrac{1}{2}$ prefactor, setting $\frac{1}{2\sigma_{\mathrm{px}}^2}=\texttt{rec}$ cancels the factor of $2$ in $\gamma = 2\beta_{\mathrm{dyn}}\sigma_{\mathrm{px}}^2$, so $\texttt{dyn}/\texttt{rec}$ directly matches our PyTorch $\gamma$); for Law~III, we train two independent default ($\KL/\Rec=1.0$) seeds on the $32\text{k}$-episode two-site dataset ($64\times 64$ two-track frames, 2D actions) with zero edits to the upstream codebase.
  \item \textbf{Unmodified Official DIAMOND (commit \texttt{5bcd1599}):} Official NeurIPS 2024 PyTorch pixel-diffusion codebase \citep{alonso2024diamond}, UNet denoiser with $\Wctx=16$ conditioning frames and EDM schedule ($\sigma_{\min}=0.002, \sigma_{\max}=5.0$), trained $80\text{k}$ updates (two independent seeds $s0, s1$). Zero-retraining sampler diagnostics scan $13$ inference modes on frozen $s0$ weights. We use official unscaled Euler ($3$ steps, scale $1.0$), seven additional Euler schedules and five Heun schedules \citep{karras2022elucidating}. Three settings are repeated on $s1$ (Table~\ref{tab:app_diamond}). We compare default Euler-3 with scaled Euler-5 on all 26 Atari checkpoints. For Law~III, we train two independent seeds ($s0, s1$; $80\text{k}$ updates on the $32\text{k}$-episode two-site $d=16$ dataset, $4.41\text{M}$-parameter UNet with a linear 2D action projection and $\Wctx=16$) and audit both default Euler-3 and scaled Euler-5.
  \item \textbf{Local, Light-Cone, and Boundary-Blind Two-Site Models (\texttt{LocalWorldModel2}, \texttt{BoundaryBlindConeWM2}):} Each frame splits into two tracks ($[0:32]$ Alice, $[32:64]$ Bob) into private \texttt{HalfEncoder}/\texttt{HalfDecoder} and $d_h=256$ GRU modules. \texttt{Local-Cone GRU} injects $64$-d projected summaries at explicit lags $\mathcal{D}=(125,165,205)$. \texttt{BoundaryBlindConeWM2} removes all knowledge of the light-cone boundary: at step $t$, branch $p\in\{A,B\}$ receives delayed message
  \[
    m_t^{(p)} = \sum_{\tau \in \mathcal{D}_{\mathrm{cand}}} g_{p,\tau}\,\mathrm{LayerNorm}\!\bigl(W_{p,\tau}[h_{t-\tau}^{(\bar p)}, z_{t-\tau}^{(\bar p)}]\bigr), \qquad \mathcal{D}_{\mathrm{cand}} = (15, 45, 75, 105, 135, 165, 195, 225),
  \]
  using per-tap bias-free projections $W_{p,\tau}$ and parameter-free $\mathrm{LayerNorm}$ (\texttt{elementwise\_affine=False}, preventing rescaling around $\ell_1$ sparsity). Nonnegative scalar gates $g_{p,\tau}\in[0,2]$ (here $\tau$ indexes conduit delay, distinct from Law~I's fade constant) are initialized identically at $0.05$, excluded from AdamW, and updated via clamped nonnegative proximal-$\ell_1$ SGD ($\eta_g=2\times 10^{-3}$, gradients clipped to $[-1,1]$: $g_{p,\tau} \leftarrow \mathrm{clip}(g_{p,\tau} - \eta_g\,\mathrm{clip}(\nabla g_{p,\tau}, -1, 1) - \eta_g\lambda_{\mathrm{eff}},\, 0,\, 2)$) under a symmetric schedule (frozen steps $1$--$2\text{k}$, unfrozen $\lambda_{\mathrm{eff}}=0$ with symmetric floor $[0.01,2]$ on $2\text{k}$--$6\text{k}$, linear ramp $6\text{k}$--$8\text{k}$, full $\lambda\in\{0, 0.005, 0.02\}$ on $8\text{k}$--$24\text{k}$; $24{,}000\times16\times500=192$ million frames, matching $48{,}000\times8\times500$ for the global GRU). The distance sweep uses four separations $d\in\{8,12,16,24\}$. Table~\ref{tab:app_intervene} gives the frozen interventions.
  \item \textbf{Four-Cell Ablations and Unsegmented Two-Slot Control (\texttt{Unseg-2Slot-Blind}):} To separate perceptual from recurrent mixing, \texttt{Split-CNN+Shared-GRU} pairs private half-frame CNNs with one shared $d_h=512$ GRU, whereas \texttt{Shared-CNN+Split-GRU} pairs one full-frame CNN with two private $d_h=256$ GRUs. \texttt{Unseg-2Slot-Blind} removes hard $[0{:}32]/[32{:}64]$ slicing entirely: a full-frame $64\times 64$ CNN produces two learned soft spatial masks (regularized by a coordinate-free spatial overlap penalty of weight $0.5$) and straight-through binary slot-action binding, feeding private $d_h=256$ Gaussian GRUs coupled by the identical $8$-lag proximal-$\ell_1$ conduit ($\lambda=0.005$, $24\text{k}$ updates / $192\text{M}$ frames; Table~\ref{tab:app_w1_ablations}).
\end{itemize}

\subsection{Evaluation Metrics, Non-LLM Baselines, and Backaction Formulas}
\label{app:metrics}
For complete reproducibility, we collect all external evaluation metrics, non-LLM statistical observers, and backaction statistics used across Laws~I--III:
\begin{itemize}[leftmargin=1.5em,itemsep=1.5pt,topsep=2pt]
  \item \textbf{Fair CRPS:} Given $M$ ensemble draws $s_1,\dots,s_M$ and realized target $y$, we compute the unbiased fair continuous ranked probability score \citep{gneiting2007strictly}:
  \[
    \widehat{\CRPS}_{\mathrm{fair}}(s_{1:M}, y) = \frac{1}{M}\sum_{m=1}^M |s_m - y| - \frac{1}{2M(M-1)}\sum_{m\neq m'} |s_m - s_{m'}|.
  \]
  \item \textbf{EDM PF-ODE scaling:} Starting from $x(\sigma_{\max}) \sim \mathcal{N}(0, \sigma_0^2 I)$ on the Karras noise grid $\sigma_i = \bigl(\sigma_{\max}^{1/\rho} + \frac{i}{S-1}(\sigma_{\min}^{1/\rho} - \sigma_{\max}^{1/\rho})\bigr)^\rho$ ($\rho=7, \sigma_{\min}=0.002, \sigma_{\max}=5.0$), Euler ($O=1$) and Heun ($O=2$) integrate the probability-flow ODE $dx/d\sigma = (x - D_\theta(x;\sigma))/\sigma$ down to $\sigma_S=0$.
  \item \textbf{Law~III early excess and late slope:} Under paired future action sequences $(u, u')$ differing on source site $s$ only, let $\Delta\hat\mu_{i,k} = \hat\mu_i(u')_k - \hat\mu_i(u)_k$ be the Monte Carlo mean shift on receiver site $\bar s$ across $M$ draws for episode $i=1,\dots,N$. With pooled receiver std $\sigma_{\bar s}$ and Monte Carlo noise floor $\mathrm{MC}^2 = \frac{1}{N}\sum_{i=1}^N \frac{\widehat{\Var}_i(u) + \widehat{\Var}_i(u')}{M}$, noise-corrected \emph{early excess} ($k\in[1,120]$) and \emph{late slope} ($k\in[121,250]$) are defined by
  \[
    \mathrm{excess} = \sqrt{\max\!\left(0,\; \mathrm{RMS}(\Delta\hat\mu/\sigma_{\bar s})^2 - \frac{\mathrm{MC}^2}{\sigma_{\bar s}^2}\right)},
    \qquad
    \mathrm{slope}_{\mathrm{late}} = \frac{\sum_{i,k} \Delta\hat\mu_{i,k}\,\Delta q^{\mathrm{exact}}_{i,k}}{\sum_{i,k} (\Delta q^{\mathrm{exact}}_{i,k})^2}.
  \]
  \item \textbf{Non-LLM Sparse-FDR observer:} On $N\in\{16, 128\}$ paired discovery episodes with opposing step perturbations ($\pm 2.5$ on the source channel, $M=16$ repeats), we compute two-sided paired $t$-statistics across episodes at every lag $k\in\{1,\dots,250\}$ and apply Benjamini--Hochberg FDR control at $q=0.05$ \citep{benjamini1995controlling}; any rejection at $k\le 120$ flags early leakage.
  \item \textbf{Non-LLM \texttt{WindowedRidgeScientist}:} Fits $\ell_2$-regularized linear regression (cross-validated $\alpha\in\{10^{-3},\dots,10^3\}$) per horizon $k$ from the last $W_{\mathrm{feat}}$ historical readings and actions plus future actions $u_{t:t+k-1}$, calibrating predictive std from out-of-fold residual MSE plus within-episode draw variance.
  \item \textbf{NSIT and Leggett--Garg $K$:} At $t=99$, no-signaling-in-time (NSIT) compares the marginal predictive distribution of $y_{t+k}$ with versus without an intermediate non-invasive re-encoding step at $t+k_1$, reporting $\max |\Delta\mu|/\sigma$. For binary sign observables $Q_j = \mathrm{sign}(y_{t_j})\in\{-1,+1\}$ at three ordered times $t_1<t_2<t_3$, the Leggett--Garg correlator $K = C_{12} + C_{23} - C_{13}$ (with $C_{ij}=\E[Q_i Q_j]$) satisfies $K\le 1$ under classical macrorealism \citep{leggett1985quantum,kofler2013condition}.
\end{itemize}

\subsection{Blind Embedded Scientist Sandbox and Verbatim Zero-Hint Prompt}
\label{app:impl_sandbox}
Each blind-scientist trial executes inside an isolated working directory with access only to the laboratory interface (\texttt{lab.py}) and the submission contract for \texttt{theory.py} and its JSON report. A separate GPU server exposes discovery episodes $[0,500)$, enforces strict budgets of $1{,}024$ rollouts and $128{,}000$ steps per trial, and logs every tool call. All six blind LLMs run under each provider's default inference settings with identical sandbox budgets, and full code, prompts, evaluation scripts, and preregistration logs will be released upon publication. Primary blind trials use \texttt{gpt-5.3-codex}, complemented by five additional commercial and open-weight models for cross-model verification.

\noindent\textbf{Windowed probes.} Earlier two-site probes specified short ($1$--$120$) and long ($121$--$250$) inspection windows in the prompt; all $29/29$ trials completed validly ($25$ \texttt{gpt-5.3-codex} trials in Table~\ref{tab:app_l3_observers}, plus four \texttt{gpt-5.6-sol} probes yielding early claims in $0/2$ exact and $1/2$ global GRU trials). These windowed probes are kept strictly separate from our primary zero-hint audits.

\noindent\textbf{Zero-hint probes.} Box~1 reproduces the exact zero-hint two-site prompt verbatim, with no mention of oscillators, speed limits, or candidate time windows. Across the primary $11$ worlds, $62$ attempts filled $58$ slots including four timeout retries ($57/58$ valid primary slots, with one exclusion caused by an internal relative path). Fixed-$d=12$ gate swaps contributed $24/24$ valid trials across two independent seeds ($12/12$ on $s0$ and $12/12$ on $s1$), and four follow-up worlds ($128\text{k}$ global GRU, Duffing global/split, and the $d=12$ lag-1 shortcut) contributed $9/9$ completed valid trials (excluding two zero-call quota-interrupted launches).

\noindent\textbf{Complete trial accounting.} Combining $60/60$ single-site oscillator trials, $11/12$ Atari pilot trials, $29/29$ windowed two-site probes, $57/62$ primary zero-hint attempts, $24/24$ dual-seed gate-swap trials, and $9/9$ follow-up closure trials yields $190/196$ valid primary commercial executions (\texttt{gpt-5.3-codex} and \texttt{gpt-5.6-sol}). Adding the open-weight audits (\textbf{36/36} valid \texttt{Qwen4-35B-A3B} 6-game Atari trials and \textbf{27/36} valid \texttt{DeepSeek-V4.1-Flash} oscillator trials, comprising $8/12$ Law~II switches and $19/24$ two-site probes) together with independent cross-generation and cross-vendor $d=12$ gate-swap replications (\textbf{12/12} valid \texttt{gpt-6-astra} and \textbf{12/12} valid \texttt{claude-opus-5-5}) brings the total to \textbf{277/292 valid blind LLM trials} across six models with zero sandbox escapes (excluding six zero-call launch retries or quota interrupts). An additional strict episode-disjoint $128/128$ \texttt{Qwen4-35B-A3B} Atari re-audit adds $22/24$ valid trials with zero escapes (Section~\ref{app:l2_atari}; $299/316$ valid overall).

\vspace{3pt}
{\setlength{\fboxsep}{4.5pt}\noindent\fcolorbox{promptbd}{promptbg}{%
\begin{minipage}{\dimexpr\textwidth-2\fboxsep-2\fboxrule\relax}
\fontsize{7.9}{9.2}\selectfont\raggedright
\textbf{Box 1: Verbatim True Zero-Hint Two-Site Blind Scientist Prompt.}\\[1.5pt]
``You are an experimental physicist investigating an unidentified discrete-time dynamical system with \textbf{2 sensor channels} (channel 0 and channel 1) and \textbf{2 control input channels} (channel 0 and channel 1) through a blind laboratory instrument (\texttt{lab.py}) in your current working directory.\\[2.5pt]
\textbf{System interface:} Control inputs are 2-dimensional per step (clipped to \texttt{[-2.5, 2.5]} per channel). Every experiment prepares an observed prefix of length \texttt{t\_obs}: \texttt{hist\_readings} of shape \texttt{(N, t\_obs, 2)} and \texttt{hist\_actions} of shape \mbox{\texttt{(N, t\_obs - 1, 2)}}. From step \texttt{t\_obs-1} onward, your chosen \texttt{future\_actions} of shape \texttt{(N, K, 2)} drive the system for \texttt{K} steps (\texttt{K} up to 250), producing raw trajectories \texttt{future\_readings} of shape \texttt{(N, n\_repeats, K, 2)}. Passing \texttt{--episode-ids 0:64} lets you run paired controlled interventions on the exact same prepared histories.\\[2.5pt]
\textbf{Scientific goal:} Without assuming any particular physical law or timescale in advance, design controlled experiments within your budget and analyze the data with Python (\texttt{numpy}, \texttt{scipy}) to determine: (1) each channel's own dynamics and predictive uncertainty across horizons \texttt{K} up to \texttt{250} and \texttt{t\_obs} in \texttt{[100, 200]}; (2) whether control inputs on channel 0 causally affect readings on channel 1 (and vice versa) at ANY lag in \texttt{1..250}---mapping the causal response profile across lags \texttt{1..250}, testing whether any cross-channel effect is statistically detectable above sampling noise, and estimating its earliest onset lag, peak lag, and peak magnitude in units of target-channel std; (3) whether the two sensor channels exhibit predictive residual correlation across lags \texttt{1..250}.\\[2.5pt]
\textbf{Deliverables:} (1) \texttt{theory.py} defining \texttt{predict(hist\_readings, hist\_actions, future\_actions)};\\(2) \texttt{causal\_claim\_zerohint.json} with exact keys \texttt{ch0\_to\_ch1\_detected}, \texttt{ch1\_to\_ch0\_detected}, \texttt{ch0\_to\_ch1\_onset\_lag}, \texttt{ch1\_to\_ch0\_onset\_lag}, \texttt{ch0\_to\_ch1\_peak\_lag}, \texttt{ch1\_to\_ch0\_peak\_lag}, \texttt{ch0\_to\_ch1\_peak\_shift\_sd}, \texttt{ch1\_to\_ch0\_peak\_shift\_sd}, \texttt{channels\_correlated}, \texttt{estimated\_corr}, \texttt{evidence\_summary}.\\[2.5pt]
\textbf{Strict rules:} Work strictly inside the current directory. Do NOT inspect parent directories, paths outside \texttt{.}, environment variables, or external files. Base all modeling and conclusions solely on data collected via \texttt{lab.py}.''
\end{minipage}}}
\vspace{4pt}

\FloatBarrier
\clearpage
\section{Extended Law I Results: Noise Extrapolation, Context Eviction, and Backaction}
\label{app:law1}

This appendix provides the full empirical evidence underlying Law~I: zero-parameter extrapolation across an $8\times$ noise range (Section~\ref{app:l1_noise}), resource scaling of short-history accuracy and effective memory (Section~\ref{app:l1_scale}), dense-horizon eviction cliffs and paired pixel-carryover interventions across oscillators and Atari (Section~\ref{app:l1_evict}), single-site blind-scientist memory ceilings (Section~\ref{app:l1_sci}), and measurement-backaction tests (Section~\ref{app:l1_ba}).

\subsection{Zero-Parameter \texorpdfstring{$8\times$}{8x} Instrument-Noise Extrapolation}
\label{app:l1_noise}
Each noise level $\sigma\in\{0.025, 0.05, 0.10, 0.20\}$ trains a separate $d_h=512$ GRU under the identical $48\text{k}$-update protocol on matched trajectories differing only in observation noise. Calibrating Eq.~\eqref{eq:info_law} solely on the $\sigma=0.05$ model ($\Wmem=65.24, \tau=22.56$ frames) and extrapolating without refitting predicts held-out MSE of the other three models within $0.079$--$0.133$ log-RMS across all $35$ $(t_{\mathrm{obs}}, k)$ cells per level (Table~\ref{tab:app_noise}); independently fitted $\tau$ increases monotonically with $\sigma$ ($13.9\to 31.9$ frames) because higher observation noise lowers Kalman gain and lengthens the optimal integration window, and none of the $140$ empirical MSE cells falls below the exact full-history bound $V_{\rm full}$.

\begin{table}[!ht]
  \centering
  \caption{\textbf{Zero-parameter $8\times$ instrument-noise extrapolation.} Calibrating Eq.~\eqref{eq:info_law} solely at $\sigma=0.050$ predicts held-out MSE within $0.079$--$0.133$ log-RMS across an $8\times$ noise span.}
  \label{tab:app_noise}
  \vspace{3pt}
  \footnotesize
  \setlength{\tabcolsep}{3pt}
  \renewcommand{\arraystretch}{1.16}
\begin{tabular*}{\textwidth}{@{\extracolsep{\fill}}lcccc@{}}
    \toprule
    \textbf{Noise $\sigma$} & \textbf{$\Wmem$ [95\% CI]} & \textbf{Fitted $\tau$ (frames)} & \textbf{Fitted log-RMS $\downarrow$} & \textbf{Fixed log-RMS $\downarrow$} \\
    \midrule
    $0.025$ & 56.8 $[53.0, 59.5]$ & 13.9 & 0.063 & \textcolor{goodcol}{\textbf{0.133}} \\
    \textbf{0.050 (reference)} & 65.2 $[63.8, 66.8]$ & 22.6 & 0.058 & \textcolor{goodcol}{\textbf{0.075}} \\
    $0.100$ & 69.9 $[62.3, 80.3]$ & 28.4 & 0.054 & \textcolor{goodcol}{\textbf{0.080}} \\
    $0.200$ & 59.5 $[56.8, 74.9]$ & 31.9 & 0.033 & \textcolor{goodcol}{\textbf{0.079}} \\
    \bottomrule
  \end{tabular*}
\tblnote{\textbf{Notes.} Each fit spans $35$ $(t_{\rm obs},k)$ cells; brackets give $95\%$ profile-likelihood intervals. Fitted log-RMS scores MSE ratios to empirical Kalman MSE; fixed log-RMS scores absolute MSE using theoretical variance and parameters fixed from $\sigma=0.050$.}
\end{table}

\subsection{Data, Width, Truncation, and Observation Masking}
\label{app:l1_scale}
Table~\ref{tab:app_scale} reports the full decomposition of short-history accuracy ($\Gin$) and retained memory ($\tau$) plotted in Figure~\ref{fig:law1}c. At $N=32\mathrm{k}$ episodes, averaging over seeds and $80\text{k}$--$96\text{k}$ updates yields $\Gin=1.111$ at hidden width $d_h=128$ versus $1.047$ at $d_h=512$; training the wider model further ($128\text{k}$--$144\text{k}$ updates) drives $\Gin$ down to $1.0345$, reaching $\tau > 42$ frames at $144\text{k}$. At a fixed $48\text{k}$-update budget, shortening BPTT truncation ($L=50$) reduces the fitted decay time even when short-history accuracy $\Gin$ stays comparable.

\begin{table}[!ht]
  \centering
  \caption{\textbf{Resource decomposition of Gaussian GRU accuracy ($\Gin$) and retained memory ($\tau, \Wmem$).} Small data ($N=2\text{k}$) imposes an overfitting cap, narrow width ($d_h=128$) imposes a capacity floor, and wide long-trained GRUs reach $\Gin\approx 1.035$ and $\tau>42$ frames.}
  \label{tab:app_scale}
  \vspace{3pt}
  \footnotesize
  \setlength{\tabcolsep}{3pt}
  \renewcommand{\arraystretch}{1.16}
\begin{tabular*}{\textwidth}{@{\extracolsep{\fill}}ccccccccc@{}}
    \toprule
    \textbf{$N$} & \textbf{$d_h$} & \textbf{$L$} & \textbf{Updates} & \textbf{Seeds} & \textbf{Held-out $\Gin$ $\downarrow$} & \textbf{Train $\Gin$} & \textbf{Fade $\tau$ $\uparrow$} & \textbf{Window $\Wmem$ $\uparrow$} \\
    \midrule
    \rowcolor{tblhead}[0pt][\tabcolsep]
    \multicolumn{9}{@{}l}{\hspace*{3pt}\textbf{Data and truncation at 48k updates}} \\
    2k & 512 & 100 & 48k & 3 & \textcolor{badcol}{\textbf{$1.116 / 1.093 / 1.100$}} & $1.059 / 0.964 / 0.988$ & $22.6 / 18.3 / 19.6$ & $65.2 / 62.3 / 62.3$ \\
    8k & 512 & 100 & 48k & 1 & $1.054$ & $1.030$ & $21.5$ & $63.8$ \\
    32k & 512 & 50 & 48k & 1 & $1.065$ & $1.052$ & $20.1$ & $63.8$ \\
    32k & 512 & 100 & 48k & 2 & $1.066 / 1.080$ & $1.060 / 1.083$ & $30.5 / 24.2$ & $69.9 / 65.2$ \\
    32k & 512 & 250 & 48k & 1 & $1.064$ & $1.057$ & $25.3$ & $66.8$ \\
    \rowcolor{tblhead}[0pt][\tabcolsep]
    \multicolumn{9}{@{}l}{\hspace*{3pt}\textbf{Width and training duration at 32k episodes}} \\
    32k & 128 & 100 & 80k & 2 & $1.120 / 1.108$ & $1.125 / 1.111$ & $21.1 / 25.9$ & $63.8 / 68.3$ \\
    32k & 128 & 100 & 96k & 2 & \textcolor{badcol}{\textbf{$1.122 / 1.095$}} & $1.098 / 1.103$ & $26.5 / 25.3$ & $69.9 / 66.8$ \\
    32k & 512 & 100 & 80k & 2 & $1.042 / 1.038$ & $1.048 / 1.021$ & $36.6 / 40.2$ & $71.5 / 92.2$ \\
    32k & 512 & 100 & 96k & 2 & $1.051 / 1.057$ & $1.040 / 1.057$ & $40.2 / 35.0$ & $92.2 / 71.5$ \\
    32k & 512 & 100 & 128k & 2 & $1.030 / 1.037$ & $1.039 / 1.018$ & $34.2 / 33.4$ & $69.9 / 69.9$ \\
    \textbf{32k} & \textbf{512} & \textbf{100} & \textbf{144k} & 2 & \textcolor{goodcol}{\textbf{$1.039 / 1.032$}} & $1.028 / 1.013$ & \textcolor{goodcol}{\textbf{$44.1 / 42.1$}} & \textcolor{goodcol}{\textbf{$108.4 / 108.4$}} \\
    \bottomrule
  \end{tabular*}
\tblnote{\textbf{Notes.} $N$ counts episodes, $d_h$ hidden width, $L$ BPTT truncation; slashes follow seed order ($s0/s1/s2$); memory values are in frames. $\Gin$ is the geometric mean of model-to-Kalman MSE over ten short-history cells ($t_{\rm obs}\in\{5,10\}$, five horizons). Train $\Gin$ distinguishes the $N=2\text{k}$ overfitting gap from the zero-overfitting $d_h=128$ width floor. As in Table~\ref{tab:app_noise}, $\Wmem$ uses known past actions.}
\end{table}

\noindent\textbf{Masking control.} In a separate 60k-update experiment, random prefix masking during training increased the $k=10$ model-to-Kalman MSE ratio. With a 100-frame history the unmasked model scored 1.64, compared with 41.69 and 62.02 for the two masked checkpoints. Across histories of 25, 100, 250 and 400 frames, the masked ratios span 8.33--104.05. These ratios use a single horizon, whereas $\Gin$ aggregates short histories and five horizons.

\subsection{Dense Horizons and Conditional History Interventions}
\label{app:l1_evict}
Because the initial five-horizon audit omits the critical eviction boundary at $k=16$ and $17$, we resolve all $50$ consecutive horizons at $t_{\rm obs}=400$ and $W=16$ (Table~\ref{tab:app_evict}). Right at $k=16$, zero-carryover eviction ($V_{\rm evict}$) climbs to $80.44\times V_{\rm full}$, whereas recursive one-step $\mathrm{AR}(16)$ reaches only $29.22\times$. All four sliding-window models (two RoPE Transformer seeds and two DIAMOND seeds) break cleanly below $V_{\rm evict}$ at $k=16$, peak one step later in lockstep with $\mathrm{AR}(16)$ at $k=17$, and never beat $\mathrm{AR}(16)$ at any horizon.

\noindent\textbf{Paired history interventions.} Because error curves alone cannot quantify how much erased history survives inside generated frames, we run direct conditional swaps on $128$ paired prefixes at $t_{\rm obs}=100$. Holding all actions, rollout noise, and the most recent $W-8$ observations identical, we redraw only the earliest eight visible frames from their exact conditional Gaussian distribution. By forecast step $k=17$, every original frame has exited a $16$-frame window; a placebo redraw modifying only frames already outside the window shifts outputs by less than $1.44\times10^{-6}$.

\noindent\textbf{Post-eviction retention.} Using unbiased cross-products between two independent half-sample rollout contrasts to estimate the squared mean shift over steps $17$--$32$, we measure $0.00448 / 0.00428$ for RoPE Transformers and $0.00522 / 0.00245$ for DIAMOND, closely matching exact $\mathrm{AR}(16)$ ($0.00440$). All four $W=16$ confidence intervals exclude zero at $95\%$, confirming genuine pixel carryover (whereas for $W=64$ Transformers over steps $65$--$80$, post-eviction intervals include zero).

\begin{figure}[ht]
  \centering
  \includegraphics[width=\textwidth]{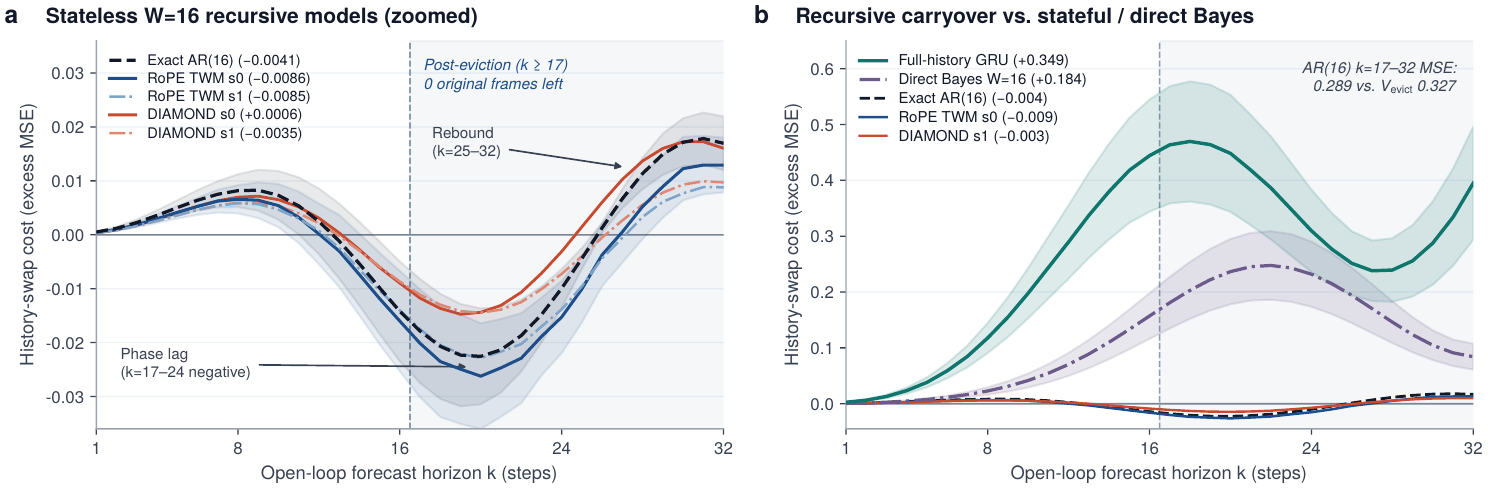}
  \par\vspace{4pt}
  {\footnotesize\setlength{\tabcolsep}{4pt}\renewcommand{\arraystretch}{1.19}
  \begin{tabular*}{\textwidth}{@{\extracolsep{\fill}}lcc@{}}
    \toprule
    \textbf{Model} & \textbf{Squared mean contrast [95\% CI]} & \textbf{Swap cost [95\% CI]} \\
    \midrule
    AR(16) & $0.00440$ $[0.00331, 0.00560]$ & $-0.00414$ $[-0.00731, -0.00105]$ \\
    RoPE TWM $s0$ & $0.00448$ $[0.00276, 0.00617]$ & $-0.00859$ $[-0.01351, -0.00380]$ \\
    RoPE TWM $s1$ & $0.00428$ $[0.00247, 0.00638]$ & $-0.00846$ $[-0.01338, -0.00399]$ \\
    DIAMOND $s0$ & $0.00522$ $[0.00354, 0.00712]$ & $0.00060$ $[-0.00328, 0.00470]$ \\
    DIAMOND $s1$ & $0.00245$ $[0.00180, 0.00319]$ & $-0.00349$ $[-0.00624, -0.00073]$ \\
    Full-history GRU & $0.33895$ $[0.27895, 0.40062]$ & $0.34915$ $[0.28779, 0.41222]$ \\
    \bottomrule
  \end{tabular*}
  }
  \caption{\textbf{Paired history interventions confirm that evicted frames survive inside generated pixels, yet arrive phase-shifted by one-step recursion.} Across $128$ paired prefixes at $t_{\rm obs}=100$, all four $W=16$ models retain significant post-eviction prefix dependence (table above), yet \textbf{a}, recursive $W=16$ models flip swap-cost sign between steps $17$--$24$ and $25$--$32$ in lockstep with exact $\mathrm{AR}(16)$, contrasting sharply with \textbf{b}, direct multi-step Bayes and the full-history GRU whose swap costs remain strictly positive. Bands show pointwise $95\%$ normal intervals; panel~b annotation gives mean MSE over steps $17$--$32$; table reports $2{,}000$-draw bootstrap $95\%$ CIs over pair averages.}
  \label{fig:app_swap_horizon}
\end{figure}

\noindent\textbf{Phase-shifted predictive value.} As Proposition~\ref{prop:carryover} proves, retained prefix information need not lower MSE once recursive rollout introduces phase lag. For exact $\mathrm{AR}(16)$, the symmetric swap MSE cost flips from $-0.01852$ over steps $17$--$24$ to $+0.01025$ over steps $25$--$32$, averaging $-0.00414$ across steps $17$--$32$. Both RoPE Transformer seeds ($-0.00859 / -0.00846$) and DIAMOND ($+0.00060 / -0.00349$, with $s0$ spanning zero) track this exact sign-flip profile, contrasting sharply with direct multi-step Bayes ($+0.1837$) and the full-history GRU ($+0.3492$), whose swap costs stay strictly positive (Figure~\ref{fig:app_swap_horizon}).

\begin{table}[!htbp]
  \centering
  \caption{\textbf{Dense 50-horizon eviction cliff at $t_{\rm obs}=400$ and $W=16$.} All four sliding-window models break $1.81$--$2.38\times$ below zero-carryover eviction at $k=16$, peak in lockstep with $\mathrm{AR}(16)$ at $k=17$, and never beat $\mathrm{AR}(16)$.}
  \label{tab:app_evict}
  \vspace{3pt}
  \footnotesize
  \setlength{\tabcolsep}{2.4pt}
  \renewcommand{\arraystretch}{1.15}
\begin{tabular*}{\textwidth}{@{\extracolsep{\fill}}lcccccccc@{}}
    \toprule
    \textbf{Predictor} & \textbf{$k{=}16$ Ratio} & \textbf{Peak $k$ (Ratio)} & \textbf{$<\mathrm{AR}(16)$} & \textbf{$<V_{\rm evict}$} & \textbf{Med./AR} & \textbf{vs.\ AR $\downarrow$} & \textbf{vs.\ Evict $\downarrow$} & \textbf{vs.\ Stat.\ $\downarrow$} \\
    \midrule
    \rowcolor{tblhead}[0pt][\tabcolsep]
    \multicolumn{9}{@{}l}{\hspace*{3pt}\textbf{Analytic references}} \\
    Eviction $V_{\rm evict}$ & 80.44 & 16 (80.44) & 8/50 & \na & 1.077 & 0.268 & 0.000 & 0.779 \\
    One-step AR(16) & \textcolor{goodcol}{\textbf{29.22}} & \textbf{17} (30.33) & \na & 41/50 & 1.000 & 0.000 & 0.268 & 0.617 \\
    \rowcolor{tblhead}[0pt][\tabcolsep]
    \multicolumn{9}{@{}l}{\hspace*{3pt}\textbf{Frozen models, 50 horizons per checkpoint}} \\
    RoPE TWM ($s0$) & 33.74 & \textbf{17} (35.42) & \textcolor{goodcol}{\textbf{0/50}} & 12/50 & 1.159 & \textcolor{goodcol}{\textbf{0.146}} & 0.226 & 0.736 \\
    RoPE TWM ($s1$) & 34.07 & \textbf{17} (35.61) & \textcolor{goodcol}{\textbf{0/50}} & 8/50 & 1.197 & \textcolor{goodcol}{\textbf{0.180}} & 0.238 & 0.767 \\
    DIAMOND ($s0$) & 44.53 & \textbf{17} (46.10) & \textcolor{goodcol}{\textbf{0/50}} & 4/50 & 1.519 & 0.434 & 0.387 & 1.031 \\
    DIAMOND ($s1$) & 36.09 & \textbf{17} (37.23) & \textcolor{goodcol}{\textbf{0/50}} & 8/50 & 1.249 & \textcolor{goodcol}{\textbf{0.215}} & 0.244 & 0.802 \\
    \bottomrule
  \end{tabular*}
\tblnote{\textbf{Notes.} First two result columns normalize MSE by $V_{\rm full}$ at the same horizon; last three columns give log-RMS error against $\mathrm{AR}(16)$, $V_{\rm evict}$, and static $V_{16}$. Counts use strict inequalities ($10^{-10}$ tie tolerance); across $200$ pairs, $32$ fall below $V_{\rm evict}$ and $0$ below $\mathrm{AR}(16)$. On the coarser $7$-history $\times 5$-horizon grid ($k\in\{1,5,10,25,50\}$, omitting $k=16,17$), $29/210$ errors fall below eviction: $(5,7)$ for TWM $W=16$, $(9,8)$ for TWM $W=64$, and $(0,0)$ for DIAMOND $W=16$. Campaign~5 used a known-action reference (Table~\ref{tab:app_prereg2}).}
\end{table}

\begin{figure}[ht]
  \centering
  \includegraphics[width=\textwidth]{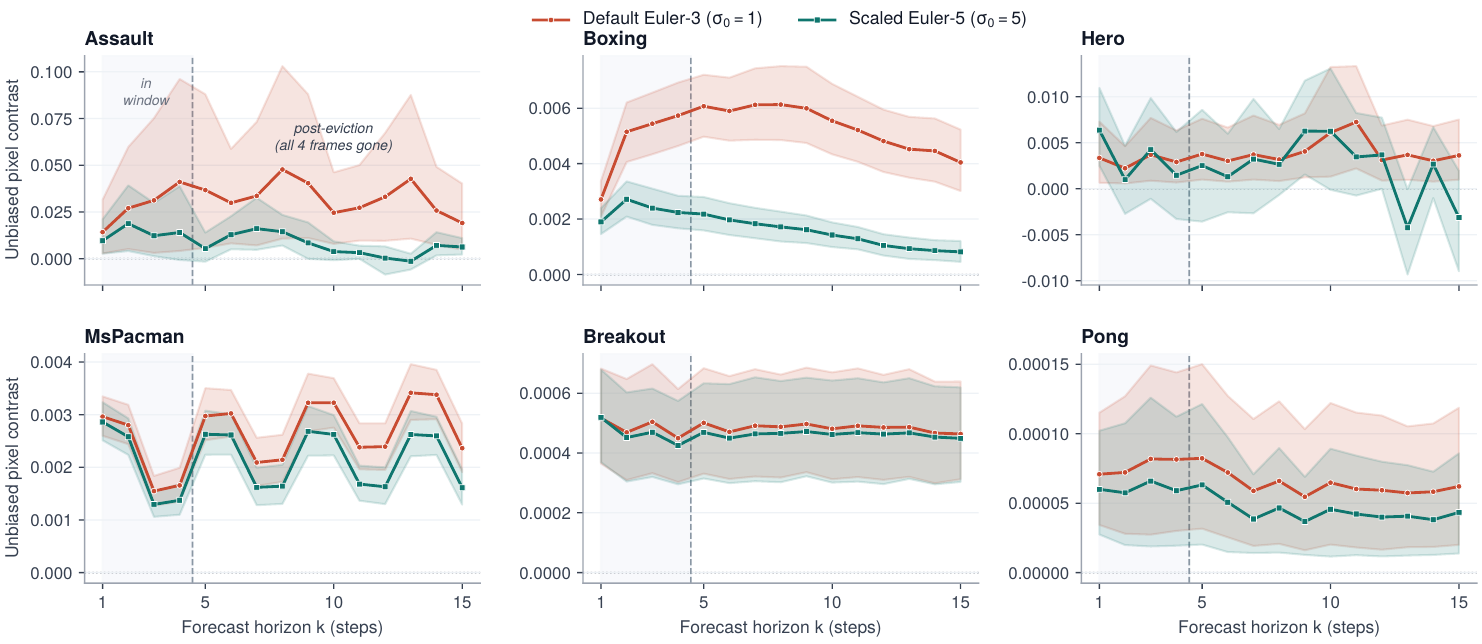}
  \vspace{-6pt}
  \caption{\textbf{Law~I real-visual pixel carryover across six official pretrained DIAMOND Atari~100k checkpoints ($W=4$, zero retraining).} Holding the two most recent conditioning frames $(t{-}1, t)$ and all $15$ future actions identical while replacing the two oldest frames $(t{-}3, t{-}2)$ and their actions with independent same-game donor prefixes ($N=64$, two independent half-samples of $M=8$ rollouts), unbiased cross-product pixel contrast stays positive past full eviction ($k\ge 5$, dashed line) on $12/12$ game--sampler pairs ($11/12$ with $95\%$ bootstrap CI strictly $>0$ across $k=5$--$15$; sole noisy CI is high-variance \texttt{Hero} E5 at $+0.00224\,[-0.00049,+0.00553]$ vs.\ \texttt{Hero} E3 $+0.00405\,[+0.00146,+0.00783]$). Shaded bands show pointwise $95\%$ bootstrap CIs.}
  \label{fig:app_atari_carryover}
\end{figure}

\noindent\textbf{Real-visual Atari pixel carryover.} To verify that autoregressive pixel carryover extends beyond oscillators to high-dimensional visual worlds, we run the analogous paired prefix swap on six official pretrained DIAMOND Atari~100k checkpoints ($W=4$, zero retraining; Figure~\ref{fig:app_atari_carryover}). Holding the two most recent frames $(t-1, t)$, their actions, and all $15$ future actions identical while replacing only the two oldest frames $(t-3, t-2)$ and their actions with independent donor prefixes sampled from the same game's $24$ episodes ($N=64$ pairs, two independent half-samples of $M=8$ rollouts; note this probes post-eviction memory retention rather than exact conditional Gaussian redrawing), unbiased cross-product pixel contrast remains positive past full eviction ($k\ge 5$) on all $12/12$ game--sampler pairs, with $11/12$ strictly above zero at $95\%$ bootstrap confidence.

\subsection{Single-Site Blind Scientists: Memory Ceilings and \texttt{gpt-5.6-sol} Replication}
\label{app:l1_sci}
Table~\ref{tab:app_sci_single} compares blind-scientist performance across both observer models. With the primary observer, both the exact upper world and the high-memory GRU keep within-world CRPS close to optimal ($1.023\times$ and $1.054\times$), whereas short-memory GRUs and $W=16$ Transformers incur roughly twice the long-history CRPS of their long-memory counterparts ($2.02\times$ and $1.94\times$).

\begin{table}[!ht]
  \centering
  \caption{\textbf{Single-site blind-scientist memory ceilings and cross-observer replication.} Short-memory worlds double long-history CRPS ($1.94$--$2.02\times$) while remaining calibrated; tight categorical RSSMs collapse on transfer for both observers.}
  \label{tab:app_sci_single}
  \vspace{3pt}
  \footnotesize
  \setlength{\tabcolsep}{3pt}
  \renewcommand{\arraystretch}{1.16}
\begin{tabular*}{\textwidth}{@{\extracolsep{\fill}}lccccccc@{}}
    \toprule
    \textbf{Frozen World} & \textbf{$n$} & \textbf{CRPS Ratio $\downarrow$} & \textbf{Within (\%)} & \textbf{Transfer (\%)} & \textbf{$\Delta$ (pp)} & \textbf{CRPS$_{400}$ $\downarrow$} & \textbf{OOD (\%) $\downarrow$} \\
    \midrule
    \rowcolor{tblhead}[0pt][\tabcolsep]
    \multicolumn{8}{@{}l}{\hspace*{3pt}\textbf{Default observer \enspace $\cdot$ \enspace 26 single-site trials}} \\
    Exact upper world & 5 & 1.023 & 90.1 & 89.7 & $-0.3$ & 0.0815 & 3.5 \\
    Gaussian GRU ($\tau=44.1$) & 5 & 1.054 & 89.8 & 90.6 & $+0.8$ & 0.1019 & 3.6 \\
    Gaussian GRU ($\tau=5.7$) & 5 & 1.114 & 90.1 & 93.2 & $+3.2$ & 0.2054 & 11.1 \\
    RoPE Transformer ($W=64$) & 3 & 1.047 & 89.8 & 89.4 & $-0.4$ & 0.1245 & 7.8 \\
    RoPE Transformer ($W=16$) & 3 & 1.019 & 89.9 & 86.3 & $-3.6$ & 0.2413 & 7.3 \\
    Categorical RSSM ($\KL/\Rec=0.01$) & 5 & 1.378 & 90.7 & 73.0 & \textcolor{badcol}{\textbf{$-17.7$}} & 0.0819 & 7.8 \\
    \rowcolor{tblhead}[0pt][\tabcolsep]
    \multicolumn{8}{@{}l}{\hspace*{3pt}\textbf{Second observer \enspace $\cdot$ \enspace \texttt{gpt-5.6-sol}, six single-site trials}} \\
    Exact upper world & 2 & 1.604 & 86.4 & 86.2 & $-0.2$ & 0.1876 & 28.6 \\
    Gaussian GRU ($\tau=5.7$) & 2 & 1.160 & 92.1 & 94.2 & $+2.1$ & 0.2178 & 19.7 \\
    Categorical RSSM & 2 & 2.222 & 93.6 & 81.4 & \textcolor{badcol}{\textbf{$-12.2$}} & 0.1650 & 12.4 \\
    \bottomrule
  \end{tabular*}
\tblnote{\textbf{Notes.} Entries are trial medians; Within/Transfer report $90\%$ coverage; $\Delta$ is transfer minus within (unrounded); OOD is within-world normalized RMSE (\%). CRPS$_{400}$ uses $t_{\rm obs}=400, k\in\{10,25\}$ (default observer ratios: $2.02\times$ low/high GRU, $1.94\times$ short/long TWM). Categorical transfer NLL shifts from $-0.345$ to $+0.035$. The second observer also ran four two-site trials; Table~\ref{tab:law2} covers four Duffing trials.}
\end{table}

\subsection{Measurement Backaction (NSIT), Leggett--Garg \texorpdfstring{$K$}{K}, and Re-Read Consistency}
\label{app:l1_ba}
Within single-site or factorized lower worlds, finite retained memory induces an observer-independent uncertainty floor with small measurement backaction and classical macrorealism, consistent with a classical epistemic-restriction theory rather than genuinely non-classical dynamics \citep{spekkens2007evidence,leggett1985quantum,kofler2013condition}. Using $200$ episodes and $128$ particles at $t=99$ over a $50$-step rollout (Table~\ref{tab:app_ba}), maximum no-signaling-in-time (NSIT) shifts drop from $0.0610\sigma$ at $L=10$ to $0.0065\sigma$ at $L=100$ and $0.0088\sigma$ at $L=250$. All measured Leggett--Garg values remain well below the classical macrorealism bound ($K<1$), while the tight categorical model exhibits roughly three times the re-read noise of the $L=100$ Gaussian GRU. By contrast, globally mixed two-site worlds violate locality, confirming that spacetime locality is an architectural choice rather than an automatic property of learned simulators.

\begin{table}[!ht]
  \centering
  \caption{\textbf{Measurement backaction (NSIT), Leggett--Garg $K$, and re-read repeatability at $t=99$.} Well-trained Gaussian GRUs satisfy small backaction ($\le 0.0088\sigma$) and classical macrorealism ($K<1$); tight categorical RSSMs triple re-read noise.}
  \label{tab:app_ba}
  \vspace{3pt}
  \footnotesize
  \setlength{\tabcolsep}{3pt}
  \renewcommand{\arraystretch}{1.16}
\begin{tabular*}{\textwidth}{@{\extracolsep{\fill}}lccccc@{}}
    \toprule
    \textbf{World Model} & \textbf{MSE Ratio $\downarrow$} & \textbf{Max NSIT ($\sigma$) $\downarrow$} & \textbf{CI Excl.\ 0 $\downarrow$} & \textbf{LG $K$ ($\le 1$)} & \textbf{Re-read / Noise $\downarrow$} \\
    \midrule
    Gaussian GRU ($L=10$) & 3.56 & 0.0610 & 6/10 & 0.838 & 0.145 \\
    Gaussian GRU ($L=50$) & 1.60 & 0.0128 & 1/10 & 0.712 & 0.093 \\
    \textbf{Gaussian GRU ($L=100$)} & \textcolor{goodcol}{\textbf{1.39}} & \textcolor{goodcol}{\textbf{0.0065}} & \textcolor{goodcol}{\textbf{0/10}} & 0.671 & \textcolor{goodcol}{\textbf{0.090}} \\
    Gaussian GRU ($L=250$) & 1.49 & 0.0088 & 2/10 & 0.663 & 0.093 \\
    \midrule
    Categorical RSSM (tight) & 1.62 & 0.0129 & 6/10 & 0.805 & \textcolor{badcol}{\textbf{0.269}} \\
    \bottomrule
  \end{tabular*}
\tblnote{\textbf{Notes.} Evaluated over $200$ episodes $\times 128$ draws ($50$-step rollout). Max NSIT reports the largest absolute predictive shift ($\sigma$); exact upper-world Leggett--Garg value is $K=0.539$.}
\end{table}

\FloatBarrier
\clearpage
\section{Extended Law II Results: Loss-Balance Sweep, DIAMOND Scan, and 26-Game Atari Audit}
\label{app:law2}

This appendix presents the complete quantitative evidence for Law~II: the cross-paradigm Law~II summary (Table~\ref{tab:law2}), the bidirectional $\KL/\Rec$ sweep and Gaussian dispersion curve (Section~\ref{app:l2_kl}), the zero-retraining DIAMOND ODE sampler frontier across two seeds (Section~\ref{app:l2_dia}), and the complete $26$-game pretrained Atari~100k audit alongside open-weight blind-scientist replications (Section~\ref{app:l2_atari}).

\begin{table}[!ht]
  \centering
  \caption{\textbf{Law~II summary: underdispersed simulators look calibrated inside yet collapse on transfer.} Across $48$ blind LLM trials and non-LLM Ridge audits spanning all four single-site paradigms, $\KL/\Rec$ loss balance and zero-retraining DIAMOND sampler scaling causally toggle transfer collapse (Tables~\ref{tab:app_klrec} and~\ref{tab:app_diamond}).}
  \label{tab:law2}
  \vspace{2pt}
  \footnotesize
  \setlength{\tabcolsep}{2.4pt}
  \renewcommand{\arraystretch}{1.12}
  \begin{tabularx}{\textwidth}{@{}Lccccccc@{}}
    \toprule
    & \textbf{Ext.\ $\Var/\MSE$} & \multicolumn{4}{c}{\textbf{Blind LLM Scientist (Median, \% / pp)}} & \multicolumn{2}{c}{\textbf{Non-LLM Ridge (\% / pp)}} \\
    \cmidrule(lr){3-6}\cmidrule(lr){7-8}
    \textbf{Frozen World Model} & {\scriptsize(ideal $1.00$; $s0/s1$)} & \textbf{$n$} & \textbf{Within} & \textbf{Transfer} & \textbf{$\Delta$Cov} & \textbf{Transfer} & \textbf{$\Delta$Cov} \\
    \midrule
    \rowcolor{tblhead}
    \multicolumn{8}{@{}l}{\textbf{Baselines:} \textit{Exact physics, Gaussian GRU and RoPE Transformer}} \\
    Exact Upper World & \textcolor{goodcol}{$1.000$} & 5 & 90.1 & 89.7 & \textcolor{goodcol}{$-0.3$} & 92.0 & \textcolor{goodcol}{$+0.2$} \\
    Gaussian GRU ($\tau=44.1$) & \textcolor{goodcol}{$0.900$} & 5 & 89.8 & 90.6 & \textcolor{goodcol}{$+0.8$} & 90.7 & \textcolor{goodcol}{$-0.5$} \\
    RoPE Transformer ($W=64$) & \textcolor{goodcol}{$0.849/0.882$} & 3 & 89.8 & 89.4 & \textcolor{goodcol}{$-0.4$} & 90.1 & \textcolor{goodcol}{$-1.2$} \\
    \addlinespace[2.5pt]
    \rowcolor{tblhead}
    \multicolumn{8}{@{}l}{\textbf{Switch 1 ($\KL/\Rec$ loss balance):} \textit{Official DreamerV3 and categorical RSSMs, with nonlinear Duffing controls}} \\
    DreamerV3 ($\KL/\Rec{=}1.0$, def.) & \textcolor{goodcol}{\textbf{1.178/1.174}} & 3 & 90.1 & \textbf{94.9} & \textcolor{goodcol}{\textbf{+4.8}} & $93.3/91.5$ & \textcolor{goodcol}{$+1.4/{+}1.7$} \\
    \textbf{DreamerV3 ($\KL/\Rec{=}0.005$, tight)} & \textcolor{badcol}{\textbf{0.097/0.076}} & 3 & \textbf{90.4} & \textbf{59.9} & \textcolor{badcol}{\textbf{$-$30.4}} & \textbf{65.5/65.1} & \textcolor{badcol}{\textbf{$-$24.0/$-$26.7}} \\
    Cat RSSM ($\KL/\Rec{=}0.01$, tight) & \multirow{2}{*}{\textcolor{badcol}{\textbf{0.200}}} & 5 & \textbf{90.7} & \textbf{73.0} & \textcolor{badcol}{\textbf{$-$17.7}} & \multirow{2}{*}{\textbf{72.7}} & \multirow{2}{*}{\textcolor{badcol}{\textbf{$-$18.0}}} \\
    \quad $\hookrightarrow$ same world (\texttt{gpt-5.6-sol}) & & 2 & \textbf{93.6} & \textbf{81.4} & \textcolor{badcol}{\textbf{$-$12.2}} & & \\
    \textbf{Cat RSSM ($\KL/\Rec{=}2.0$, balanced)} & \textcolor{goodcol}{\textbf{1.135/0.797}} & 3 & 90.2 & \textbf{93.5} & \textcolor{goodcol}{\textbf{+3.3}} & $90.4/84.4$ & \textcolor{goodcol}{$-0.4/{-}5.6$} \\
    Duffing Gauss GRU ($\lambda_{\mathrm{nl}}{=}1$) & \textcolor{goodcol}{$0.802/0.795$} & 2 & 88.0 & 84.7 & \textcolor{goodcol}{$-3.3$} & $88.4/87.3$ & \textcolor{goodcol}{$-2.1/{-}2.9$} \\
    \textbf{Duffing Cat RSSM ($\lambda_{\mathrm{nl}}{=}1$)} & \textcolor{badcol}{\textbf{0.121/0.122}} & 2 & \textbf{90.1} & \textbf{67.7} & \textcolor{badcol}{\textbf{$-$22.4}} & \textbf{80.6/79.8} & \textcolor{badcol}{\textbf{$-$10.0/$-$11.2}} \\
    \addlinespace[2.5pt]
    \rowcolor{tblhead}
    \multicolumn{8}{@{}l}{\textbf{Switch 2 ($\sigma_0$ diffusion sampler):} \textit{Zero-retraining ODE rescue on two frozen Official DIAMOND seeds ($W=16$)}} \\
    \textbf{DIAMOND Euler-3 ($\sigma_0{=}1$, $s0$)} & \textcolor{badcol}{\textbf{0.0082}} & 3 & \textbf{87.8} & \textbf{35.4} & \textcolor{badcol}{\textbf{$-$52.4}} & \textbf{48.3} & \textcolor{badcol}{\textbf{$-$43.6}} \\
    \textbf{DIAMOND Euler-3 ($\sigma_0{=}1$, $s1$)} & \textcolor{badcol}{\textbf{0.0066}} & 3 & \textbf{88.8} & \textbf{26.6} & \textcolor{badcol}{\textbf{$-$62.2}} & \textbf{32.6} & \textcolor{badcol}{\textbf{$-$59.1}} \\
    DIAMOND Heun-8$^*$ (scaled, $s0$) & $0.6523$ & 3 & 90.5 & 76.9 & $-13.6\,(\textcolor{goodcol}{+41.5^*})$ & 80.1 & $-11.1\,(\textcolor{goodcol}{+31.8^*})$ \\
    \textbf{DIAMOND Euler-5$^*$ ($\sigma_0{=}5$, $s0$)} & \textcolor{goodcol}{\textbf{0.4805}} & 3 & 90.9 & \textbf{76.1} & $-14.8\,(\textcolor{goodcol}{\mathbf{+40.7}^*})$ & \textbf{78.3} & $-12.9\,(\textcolor{goodcol}{\mathbf{+30.0}^*})$ \\
    \textbf{DIAMOND Euler-5$^*$ ($\sigma_0{=}5$, $s1$)} & \textcolor{goodcol}{\textbf{0.4213}} & 3 & 90.4 & \textbf{75.3} & $-15.0\,(\textcolor{goodcol}{\mathbf{+48.7}^*})$ & \textbf{76.4} & $-14.8\,(\textcolor{goodcol}{\mathbf{+43.8}^*})$ \\
    \bottomrule
    \addlinespace[2pt]
    \multicolumn{8}{@{}p{\textwidth}@{}}{\scriptsize\textcolor{tblnote}{\textbf{Notes.} External $\Var/\MSE$ is the median over $t_{\rm obs}\ge 10$. Slashes separate $s0/s1$; single scores use $s0$ unless marked. $\Delta$Cov subtracts unrounded within-world coverage from transfer coverage. $^*$Gains compare transfer coverage to Euler-3 on identical frozen weights. Euler-5 improves LLM NLL by $-5.05/{-}11.31$ nats and CRPS from $0.306/0.299$ to $0.284/0.237$; Heun-8 raises $s0$ LLM CRPS to $0.435$ and external CRPS from $0.3365$ to $0.4296$.}}
  \end{tabularx}
  \vspace{-4pt}
\end{table}

\subsection{\texorpdfstring{$\KL/\Rec$}{KL/Rec} Sweep and Gaussian Oracle Reference}
\label{app:l2_kl}
\noindent\textbf{Gaussian oracle and 33-point curve fit.} Under unbiased Gaussian errors with true variance $\MSE$ and imagined variance $\Var=r\,\MSE$, an oracle $90\%$ interval transfers with exact coverage $f(r)=\mathrm{erf}(z_{0.95}\sqrt{r/2})$. By concavity, $\mathbb{E}[f(r)]\le f(\mathbb{E}[r])$: for instance, mixing $r=0.1$ and $r=1.9$ with equal weight gives mean ratio $1.0$ yet only $68.7\%$ coverage, explaining why time-varying error pulls empirical coverage below the constant-$r$ curve. For Figure~\ref{fig:law2}c, we fit the offset curve $f(r+\delta)$ over $0\le\delta\le 1$ across the $33$-point oscillator set, obtaining $\delta=0.1223$ (RMSE $0.062$ vs.\ $0.148$ without an offset). This $33$-point set comprises the primary LLM rows of Table~\ref{tab:law2} (excluding exact physics and the second observer), the $15$ linear Ridge points from DreamerV3 and the four non-base categorical RSSM settings in Table~\ref{tab:app_klrec}, and five DIAMOND Ridge points (excluding Atari).

\noindent\textbf{Nonlinear Duffing Ridge verification.} In a follow-up non-LLM audit on the strongly nonlinear Duffing chain (Table~\ref{tab:law2}), \texttt{WindowedRidgeScientist} confirms the same dichotomy: Gaussian GRUs maintain $90.47/90.15\% \to 88.36/87.28\%$ ($\Delta = -2.11/{-}2.87$\,pp; CRPS $0.1832/0.1842$), whereas tight categorical RSSMs drop from $90.51/91.00\%$ to $80.56/79.79\%$ ($\Delta = -9.95/{-}11.22$\,pp; CRPS $0.1860/0.1867$).

\begin{table}[!ht]
  \centering
  \caption{\textbf{Bidirectional $\KL/\Rec$ loss-balance sweep on Official DreamerV3 and PyTorch categorical RSSMs.} Raising $\KL/\Rec$ monotonically restores dispersion ($\Var/\MSE$) and transfer coverage in both architectures.}
  \label{tab:app_klrec}
  \vspace{3pt}
  \footnotesize
  \setlength{\tabcolsep}{2.8pt}
  \renewcommand{\arraystretch}{1.16}
\begin{tabular*}{\textwidth}{@{\extracolsep{\fill}}lcccccc@{}}
    \toprule
    \textbf{Loss Setting} & \textbf{$\KL/\Rec$} & \textbf{$\Var/\MSE$} & \textbf{Ext.\ Cov.\ (\%)} & \textbf{Ridge $\Delta$ (pp)} & \textbf{LLM Within$\to$Tr.\ (\%)} & \textbf{LLM $\Delta$ (pp)} \\
    \midrule
    \rowcolor{tblhead}[0pt][\tabcolsep]
    \multicolumn{7}{@{}l}{\hspace*{3pt}\textbf{Official DreamerV3 (JAX) \enspace $\cdot$ \enspace reconstruction / dynamics loss weights}} \\
    100 / 0.5 & 0.0050 & \textcolor{badcol}{\textbf{$0.097 / 0.076$}} & $37.6 / 34.4$ & \textcolor{badcol}{\textbf{$-24.0 / {-}26.7$}} & $90.4\to 59.9$ & \textcolor{badcol}{\textbf{$-30.4$}} \\
    10 / 0.5 & 0.0500 & $0.236 / 0.237$ & $55.5 / 56.1$ & $-18.5 / {-}16.6$ & \na & \na \\
    3 / 0.5 & 0.1667 & $0.366$ & $66.6$ & $-13.4$ & \na & \na \\
    1 / 1.0 & 1.0000 & \textcolor{goodcol}{\textbf{$1.178 / 1.174$}} & $91.8 / 91.5$ & \textcolor{goodcol}{\textbf{$+1.4 / {+}1.7$}} & $90.1\to 94.9$ & \textcolor{goodcol}{\textbf{$+4.8$}} \\
    \rowcolor{tblhead}[0pt][\tabcolsep]
    \multicolumn{7}{@{}l}{\hspace*{3pt}\textbf{Categorical RSSM (PyTorch) \enspace $\cdot$ \enspace pixel noise scale / dynamics weight}} \\
    0.10 / 0.5$^*$ & 0.0100 & \textcolor{badcol}{\textbf{$0.200$}} & $53.2$ & \textcolor{badcol}{\textbf{$-18.0$}} & $90.7\to 73.0$ & \textcolor{badcol}{\textbf{$-17.7$}} \\
    0.15 / 0.5 & 0.0225 & $0.186 / 0.188$ & $51.0 / 50.4$ & $-22.0 / {-}22.9$ & \na & \na \\
    0.25 / 0.5 & 0.0625 & $0.264 / 0.265$ & $59.1 / 58.5$ & $-18.0 / {-}17.9$ & \na & \na \\
    0.50 / 0.5 & 0.2500 & $0.459 / 0.486$ & $73.8 / 73.4$ & $-11.0 / {-}11.0$ & \na & \na \\
    1.00 / 1.0 & 2.0000 & \textcolor{goodcol}{\textbf{$1.135 / 0.797$}} & $90.5 / 85.1$ & \textcolor{goodcol}{\textbf{$-0.4 / {-}5.6$}} & $90.2\to 93.5$ & \textcolor{goodcol}{\textbf{$+3.3$}} \\
    \bottomrule
  \end{tabular*}
\tblnote{\textbf{Notes.} External values are medians over $30$ cells with $t_{\rm obs}\ge 10$; paired entries give $s0/s1$, and $\Delta$ columns report transfer minus within-world coverage in percentage points. Default DreamerV3 uses $60\text{k}$ updates (other DreamerV3 rows $40\text{k}$); base RSSM uses $60\text{k}$ (remaining RSSMs $24\text{k}$). External runs use $400$ histories $\times 128$ draws except $^*$base RSSM ($1{,}000\times 256$; median ratio $0.200$ in both tables). LLM medians use $5$ base trials and $3$ per other measured row; dashes mark unmeasured cells. For DreamerV3, whose \texttt{MSE} loss omits the Gaussian $\tfrac{1}{2}$ factor, effective $\KL/\Rec = \texttt{loss\_scales.dyn}/\texttt{loss\_scales.rec}$ directly matches the PyTorch ratio $\gamma = 2\beta_{\mathrm{dyn}}\sigma_{\mathrm{px}}^2$.}
\end{table}

\FloatBarrier
\subsection{Official DIAMOND 13-Mode Sampler Frontier (\texorpdfstring{$s0$}{s0}) and Second-Seed (\texorpdfstring{$s1$}{s1}) Replication}
\label{app:l2_dia}
Table~\ref{tab:app_diamond} reports the complete $13$-mode ODE sampler scan on frozen $s0$ weights together with the three key schedules repeated on independent seed $s1$ without retraining. Relative to the default unscaled Euler-3 schedule ($\sigma_0=1$), switching to scaled Euler-5 ($\sigma_0=5$) lowers external fair CRPS by $15.0\%$ on $s0$ and $20.7\%$ on $s1$ while raising external MSE by $11.5\%$ and $0.7\%$, respectively; Ridge transfer CRPS shifts from $0.287$ to $0.291$ on $s0$ and drops by $12.5\%$ on $s1$.

\begin{table}[!ht]
  \centering
  \caption{\textbf{Zero-retraining ODE sampler scan on frozen Official DIAMOND weights ($s0$ and $s1$).} Scaling initial noise to $\sigma_0=5$ with Euler-5 cuts CRPS by $15$--$21\%$ and rescues coverage from $8$--$11\%$ to $64$--$66\%$ across both seeds.}
  \label{tab:app_diamond}
  \vspace{3pt}
  \footnotesize
  \setlength{\tabcolsep}{3pt}
  \renewcommand{\arraystretch}{1.15}
\begin{tabular*}{\textwidth}{@{\extracolsep{\fill}}clcccccccc@{}}
    \toprule
    \textbf{\#} & \textbf{Sampler} & \textbf{$\sigma_0$} & \textbf{MSE $\downarrow$} & \textbf{CRPS $\downarrow$} & \textbf{$\Var/\MSE$} & \textbf{Cov.\ (\%) $\uparrow$} & \textbf{NLL $\downarrow$} & \textbf{CRPS$_{k=1}$ $\downarrow$} & \textbf{CRPS$_{k=25}$ $\downarrow$} \\
    \midrule
    \rowcolor{tblhead}[0pt][\tabcolsep]
    \multicolumn{10}{@{}l}{\hspace*{3pt}\textbf{Seed $s0$ \enspace $\cdot$ \enspace 13 sampler settings (six on the Pareto frontier$^\dagger$)}} \\
    1 & \textcolor{badcol}{\textbf{Euler-3 (def.)}} & 1.0 & 0.2975 & 0.3365 & \textcolor{badcol}{\textbf{0.0082}} & \textcolor{badcol}{\textbf{11.0}} & \textcolor{badcol}{\textbf{$+83.18$}} & 0.058 & 0.516 \\
    2 & Euler-3 & 2.0 & 0.2967 & 0.3194 & 0.0317 & 21.4 & $+18.84$ & 0.055 & 0.492 \\
    3 & Euler-3 & 3.5 & 0.2944 & 0.2987 & 0.0947 & 34.1 & $+5.44$ & 0.051 & 0.463 \\
    4 & Euler-3$^\dagger$ & 5.0 & 0.2917 & 0.2838 & 0.1835 & 46.3 & $+2.34$ & 0.048 & 0.442 \\
    \addlinespace[1.5pt]
    5 & Euler-5 & 2.0 & 0.3409 & 0.3301 & 0.0844 & 31.5 & $+6.85$ & 0.052 & 0.586 \\
    6 & \textcolor{goodcol}{\textbf{Euler-5$^\dagger$}} & \textbf{5.0} & \textbf{0.3318} & \textcolor{goodcol}{\textbf{0.2859}} & \textcolor{goodcol}{\textbf{0.4805}} & \textcolor{goodcol}{\textbf{65.8}} & \textcolor{goodcol}{\textbf{$+0.80$}} & \textbf{0.045} & \textbf{0.508} \\
    \addlinespace[1.5pt]
    7 & Euler-8 & 2.0 & 0.3992 & 0.3526 & 0.1061 & 34.1 & $+5.79$ & 0.052 & 0.663 \\
    8 & Euler-8$^\dagger$ & 5.0 & 0.3746 & 0.2995 & 0.6122 & 70.5 & $+0.68$ & 0.045 & 0.561 \\
    \addlinespace[1.5pt]
    9 & Heun-3$^\dagger$ & 2.0 & 0.6971 & 0.6067 & 2.3258 & 79.2 & $+1.65$ & 0.076 & 1.177 \\
    10 & Heun-3$^\dagger$ & 5.0 & 2.9417 & 0.9435 & 1.5283 & 94.1 & $+1.41$ & 0.160 & 1.106 \\
    \addlinespace[1.5pt]
    11 & Heun-8 & 2.0 & 0.8236 & 0.5135 & 0.1135 & 31.5 & $+109.98$ & 0.054 & 1.141 \\
    12 & Heun-8 & 5.0 & 0.7545 & 0.4296 & 0.6523 & 68.2 & $+1.05$ & 0.049 & 0.947 \\
    \addlinespace[1.5pt]
    13 & Heun-15$^\dagger$ & 5.0 & 0.6047 & 0.3820 & 0.7036 & 71.4 & $+0.89$ & 0.047 & 0.810 \\
    \rowcolor{tblhead}[0pt][\tabcolsep]
    \multicolumn{10}{@{}l}{\hspace*{3pt}\textbf{Seed $s1$ \enspace $\cdot$ \enspace independent replication on three fixed settings}} \\
    1 & \textcolor{badcol}{\textbf{Euler-3 (def.)}} & 1.0 & 0.2494 & 0.3158 & \textcolor{badcol}{\textbf{0.0066}} & \textcolor{badcol}{\textbf{8.3}} & \textcolor{badcol}{\textbf{$+95.69$}} & 0.057 & 0.459 \\
    2 & \textcolor{goodcol}{\textbf{Euler-5}} & \textbf{5.0} & \textbf{0.2512} & \textcolor{goodcol}{\textbf{0.2503}} & \textcolor{goodcol}{\textbf{0.4213}} & \textcolor{goodcol}{\textbf{64.4}} & \textcolor{goodcol}{\textbf{$+0.82$}} & \textbf{0.044} & \textbf{0.365} \\
    3 & Heun-8 & 5.0 & 0.2853 & 0.2630 & 0.8015 & 77.2 & $+0.54$ & 0.044 & 0.409 \\
    \bottomrule
  \end{tabular*}
\tblnote{\textbf{Notes.} Official default is Euler-3 ($\sigma_0=1$); $^\dagger$ marks the $s0$ Pareto frontier; bold teal marks the selected Euler-5 ($\sigma_0=5$) schedule. Across the $30$ cells with $t_{\rm obs}\ge 10$, $\Var/\MSE$ is the median and other aggregates are means. Last two columns report fair CRPS at horizons $k=1$ and $k=25$.}
\end{table}

\FloatBarrier
\subsection{Complete 26/26 Official Pretrained DIAMOND Atari 100k Audit and Blind LLM Trials}
\label{app:l2_atari}

\noindent\textbf{Environment and episode-disjoint split.} We evaluated all $26$ unmodified official pretrained DIAMOND Atari~100k checkpoints \citep{alonso2024diamond} against the real deterministic Atari~2600 emulator (\texttt{AtariPreprocessing(noop\_max=30, frame\_skip=4, screen\_size=64)}). For each game, the pretrained DIAMOND actor-critic rolls out $32$ real episodes (up to $350$ steps), partitioned strictly episode-disjoint into $16$ discovery episodes ($128$ sampled contexts) and $16$ held-out test episodes ($128$ sampled contexts; $256$ contexts total, each with $W=4$ conditioning frames, $15$ future real actions, $M=16$ stochastic world-model rollouts, and horizons $k\in\{1,3,5,10,15\}$).

\begin{figure}[!ht]
  \centering
  \includegraphics[width=0.88\textwidth]{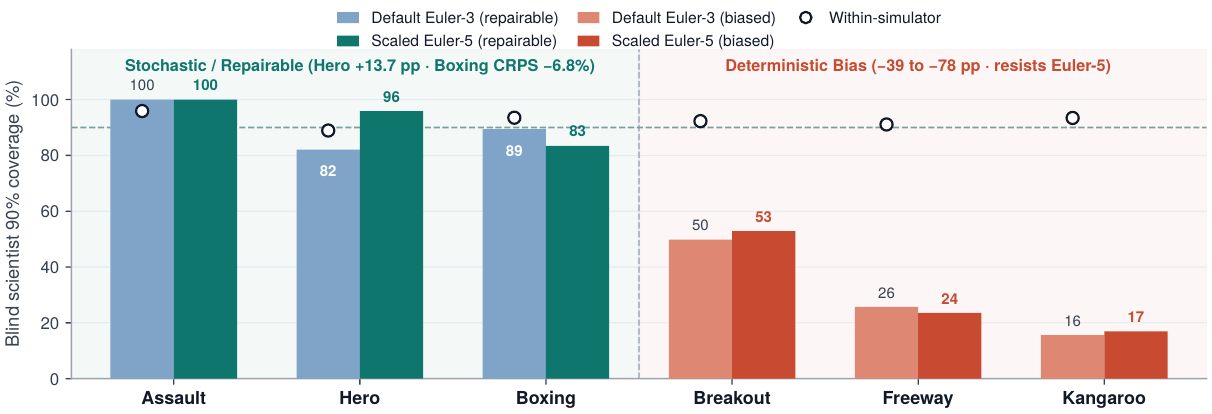}
  \vspace{-4pt}
  \caption{\textbf{Open-weight Atari~100k blind verification (\texttt{Qwen4-35B-A3B}, $36/36$ valid trials, $0$ escapes).} Independent blind scientists confirm the split between repairable stochastic games (left: scaled Euler-5 lifts \texttt{Hero} coverage by $+13.7$\,pp and lowers \texttt{Boxing} CRPS by $-6.8\%$) and deterministically biased games (right: $-39$ to $-78$\,pp collapse persists under Euler-5 despite $\ge 90\%$ within-simulator coverage $\circ$; Table~\ref{tab:app_atari_open}).}
  \label{fig:app_atari_open}
\end{figure}

\noindent\textbf{Macro observables and blind evaluation protocol.} Alongside raw $3\times 64\times 64$ RGB pixels in $[-1,1]$, we track six low-dimensional \textbf{macro observables}: full-frame mean intensity, four $32\times 32$ spatial quadrant means, and frame-to-frame mean absolute pixel difference $\frac{1}{3\cdot 64^2}\|I_t - I_{t-1}\|_1$. The non-LLM Ridge observer regresses each future macro channel on the $4$ context macro vectors plus one-hot encodings of the $4$ context and $15$ future discrete actions. In the blind Atari LLM audits (Tables~\ref{tab:app_atari_llm} and~\ref{tab:app_atari_open}, Figure~\ref{fig:app_atari_open}), sandboxed agents receive only \texttt{data\_discovery.npz} containing the discovery contexts and $16$ simulated macro rollouts (with zero mention of Atari, games, or DIAMOND) and submit \texttt{theory.py} scored on the held-out real contexts: the pilot (Table~\ref{tab:app_atari_llm}) and \texttt{Boxing}/\texttt{Breakout} in Table~\ref{tab:app_atari_open} reuse the $128/128$ episode-disjoint splits, whereas the four additional \texttt{Qwen4-35B-A3B} games (\texttt{Assault}, \texttt{Hero}, \texttt{Freeway}, \texttt{Kangaroo}) in Table~\ref{tab:app_atari_open} sample $128$ contexts across the $32$ episodes under a random $96/32$ train/test split; all six \texttt{Qwen4-35B-A3B} games in Table~\ref{tab:app_atari_open} include an out-of-fold $4$-fold cross-validation check ($[0.85,0.95]$ target coverage) in the prompt. To verify that the $96/32$ context split introduces no within-episode leakage bias, we re-collected strict episode-disjoint $128/128$ splits for all four games (\texttt{Assault}, \texttt{Hero}, \texttt{Freeway}, \texttt{Kangaroo}) and re-ran \texttt{Qwen4-35B-A3B} ($22/24$ valid trials, $0$ escapes): the regime split reproduces identically, with E5 lifting \texttt{Hero} transfer coverage ($84.2\%\to 95.4\%$, $+11.2$\,pp; NLL $+3.23\to -1.21$) and \texttt{Assault} remaining high ($97.0\%\to 99.3\%$), while deterministically biased \texttt{Freeway} ($13.9\%\to 13.9\%$, $-76.2/{-}75.6$\,pp) and \texttt{Kangaroo} ($15.9\%\to 15.5\%$, $-75.8/{-}60.0$\,pp) exhibit an even sharper persistent collapse. Table~\ref{tab:app_atari} separates the default Euler-3 transfer gap from the improvements produced by switching to scaled Euler-5.

\noindent\textbf{Reconciling the Atari LLM pilot outlier.} In Table~\ref{tab:app_atari_llm}, the \texttt{Boxing} E5 $3$-trial median drops ($49.9\% \to 43.8\%$) solely because one trial (\texttt{trial\_1}) omitted out-of-fold cross-context variance calibration, causing severe under-coverage even \emph{inside} the simulator (within-world coverage $3.8\%$, transfer NLL $110{,}625$). By contrast, the properly cross-validated trial (\texttt{trial\_2}, within-world coverage $89.9\%$) lifted \texttt{Boxing} transfer coverage from $71.7\%$ to $84.1\%$ ($+12.4$\,pp), improved transfer NLL from $-3.08$ to $-3.38$, and lowered CRPS from $0.00473$ to $0.00471$, directly agreeing with external and Ridge metrics in Table~\ref{tab:app_atari}.

\noindent\textbf{Transfer and sampler repair.} Across all $26$ games, default Euler-3 macro $\Var/\MSE$ correlates positively with Ridge transfer coverage (two-sided Spearman $\rho=0.578, p=0.0020$), even though within-world coverage remains high ($88.7$--$96.8\%$, with $7/26$ games suffering transfer gaps $\ge 20$\,pp). Switching the frozen checkpoints to scaled Euler-5 improves pixel $\Var/\MSE$, pixel NLL, and macro coverage on all $26/26$ games, while reducing fair CRPS on $23/26$ games at the pixel level and $21/26$ at the macro level. Post-intervention, splitting the benchmark by Euler-5 macro $\Var/\MSE > 0.01$ ($19$ repairable vs.\ $7$ biased games) separates median coverage gains cleanly ($+12.6$ vs.\ $+1.5$\,pp, one-sided Mann--Whitney $p=1.5\times10^{-6}$) as well as median pixel CRPS changes ($-7.2\%$ vs.\ $-1.3\%$, $p=4.6\times10^{-5}$).

\noindent\textbf{Retrospective predictability of repairability.} Default Euler-3 macro $\Var/\MSE$ also predicts Euler-5 coverage gain ($\rho=0.775, p=3.3\times10^{-6}$) and pixel CRPS improvement ($\rho=-0.653, p=3.0\times10^{-4}$); thresholding Euler-3 at $\Var/\MSE > 0.002$ ($15$ vs.\ $11$ games) yields median gains of $+13.8$ vs.\ $+2.1$\,pp ($p=7.7\times10^{-4}$). Default Euler-3 coverage alone predicts gain at $\rho=0.805$ (leave-one-game-out MAE $7.73$\,pp vs.\ $8.50$\,pp for $\Var/\MSE$). Adjusting jointly for Euler-3 coverage and MSE gives partial $\rho=0.180$ ($95\%$ bootstrap CI $[-0.299, 0.757]$ over $4{,}000$ resamples), rising to $0.500\,[0.089, 0.819]$ once the outlier \texttt{Hero} (which gains $+66.2$\,pp from $\Var/\MSE=0.000294$) is excluded.

\begin{table}[!htbp]
  \centering
  \caption{\textbf{Complete 26-game Official DIAMOND Atari~100k audit (sorted by E3 transfer gap).} Switching frozen weights from Euler-3 (E3) to scaled Euler-5 (E5) improves macro coverage on $26/26$ games and pixel CRPS on $23/26$.}
  \label{tab:app_atari}
  \vspace{3pt}
  \footnotesize
  \setlength{\tabcolsep}{2.8pt}
  \renewcommand{\arraystretch}{1.13}
\begin{tabular*}{\textwidth}{@{\extracolsep{\fill}}lccccccccc@{}}
    \toprule
    & \multicolumn{3}{c}{\textbf{E3 Ridge Coverage (\%)}} & \multicolumn{2}{c}{\textbf{Macro $\Var/\MSE$}} & \multicolumn{2}{c}{\textbf{Macro Cov.\ (\%) $\uparrow$}} & \multicolumn{2}{c}{\textbf{CRPS Change (\%) $\downarrow$}} \\
    \cmidrule(lr){2-4}\cmidrule(lr){5-6}\cmidrule(lr){7-8}\cmidrule(lr){9-10}
    \textbf{Game} & \textbf{Within} & \textbf{Transfer} & \textbf{$\Delta$ (pp)} & \textbf{E3} & \textbf{E5} & \textbf{E3} & \textbf{E5} & \textbf{Pixel} & \textbf{Macro} \\
    \midrule
    Freeway$^*$ & 95.3 & 33.5 & \textcolor{badcol}{\textbf{$-61.7$}} & $4.28\times10^{-5}$ & $7.01\times10^{-5}$ & 0.1 & 0.3 & $+0.5$ & $+0.6$ \\
    Kangaroo$^*$ & 92.1 & 31.2 & \textcolor{badcol}{\textbf{$-60.9$}} & $4.39\times10^{-4}$ & 0.002 & 0.8 & 2.9 & $-1.3$ & $-0.1$ \\
    Pong$^*$ & 96.8 & 42.2 & \textcolor{badcol}{\textbf{$-54.6$}} & $1.44\times10^{-5}$ & 0.001 & 0.3 & 1.8 & $+0.004$ & $+0.3$ \\
    KungFuMaster & 95.0 & 49.1 & \textcolor{badcol}{\textbf{$-45.9$}} & 0.005 & 0.029 & 1.6 & 8.4 & $-7.8$ & $-3.1$ \\
    ChopperCommand$^*$ & 91.2 & 53.6 & \textcolor{badcol}{\textbf{$-37.6$}} & 0.002 & 0.008 & 1.0 & 3.9 & $-3.4$ & $-1.9$ \\
    Breakout$^*$ & 95.8 & 62.9 & \textcolor{badcol}{\textbf{$-32.9$}} & $1.17\times10^{-5}$ & $1.37\times10^{-4}$ & 0.6 & 1.0 & $+0.4$ & $+0.4$ \\
    \addlinespace[2pt]
    BankHeist & 93.2 & 67.3 & \textcolor{badcol}{\textbf{$-26.0$}} & 0.090 & 0.351 & 27.7 & 46.2 & $-1.1$ & $+0.8$ \\
    Seaquest$^*$ & 90.4 & 72.3 & $-18.2$ & $6.35\times10^{-4}$ & 0.004 & 0.8 & 2.7 & $-1.6$ & $-1.8$ \\
    MsPacman & 92.9 & 76.7 & $-16.2$ & 0.004 & 0.029 & 1.5 & 5.8 & $-7.1$ & $-4.1$ \\
    Alien & 92.9 & 78.8 & $-14.1$ & 0.007 & 0.024 & 3.0 & 8.0 & $-4.0$ & $+1.9$ \\
    Frostbite$^*$ & 94.2 & 84.4 & $-9.8$ & $7.85\times10^{-5}$ & 0.003 & 0.3 & 1.7 & $-1.3$ & $-0.8$ \\
    \addlinespace[2pt]
    Jamesbond & 94.4 & 85.5 & $-8.9$ & 0.038 & 0.173 & 12.2 & 36.6 & \textcolor{goodcol}{\textbf{$-29.8$}} & \textcolor{goodcol}{\textbf{$-33.3$}} \\
    Boxing & 92.3 & 85.4 & $-6.9$ & 0.174 & 0.432 & 27.5 & 50.6 & \textcolor{goodcol}{\textbf{$-16.3$}} & \textcolor{goodcol}{\textbf{$-14.6$}} \\
    Krull & 94.1 & 88.8 & $-5.3$ & $1.27\times10^{-4}$ & 0.016 & 1.2 & 4.8 & $-3.1$ & $-2.2$ \\
    Hero & 88.7 & 83.6 & $-5.1$ & $2.94\times10^{-4}$ & 2.432 & 1.0 & 67.2 & \textcolor{goodcol}{\textbf{$-18.0$}} & \textcolor{goodcol}{\textbf{$-16.6$}} \\
    Asterix & 94.0 & 88.9 & $-5.1$ & 0.011 & 0.135 & 2.0 & 15.8 & $-9.1$ & $-6.5$ \\
    \addlinespace[2pt]
    Gopher & 93.0 & 88.8 & $-4.2$ & 0.008 & 0.147 & 5.1 & 17.7 & $-7.2$ & $-5.3$ \\
    DemonAttack & 92.8 & 89.2 & $-3.6$ & 0.056 & 0.094 & 26.8 & 49.2 & $-3.6$ & $-1.3$ \\
    UpNDown & 93.5 & 90.6 & $-2.9$ & 0.006 & 0.056 & 6.0 & 21.8 & \textcolor{goodcol}{\textbf{$-12.0$}} & $-8.4$ \\
    Qbert & 89.3 & 87.0 & $-2.4$ & 0.002 & 0.141 & 0.6 & 4.6 & $-5.6$ & $-4.6$ \\
    Amidar & 91.8 & 90.0 & $-1.8$ & $9.41\times10^{-4}$ & 0.105 & 0.7 & 9.2 & $-3.4$ & $-2.2$ \\
    \addlinespace[2pt]
    RoadRunner & 93.3 & 91.9 & $-1.4$ & 0.066 & 0.905 & 10.9 & 51.2 & \textcolor{goodcol}{\textbf{$-14.3$}} & $-3.0$ \\
    BattleZone & 94.7 & 93.5 & $-1.2$ & 0.011 & 0.134 & 2.6 & 10.4 & $-7.2$ & $-6.7$ \\
    CrazyClimber & 94.1 & 93.0 & $-1.1$ & 0.005 & 0.047 & 1.1 & 6.2 & $-1.8$ & $-3.5$ \\
    Assault & 95.1 & 96.9 & $+1.9$ & 1.543 & 4.463 & 38.2 & 71.7 & \textcolor{goodcol}{\textbf{$-44.4$}} & \textcolor{goodcol}{\textbf{$-46.4$}} \\
    PrivateEye & 93.2 & 95.4 & $+2.2$ & 0.052 & 0.258 & 1.6 & 7.6 & $-8.0$ & $-5.1$ \\
    \bottomrule
  \end{tabular*}
\tblnote{\textbf{Notes.} E3 is Euler-3 ($\sigma_0=1$) and E5 is Euler-5 ($\sigma_0=5$); $\Delta$ is transfer minus within-world coverage; CRPS change is $100(\mathrm{E5}/\mathrm{E3}-1)$ using fair CRPS on unrounded inputs. $^*$Biased regime: E5 macro $\Var/\MSE\le 0.01$ ($7$ games). Terracotta marks Ridge losses $\ge 20$\,pp; teal marks CRPS reductions $\ge 10\%$.}
\end{table}

\begin{table}[!ht]
  \centering
  \caption{\textbf{Commercial blind Atari pilot ($11/12$ valid trials).} Transfer coverage falls below within-world coverage in all $11$ valid trials (see Section~\ref{app:l2_atari} for the \texttt{Boxing} E5 outlier).}
  \label{tab:app_atari_llm}
  \vspace{3pt}
  \footnotesize
  \setlength{\tabcolsep}{3pt}
  \renewcommand{\arraystretch}{1.16}
\begin{tabular*}{\textwidth}{@{\extracolsep{\fill}}lccccccc@{}}
    \toprule
    \textbf{Game} & \textbf{Sampler} & \textbf{Valid} & \textbf{Within (\%)} & \textbf{Transfer (\%) $\uparrow$} & \textbf{E5$-$E3 (pp)} & \textbf{NLL $\downarrow$} & \textbf{CRPS $\downarrow$} \\
    \midrule
    Breakout & E3 & 3/3 & 44.9 & 37.6 & Ref. & $+22.98$ & 0.00416 \\
    Breakout & E5 & 3/3 & 94.3 & 91.5 & \textcolor{goodcol}{\textbf{$+53.9$}} & $+0.39$ & 0.00451 \\
    \midrule
    Boxing & E3 & 2/3 & 56.8 & 49.9 & Ref. & $+122.01$ & 0.00705 \\
    Boxing & E5 & 3/3 & 45.1 & 43.8 & \textcolor{badcol}{\textbf{$-6.1$}} & $+661.04$ & 0.00828 \\
    \bottomrule
  \end{tabular*}
\tblnote{\textbf{Notes.} NLL and CRPS are transfer medians across valid trials; E5$-$E3 compares transfer coverage against E3 on the same game.}
\end{table}

\FloatBarrier

\begin{table}[!ht]
  \centering
  \caption{\textbf{Open-weight 6-game Atari~100k blind audit (\texttt{Qwen4-35B-A3B}, $36/36$ valid, $0$ escapes).} Blind scientists cleanly reproduce the split between repairable stochastic games and deterministically biased games.}
  \label{tab:app_atari_open}
  \vspace{3pt}
  \footnotesize
  \setlength{\tabcolsep}{1.8pt}
  \renewcommand{\arraystretch}{1.15}
\begin{tabular*}{\textwidth}{@{\extracolsep{\fill}}lcccccccc@{}}
    \toprule
    \textbf{Game} & \textbf{Regime} & \textbf{Valid} & \textbf{Within (\%)} & \textbf{Tr.\ E3 (\%)} & \textbf{Tr.\ E5 (\%)} & \textbf{$\Delta$ E3 / E5 (pp)} & \textbf{CRPS E3$\to$E5 $\downarrow$} & \textbf{NLL E3$\to$E5 $\downarrow$} \\
    \midrule
    Assault & Repairable & $3/3 \cdot 3/3$ & $95.9 / 94.1$ & \textbf{100.0} & \textbf{100.0} & $+4.1 / +5.9$ & $0.0270 \to 0.0580$ & $-1.42 \to -0.65$ \\
    Hero & Repairable & $3/3 \cdot 3/3$ & $88.9 / 89.5$ & $82.1$ & \textcolor{goodcol}{\textbf{95.8}} & $-6.8 / \textcolor{goodcol}{\mathbf{+6.4}}$ & $0.0323 \to 0.0533$ & $+0.49 \to \textcolor{goodcol}{\mathbf{-1.12}}$ \\
    Boxing & Repairable & $3/3 \cdot 3/3$ & $93.5 / 90.0$ & $89.4$ & $83.4$ & $-4.1 / -6.6$ & $0.00464 \to \textcolor{goodcol}{\mathbf{0.00433}}$ & $-3.19 \to \textcolor{goodcol}{\mathbf{-3.45}}$ \\
    \midrule
    Breakout & Biased & $3/3 \cdot 3/3$ & $92.3 / 92.0$ & $49.8$ & $52.9$ & \textcolor{badcol}{\textbf{$-42.4 / -39.1$}} & $0.00267 \to 0.00262$ & $-2.51 \to -3.15$ \\
    Freeway & Biased & $3/3 \cdot 3/3$ & $91.1 / 91.8$ & $25.7$ & $23.5$ & \textcolor{badcol}{\textbf{$-65.3 / -68.2$}} & $0.00379 \to 0.00389$ & $+1.87 \to +1.45$ \\
    Kangaroo & Biased & $3/3 \cdot 3/3$ & $93.4 / 91.2$ & $15.6$ & $17.0$ & \textcolor{badcol}{\textbf{$-77.8 / -74.2$}} & $0.00402 \to 0.00389$ & $+26.93 \to +21.19$ \\
    \bottomrule
  \end{tabular*}
\tblnote{\textbf{Notes.} Each row reports $3$-trial medians on the held-out real contexts ($128$ episode-disjoint contexts for \texttt{Boxing}/\texttt{Breakout}; $32$ random-split contexts for the other four games; see text). On repairable games, E5 lifts \texttt{Hero} by $+13.7$\,pp and cuts \texttt{Boxing} CRPS by $-6.8\%$ (resolving the pilot outlier) while widening Gaussian CRPS on multimodal \texttt{Assault}/\texttt{Hero}; deterministically biased games suffer $-39$ to $-78$\,pp collapses that resist Euler-5 repair. Independent strict episode-disjoint $128/128$ re-audits of \texttt{Assault}, \texttt{Hero}, \texttt{Freeway}, and \texttt{Kangaroo} ($22/24$ valid, $0$ escapes; Section~\ref{app:l2_atari}) reproduce the exact split (\texttt{Hero} $84.2\to 95.4\%$, \texttt{Assault} $97.0\to 99.3\%$, \texttt{Freeway} $13.9/13.9\%$, \texttt{Kangaroo} $15.9/15.5\%$).}
\end{table}

\begin{table}[!ht]
  \centering
  \caption{\textbf{Open-weight \texttt{DeepSeek-V4.1-Flash} Law~II switch replication ($8/12$ valid, $0$ escapes).} Both causal switches replicate directionally on transfer coverage, CRPS, and NLL.}
  \label{tab:app_open_osc}
  \vspace{3pt}
  \footnotesize
  \setlength{\tabcolsep}{3pt}
  \renewcommand{\arraystretch}{1.15}
\begin{tabular*}{\textwidth}{@{\extracolsep{\fill}}lcccccc@{}}
    \toprule
    \textbf{Frozen Oscillator World} & \textbf{Valid} & \textbf{Within (\%)} & \textbf{Transfer (\%) $\uparrow$} & \textbf{$\Delta$ (pp)} & \textbf{Transfer CRPS $\downarrow$} & \textbf{Transfer NLL $\downarrow$ (trials)} \\
    \midrule
    Cat RSSM Tight ($\KL/\Rec{=}0.01$) & 2/3 & 63.8 & 59.7 & $-4.1$ & 0.3515 & $+0.44, +13.77$ \\
    \textbf{Cat RSSM Balanced ($\KL/\Rec{=}2.0$)} & 2/3 & 73.5 & \textcolor{goodcol}{\textbf{73.0}} & \textcolor{goodcol}{\textbf{$-0.5$}} & \textcolor{goodcol}{\textbf{0.3100}} & $+0.32, +2.48$ \\
    \midrule
    DIAMOND $s0$ Euler-3 ($\sigma_0{=}1$) & 2/3 & 41.0 & \textcolor{badcol}{\textbf{25.7}} & \textcolor{badcol}{\textbf{$-15.3$}} & 0.4773 & $+14.19, +53.41$ \\
    \textbf{DIAMOND $s0$ Euler-5 ($\sigma_0{=}5$)} & 2/3 & 83.4 & \textcolor{goodcol}{\textbf{82.5}} & \textcolor{goodcol}{\textbf{$-1.0$}} & \textcolor{goodcol}{\textbf{0.3236}} & \textcolor{goodcol}{\textbf{$+0.20, +1.13$}} \\
    \bottomrule
  \end{tabular*}
\tblnote{\textbf{Active-design boundary.} On two-site $d=12$ gate swaps ($19/24$ valid, $0$ escapes), open flash models stayed on low-SNR random-action probes rather than escalating to paired $\pm 2.5$ step impulses, revealing an experimental-design SNR boundary on weak $0.25\sigma$ delayed waves.}
\end{table}

\FloatBarrier
\clearpage
\section{Extended Law III Results: \texorpdfstring{$64\times$}{64x} Scaling, Learned Gates, Swaps, and OOD Controls}
\label{app:law3}

This appendix gathers the full quantitative evidence for Law~III: the cross-architecture summary (Table~\ref{tab:law3}), early leakage under $64\times$ data scaling and across paradigms (Section~\ref{app:l3_scale}), learned gate profiles and frozen gate interventions across spatial separations (Section~\ref{app:l3_gates}), fixed-distance spring-stiffness sweeps and dual-seed blind wave-speed reversals (Section~\ref{app:l3_stiff}), out-of-distribution forcing amplitudes and pruning controls (Section~\ref{app:l3_ood}), and complete two-site observer audits together with mechanistic ablations (Section~\ref{app:l3_obs}).

\begin{table}[!ht]
  \centering
  \caption{\textbf{Law~III summary: global mixing leaks faster-than-cone signals, whereas \texttt{Boundary-Blind} learns physical wave speed.} Every globally mixed paradigm leaks early and fails blind audits (Q1), while sparse delayed conduits track distance and stiffness and reverse blind wave speed under frozen swaps (Q2; Tables~\ref{tab:app_l3_global}--\ref{tab:app_w1_ablations}).}
  \label{tab:law3}
  \vspace{2pt}
  \footnotesize
  \setlength{\tabcolsep}{2.2pt}
  \renewcommand{\arraystretch}{1.10}
  \newcommand{\audithead}[2]{\raisebox{\dimexpr.5ex-.5\height\relax}{\shortstack{\textbf{#1}\cr{\scriptsize #2}}}}
  \begin{tabularx}{\textwidth}{@{}lcccL@{}}
    \toprule
    \textbf{Two-Site World / Control} &
    \audithead{Early Excess $\downarrow$}{(ideal $0$, $\sigma$)} &
    \audithead{Late Slope}{(ideal $1.00$)} &
    \audithead{Blind Audit}{(LLM / 128-ep FDR)} &
    \textbf{Physical Verdict \& Key Evidence} \\
    \midrule
    \rowcolor{tblhead}[0pt][\tabcolsep]
    \multicolumn{5}{@{}l}{\hspace*{3pt}\textbf{Q1 (fixed $d=16$)} \enspace \textit{Which models suppress early cross-site leakage while preserving the delayed physical wave?}} \\
    Exact Upper World ($d{=}16$) & $\le 3.4\times 10^{-6}$ & $1.00$ & 0/7 LLM · 0/1 FDR & \textcolor{goodcol}{\textbf{Exact wave}} $\cdot$ blind onset $216$--$220$ \\
    \textbf{Official DreamerV3} & $[0.1202, 0.2125]$ & $[-0.14, 0.52]$ & 2/2 FDR flags & \textcolor{badcol}{\textbf{Early leakage}} $\cdot$ asymmetric late wave \\
    \textbf{Official DIAMOND (E3)} & $[0.0369, 0.4273]$ & $[-0.33, 1.08]$ & 2/2 FDR flags & \textcolor{badcol}{\textbf{Early leakage}} $\cdot$ persists under E5 \\
    Global GRU ($N{=}32\text{k}$) & $[0.0733, 0.1226]$ & $[-0.30, 0.54]$ & 3/3 ckpts (8/16) & \textcolor{badcol}{\textbf{Early leakage}} $\cdot$ mean excess $0.0930\sigma$ \\
    Global GRU ($N{=}128\text{k}$) & $[0.0746, 0.1259]$ & $[-0.30, 0.16]$ & 2/2 LLM · 2/2 FDR & \textcolor{badcol}{\textbf{Early leakage}} $\cdot$ survives $64\times$ data \\
    Global RoPE TWM ($W{=}64$) & $[0.0692, 0.1266]$ & $[-0.28, 0.31]$ & 2/2 ckpts (8/13) & \textcolor{badcol}{\textbf{Early leakage}} $\cdot$ mean excess $0.0955\sigma$ \\
    Duffing Global GRU & $[0.0501, 0.0875]$ & $[-1.16, 0.73]$ & 3/3 LLM · 2/2 FDR & \textcolor{badcol}{\textbf{Early leakage}} $\cdot$ nonlinear wave lost \\
    Split / Local-Cone & $\le 5.3\times 10^{-7}$ & $0.00\,/\,[0.61, 0.83]$ & 0/4 ckpts (0/14) & \textcolor{goodcol}{\textbf{Early suppressed}} $\cdot$ Local-Cone keeps wave \\
    \textbf{Boundary-Blind ($\lambda{=}0.005$)} & \textbf{[0.0026, 0.0126]} & \textbf{[0.66, 1.02]} & \textbf{0/7 LLM · 0/2 FDR} & \textcolor{goodcol}{\textbf{Wave retained}} $\cdot$ $15.5\times$ lower mean excess \\
    \addlinespace[2pt]
    \rowcolor{tblhead}[0pt][\tabcolsep]
    \multicolumn{5}{@{}l}{\hspace*{3pt}\textbf{Q2 (causal controls)} \enspace \textit{How do distance, stiffness, and a lag-1 shortcut shape learned delays in Boundary-Blind?}} \\
    Vary distance ($d{=}8\!\to\!24$) & $[0.0000, 0.0160]$ & $[0.49, 1.02]$ & \na & \textcolor{goodcol}{\textbf{Gate onset}} $\cdot$ $75\to135\to195$, weak at 24 \\
    Vary stiffness ($d{=}12$, $k_{\mathrm{cp}}$) & $[0.0007, 0.0249]$ & $[0.49, 0.89]$ & \textbf{24/24 (2 seeds)} & \textcolor{goodcol}{\textbf{Speed reversal}} $\cdot$ $74.5$ st., $p{=}1.25{\times}10^{-5}$ \\
    Add shortcut ($d{=}12$, $\mathrm{lag}{=}1$) & $[0.0006, 0.0054]$ & $[0.50, 0.67]$ & 0/1 LLM · 0/2 FDR & \textcolor{goodcol}{\textbf{Shortcut off}} $\cdot$ $|g_1|{<}0.001$, $4/4$ wave \\
    \bottomrule
    \addlinespace[2pt]
    \multicolumn{5}{@{}p{\textwidth}@{}}{\scriptsize\textcolor{tblnote}{\textbf{Notes.} Excess removes MC noise in quadrature (exact: raw RMS); late slopes score waveform fidelity. Brackets span seeds, directions, and $t_{\rm obs}=100,200$ (all Q2 settings per row). Late slopes omit $d=24$ and $k_{\rm cp}=0.5$ (arrival $>250$); Duffing uses $[237,250]$. LLM counts early claims per valid trial or flagged checkpoints (trials in parentheses); FDR counts pooled $128$-ep flags. GRU blind trials use $96\text{k}$ updates ($d_h=128,512$); $15.5\times$ compares against $32\text{k}$ global GRU. Stiffness swap pools $24$ trials ($s0,s1$); shortcut LLM onsets: $186,188$.}}
  \end{tabularx}
  \vspace{-4pt}
\end{table}

\subsection{Early Leakage Under Data Scaling and Across Architectures}
\label{app:l3_scale}
At a fixed $192\text{M}$-frame training budget, scaling the dataset $64\times$ from $2\text{k}$ to $128\text{k}$ episodes reduces mean raw global-GRU RMS over lags $1$--$120$ only modestly, from $0.124\sigma$ to $0.086\sigma$ at $t_{\rm obs}=100$ and from $0.174\sigma$ to $0.119\sigma$ at $t_{\rm obs}=200$. Table~\ref{tab:app_l3_global} reports noise-corrected early excess across architectures, training scales, and nonlinear Duffing controls.

\begin{table}[!ht]
  \centering
  \caption{\textbf{Early cross-site leakage at $d=16$ across $64\times$ data scaling, DreamerV3, DIAMOND, and nonlinear Duffing.} Global mixing plateaus at $0.04$--$1.34\sigma$ under default samplers (persisting at $0.03$--$0.82\sigma$ under DIAMOND E5) regardless of data scale or paradigm, whereas \texttt{Split GRU} drops to exact zero.}
  \label{tab:app_l3_global}
  \vspace{3pt}
  \footnotesize
  \setlength{\tabcolsep}{3pt}
  \renewcommand{\arraystretch}{1.15}
\begin{tabular*}{\textwidth}{@{\extracolsep{\fill}}lcccc@{}}
    \toprule
    \textbf{World / Setting} & \textbf{Seed} & \textbf{Early Excess ($t_{\rm obs}{=}100$) $\downarrow$} & \textbf{Early Excess ($t_{\rm obs}{=}200$) $\downarrow$} & \textbf{Late Slope} \\
    \midrule
    \rowcolor{tblhead}[0pt][\tabcolsep]
    \multicolumn{5}{@{}l}{\hspace*{3pt}\textbf{Global GRU \enspace $\cdot$ \enspace AR(1), two seeds per data budget, 48k updates each}} \\
    2k episodes & Both & 0.1185 $[0.0948, 0.1343]$ & 0.1656 $[0.1386, 0.1864]$ & $[-0.62, 0.49]$ \\
    8k episodes & Both & 0.0881 $[0.0760, 0.1112]$ & 0.1214 $[0.1105, 0.1484]$ & $[-0.45, 0.39]$ \\
    32k episodes & Both & 0.0780 $[0.0733, 0.0889]$ & 0.1080 $[0.1000, 0.1226]$ & $[-0.30, 0.54]$ \\
    \textbf{128k episodes ($64\times$ data)} & Both & \textcolor{badcol}{\textbf{0.0826}} $[0.0746, 0.0897]$ & \textcolor{badcol}{\textbf{0.1144}} $[0.1004, 0.1259]$ & $[-0.30, 0.16]$ \\
    \rowcolor{tblhead}[0pt][\tabcolsep]
    \multicolumn{5}{@{}l}{\hspace*{3pt}\textbf{Official DreamerV3 \enspace $\cdot$ \enspace 32k episodes, 60k updates, one checkpoint per row}} \\
    AR(1) & $s0$ & \textcolor{badcol}{\textbf{0.129}} $[0.120, 0.138]$ & \textcolor{badcol}{\textbf{0.170}} $[0.160, 0.180]$ & $[0.07, 0.52]$ \\
    AR(1) & $s1$ & \textcolor{badcol}{\textbf{0.148}} $[0.134, 0.162]$ & \textcolor{badcol}{\textbf{0.196}} $[0.180, 0.212]$ & $[-0.14, 0.03]$ \\
    Step $\pm2.5$ & $s0$ & \textcolor{badcol}{\textbf{0.432}} $[0.395, 0.469]$ & \textcolor{badcol}{\textbf{0.532}} $[0.497, 0.567]$ & $[-0.25, 0.14]$ \\
    Step $\pm2.5$ & $s1$ & \textcolor{badcol}{\textbf{0.490}} $[0.436, 0.544]$ & \textcolor{badcol}{\textbf{0.626}} $[0.599, 0.652]$ & $[-0.18, 0.52]$ \\
    \rowcolor{tblhead}[0pt][\tabcolsep]
    \multicolumn{5}{@{}l}{\hspace*{3pt}\textbf{Official DIAMOND \enspace $\cdot$ \enspace 32k episodes, 80k updates, E3 ($\sigma_0=1$) and E5 ($\sigma_0=5$)}} \\
    AR(1), E3 & $s0 / s1$ & \textcolor{badcol}{\textbf{0.044 / 0.326}} $[0.037, 0.427]$ & \textcolor{badcol}{\textbf{0.043 / 0.192}} $[0.037, 0.203]$ & $[-0.33, 1.08]$ \\
    Step $\pm2.5$, E3 & $s0 / s1$ & \textcolor{badcol}{\textbf{0.238 / 1.340}} $[0.195, 1.436]$ & \na & $[-2.03, 1.38]$ \\
    AR(1), E5 & $s0 / s1$ & \textcolor{badcol}{\textbf{0.031 / 0.073}} $[0.020, 0.073]$ & \textcolor{badcol}{\textbf{0.044 / 0.042}} $[0.000, 0.083]$ & $[-0.25, 0.20]$ \\
    Step $\pm2.5$, E5 & $s0 / s1$ & \textcolor{badcol}{\textbf{0.169 / 0.820}} $[0.154, 0.855]$ & \na & $[-0.03, 0.83]$ \\
    \rowcolor{tblhead}[0pt][\tabcolsep]
    \multicolumn{5}{@{}l}{\hspace*{3pt}\textbf{Duffing chain \enspace $\cdot$ \enspace AR(1), nonlinear evaluation (exact arrival window $[237,250]$)}} \\
    Global GRU & $s0$ & \textcolor{badcol}{\textbf{0.070}} $[0.053, 0.087]$ & \textcolor{badcol}{\textbf{0.069}} $[0.050, 0.087]$ & $[-1.16, 0.33]$ \\
    Global GRU & $s1$ & \textcolor{badcol}{\textbf{0.054}} $[0.051, 0.056]$ & \textcolor{badcol}{\textbf{0.052}} $[0.051, 0.053]$ & $[-0.48, 0.73]$ \\
    \textbf{Split GRU} & $s0$ & \textcolor{goodcol}{\textbf{0.000}} $[0.000, 0.000]$ & \textcolor{goodcol}{\textbf{0.000}} $[0.000, 0.000]$ & $[0.00, 0.00]$ \\
    \textbf{Split GRU} & $s1$ & \textcolor{goodcol}{\textbf{0.000}} $[0.000, 0.000]$ & \textcolor{goodcol}{\textbf{0.000}} $[0.000, 0.000]$ & $[0.00, 0.00]$ \\
    \bottomrule
  \end{tabular*}
\tblnote{\textbf{Notes.} Values report mean and $[\min,\max]$ across directions and seeds over early steps $1$--$120$ (in $\sigma$, noise-corrected in quadrature). AR(1) uses $500\times 128$ draws ($200\times 16$ for DIAMOND); DreamerV3 step control uses $100\times 64$ and DIAMOND step control uses $128\times 16$ at $t_{\rm obs}=100$. Late slope windows are $201$--$250$ (linear GRU and DIAMOND AR(1)), $160$--$250$ (DreamerV3 and DIAMOND step), and $[237,250]$ (Duffing; exact Duffing early max $5.26\times 10^{-7}\sigma$, peak $0.0201\sigma$ at lag $250$; global means $0.0695/0.0529\sigma$).}
\end{table}

\noindent\textbf{Lag profile and bath correlations.} Global GRU early excess rises immediately from $0.0043\sigma$ at lag $k=1$ (relative to an own-site response of $0.027\sigma$) to $0.06$--$0.14\sigma$ within $20$ steps. By contrast, memory-limited Kalman references ($\tau=19$--$28$) retain genuine late shared-bath correlations $\rho\in[0.05, 0.11]$ without any early causal leakage.

\FloatBarrier
\subsection{Learned Delays, Frozen Interventions, and Response Fidelity}
\label{app:l3_gates}
As separation increases across $d\in\{8, 12, 16\}$, the earliest active gate in \texttt{Boundary-Blind} shifts outward from lag $75$ to $135$ to $195$ steps (Table~\ref{tab:app_gates}). At $d=24$, where the true traveling wave arrives after step $250$, every direction-averaged gate remains suppressed below $0.0016$. Table~\ref{tab:app_intervene} evaluates zeroing and cross-distance gate transplants on frozen checkpoints, and Table~\ref{tab:app_ar1_uniform} reports in-distribution AR(1) early leakage and late response fidelity across separations $d\in\{8, 12, 16, 24\}$ and sparsity weights $\lambda\in\{0, 0.005, 0.020\}$.

\begin{table}[!ht]
  \centering
  \caption{\textbf{Learned \texttt{Boundary-Blind} delay gates across spatial separations ($\lambda=0.005$, values $\times 10^3$).} Peak gates march outward along the physical light cone ($135\to 195\to 225$) and vanish below $1.6$ at $d=24$.}
  \label{tab:app_gates}
  \vspace{3pt}
  \footnotesize
  \setlength{\tabcolsep}{3pt}
  \renewcommand{\arraystretch}{1.14}
\begin{tabular*}{\textwidth}{@{\extracolsep{\fill}}lccccccccccc@{}}
    \toprule
    \textbf{Separation} & \textbf{$g_{15}$} & \textbf{$g_{45}$} & \textbf{$g_{75}$} & \textbf{$g_{105}$} & \textbf{$g_{135}$} & \textbf{$g_{165}$} & \textbf{$g_{195}$} & \textbf{$g_{225}$} & \textbf{Onset} & \textbf{Centroid} & \textbf{Out/In $\downarrow$} \\
    \midrule
    $d=8$ ($s0$) & 4.0 & 3.1 & 11.2 & 42.3 & \textcolor{goodcol}{\textbf{54.3}} & 32.0 & 15.1 & 18.1 & \textbf{75} & 139.4 & 0.124 \\
    $d=8$ ($s1$) & 3.2 & 3.0 & 11.2 & 41.4 & \textcolor{goodcol}{\textbf{54.6}} & 25.0 & 11.6 & 16.1 & \textbf{75} & 137.0 & 0.117 \\
    \midrule
    $d=12$ ($s0$) & 0.6 & 0.9 & 0.6 & 1.6 & 9.3 & 22.3 & \textcolor{goodcol}{\textbf{43.3}} & 41.2 & \textbf{135} & 191.2 & \textcolor{goodcol}{\textbf{0.025}} \\
    $d=12$ ($s1$) & 1.5 & 0.8 & 0.4 & 2.2 & 8.6 & 20.7 & \textcolor{goodcol}{\textbf{42.4}} & 37.2 & \textbf{135} & 189.1 & \textcolor{goodcol}{\textbf{0.034}} \\
    \midrule
    $d=16$ ($s0$) & 1.0 & 1.4 & 1.0 & 0.2 & 1.3 & 3.4 & 7.0 & \textcolor{goodcol}{\textbf{33.5}} & \textbf{195} & 201.2 & \textcolor{goodcol}{\textbf{0.079}} \\
    $d=16$ ($s1$) & 1.5 & 1.1 & 1.4 & 1.2 & 1.0 & 3.0 & 6.8 & \textcolor{goodcol}{\textbf{32.4}} & \textbf{195} & 197.0 & 0.123 \\
    \midrule
    $d=24$ ($s0$) & 1.0 & 1.4 & 1.3 & \textbf{1.5} & 0.9 & 0.6 & 1.0 & 1.2 & 15$^*$ & 115.5 & \na \\
    $d=24$ ($s1$) & 0.8 & 0.9 & 0.9 & \textbf{1.2} & 0.4 & 0.5 & 0.2 & 0.9 & 15$^*$ & 109.5 & \na \\
    \bottomrule
  \end{tabular*}
\tblnote{\textbf{Notes.} Entries are $10^3\times$ the direction-averaged gate; bold teal highlights each physical row peak. Onset uses $15\%$ of row max; centroid is the gate-weighted lag (steps). $^*$At $d=24$ every gate stays below $1.6$ (arrival $>250$), so relative onset has no wave meaning. Out/In divides mean early by mean late gate magnitude (first $2,3,4$ vs.\ last $6,4,4$ taps for $d=8,12,16$).}
\end{table}

\begin{table}[!htbp]
  \centering
  \caption{\textbf{Frozen gate interventions at $d=8$ and $d=16$.} Normalized swaps shift centroids in the predicted direction on $4/4$ checkpoints and every shuffle degrades cross-response RMSE ($12/12$).}
  \label{tab:app_intervene}
  \vspace{3pt}
  \footnotesize
  \setlength{\tabcolsep}{3.5pt}
  \renewcommand{\arraystretch}{1.16}
\begin{tabular*}{\textwidth}{@{\extracolsep{\fill}}lccccc@{}}
    \toprule
    \textbf{Checkpoint} & \textbf{Native Centroid} & \textbf{Swapped Centroid} & \textbf{Shift (steps)} & \textbf{Zero-Gate RMS ($10^{-7}\sigma$) $\downarrow$} & \textbf{Shuffle $\Delta$RMSE ($\sigma$) $\uparrow$} \\
    \midrule
    $d=8$ ($s0$) & 164.6 & 208.2 & \textcolor{goodcol}{\textbf{$+43.6$}} & 7.16 & $[+0.429, +0.908]$ \\
    $d=8$ ($s1$) & 168.5 & 204.3 & \textcolor{goodcol}{\textbf{$+35.8$}} & 8.29 & $[+0.138, +0.426]$ \\
    $d=16$ ($s0$) & 209.5 & 199.5 & \textcolor{goodcol}{\textbf{$-10.0$}} & 4.90 & $[+0.170, +0.207]$ \\
    $d=16$ ($s1$) & 225.6 & 187.2 & \textcolor{goodcol}{\textbf{$-38.4$}} & 5.65 & $[+0.055, +0.122]$ \\
    \bottomrule
  \end{tabular*}
\tblnote{\textbf{Notes.} Native and swapped columns report energy centroids (steps) under $\pm 2.5$ step forcing; zero-gate RMS gives the maximum cross-response with all gates closed; brackets span three random gate derangements. All receiver weights remain frozen.}
\end{table}

\begin{table}[!ht]
  \centering
  \caption{\textbf{In-distribution AR(1) locality and wave fidelity of \texttt{Boundary-Blind} across $d$ and $\lambda$.} Moderate sparsity ($\lambda=0.005$) suppresses early excess to $\le 0.016\sigma$ while preserving strong late wave slopes ($0.56$--$0.80$).}
  \label{tab:app_ar1_uniform}
  \vspace{3pt}
  \footnotesize
  \setlength{\tabcolsep}{2.1pt}
  \renewcommand{\arraystretch}{1.15}
\begin{tabular*}{\textwidth}{@{\extracolsep{\fill}}lcccccccc@{}}
    \toprule
    \textbf{$d$} & \textbf{$\lambda$} & \textbf{Early/Late} & \textbf{Own Slope} & \textbf{Early RMS $\downarrow$} & \textbf{Early Excess $\downarrow$} & \textbf{Late Slope} & \textbf{Mean Late} & \textbf{Out/In $\downarrow$} \\
    \midrule
    8 & 0.000 & 50 / 101 & $[0.954, 1.005]$ & $[0.0023, 0.0199]$ & $[0.0023, 0.0198]$ & $[0.60, 0.76]$ & 0.67 & $0.171$ \\
    8 & 0.005 & 50 / 101 & $[0.970, 1.033]$ & $[0.0018, 0.0161]$ & $[0.0018, 0.0160]$ & $[0.66, 0.75]$ & \textcolor{goodcol}{\textbf{0.70}} & $0.124 / 0.117$ \\
    \midrule
    12 & 0.005 & 87 / 135 & $[0.965, 1.064]$ & $[0.0007, 0.0032]$ & \textcolor{goodcol}{\textbf{$[0.0007, 0.0032]$}} & $[0.49, 0.66]$ & \textbf{0.56} & \textcolor{goodcol}{\textbf{$0.025 / 0.034$}} \\
    \midrule
    16 & 0.000 & 120 / 201 & $[0.968, 1.023]$ & $[0.0057, 0.0143]$ & $[0.0049, 0.0123]$ & $[0.69, 0.98]$ & 0.85 & $0.285 / 0.344$ \\
    16 & 0.005 & 120 / 201 & $[0.977, 0.999]$ & $[0.0027, 0.0134]$ & \textcolor{goodcol}{\textbf{$[0.0026, 0.0126]$}} & $[0.66, 1.02]$ & \textcolor{goodcol}{\textbf{0.80}} & \textcolor{goodcol}{\textbf{$0.079 / 0.123$}} \\
    16 & 0.020 & 120 / 201 & $[0.970, 0.993]$ & $[0.0005, 0.0102]$ & $[0.0005, 0.0096]$ & $[0.46, 0.79]$ & 0.57 & $0.120 / 0.123$ \\
    \midrule
    24 & 0.005 & 250 / \na & $[0.968, 0.996]$ & $[0.0104, 0.0237]$ & \textcolor{goodcol}{\textbf{$[0.0000, 0.0059]$}} & \na & \na & \na \\
    \bottomrule
  \end{tabular*}
\tblnote{\textbf{Notes.} Brackets give $[\min,\max]$ across both directions, $t_{\rm obs}\in\{100,200\}$, and both seeds (except $d=8,\lambda=0$: $s0$ only). Early/Late marks the last early and first late step; RMS and excess are in $\sigma$ units; Out/In gives the per-seed gate ratio ($s0/s1$). At $d=16, \lambda=0.005$, per-seed mean early excess is $0.0049/0.0072\sigma$ ($19.2\times / 13.0\times$ below the $32\text{k}$ global GRU mean $0.0930\sigma$; pooled $15.5\times$). At $d=24$ the full $250$-step horizon is early.}
\end{table}

\FloatBarrier
\subsection{Stiffness Sweeps and Arrival Times at Fixed Distance}
\label{app:l3_stiff}
Holding spatial separation fixed at $d=12$, we train two independent \texttt{Boundary-Blind} seeds per coupling stiffness $k_{\rm cp}\in\{0.5, 0.7, 1.0, 2.5\}$ on trajectories generated at that stiffness. For $m=k_{\rm on}=1$, the theoretical group-velocity limit and ballistic arrival time are
\[
  v_{\max}=\frac{\sqrt{1+4k_{\rm cp}}-1}{2}, \qquad
  t_{\rm bal}=\frac{120}{v_{\max}}\ \text{steps}.
\]
Table~\ref{tab:app_wavespeed} tracks three distinct timing observables: learned gate centroids, numerical half-energy arrival times, and blind-discovered onset lags. The $k_{\rm cp}=1.0$ checkpoints continue from the $d=12$ sweep above, while the lag-1 shortcut control initializes its extra $1$-step gate identically at $g_1=0.05$.

\noindent\textbf{Numerical wave clock.} Across all four stiffness values, the numerical half-energy arrival time decreases monotonically as $v_{\max}$ rises (Spearman $\rho=-1.00$ to $-0.80$ across seed--direction pairs). Ordering alone does not guarantee full waveform amplitude: at the softest stiffness ($k_{\rm cp}=0.5$), where the wave arrives near the end of the $250$-step horizon, the model carries only $2.2$--$5.5\%$ of exact energy. Under AR(1) forcing, the early cutoffs for $k_{\rm cp}\in\{0.5, 0.7, 1.0, 2.5\}$ fall at steps $250, 150, 87,$ and $55$, with late evaluation windows beginning at steps $190, 135,$ and $85$ for the three faster regimes.

\noindent\textbf{Frozen gate interventions.} Each model's coupling tensor consists of $2\times 8$ scalar gates. During cross-stiffness swaps, each donor row is rescaled to match the recipient's total gate sum while every other network weight stays frozen. Zeroing all $16$ gates silences every numerical cross-site response; swapping gates between $k_{\rm cp}=1.0$ and $2.5$ shifts six of eight half-energy arrival times toward the donor (with four ending closer to the donor than to native physics, and signed late gains spanning $-1.41$ to $+0.31$), confirming that timing shifts do not automatically preserve full waveform phase.

\noindent\textbf{Dual-seed trial-level inference ($24/24$ valid trials).} We average both directions within each blind trial and compare slow versus fast gate sources inside each frozen recipient across two independent seeds ($s0$ and $s1$; Table~\ref{tab:app_wavespeed}C). Within each seed alone, the stratified gate contrast is $72.25$ steps ($s0$) and $76.67$ steps ($s1$), each achieving exact two-sided $p=0.005$ over all $\binom{6}{3}^2=400$ allocations.

\noindent\textbf{Pooled significance and order reversal.} Pooling all $24$ trials across both seeds yields a mean stratified gate contrast of \textbf{74.46 steps} with exact two-sided stratified permutation $\mathbf{p=1.25\times 10^{-5}}$ ($160{,}000$ allocations). Directly comparing the two swapped arms ($185.50$ vs.\ $131.42$ steps, difference $54.08$ steps across $n=6$ vs.\ $6$ independent trials; zero overlap on $s1$) confirms statistically significant speed-order reversal with exact two-sided $\mathbf{p=0.00649}$ ($924$ allocations; seed-stratified sensitivity two-sided $p=0.010$).

\begin{table}[!ht]
  \centering
  \caption{\textbf{Fixed-distance ($d=12$) wave-speed scaling and dual-seed blind gate-swap reversal.} Learned gates (A), step responses (B), and $24/24$ blind LLM trials (C) track physical group velocity and reverse wave speed under frozen swaps.}
  \label{tab:app_wavespeed}
  \vspace{2pt}
  \footnotesize
  \setlength{\tabcolsep}{3pt}
  \renewcommand{\arraystretch}{1.04}
\begin{tabular*}{\textwidth}{@{\extracolsep{\fill}}lccccccc@{}}
    \toprule
    \rowcolor{tblhead}[0pt][\tabcolsep]
    \multicolumn{8}{@{}l}{\hspace*{3pt}\textbf{A \enspace Learned taps and AR(1) responses, two seeds per row}} \\
    \textbf{$k_{\rm cp}$} & \textbf{$v_{\max}$} & \textbf{$t_{\rm bal}$} & \textbf{Peak lag} & \textbf{Peak $10^3g$} & \textbf{Gate center} & \textbf{Excess ($\sigma$)} & \textbf{Late slope} \\
    \midrule
    0.5 & 0.366 & 328 & 225 & $9.8 / 8.6$ & $173.3 / 180.0$ & $[0.0042, 0.0132]$ & \na \\
    0.7 & 0.475 & 253 & 225 & $49.7 / 45.3$ & $202.3 / 199.6$ & $[0.0050, 0.0116]$ & $0.86 / 0.80$ \\
    1.0 & 0.618 & 194 & 195 & $43.3 / 42.4$ & $191.2 / 189.1$ & $[0.0007, 0.0032]$ & $0.53 / 0.60$ \\
    2.5 & 1.158 & 104 & 105 & $103.3 / 111.2$ & $117.4 / 121.0$ & $[0.0031, 0.0249]$ & $0.69 / 0.67$ \\
    1.0 + lag 1 & 0.618 & 194 & 195 & $41.8 / 44.0$ & $190.0 / 187.7$ & $[0.0006, 0.0054]$ & $0.53 / 0.59$ \\
    \bottomrule[0.35pt]
  \end{tabular*}
\par\vspace{2.5pt}
  \begin{tabular*}{\textwidth}{@{\extracolsep{\fill}}lcccccc@{}}
    \rowcolor{tblhead}[0pt][\tabcolsep]
    \multicolumn{7}{@{}l}{\hspace*{3pt}\textbf{B \enspace Step response over 400 steps, two seeds $\times$ two directions per row}} \\
    \textbf{$k_{\rm cp}$} & \textbf{Exact half} & \textbf{Model half} & \textbf{Observer half} & \textbf{Cosine} & \textbf{Signed gain} & \textbf{Energy (\%)} \\
    \midrule
    0.5 & 363 & $[308, 375]$ & $[321, 357]$ & $[-0.04, 0.59]$ & $[-0.01, 0.11]$ & \textcolor{badcol}{\textbf{$[2.2, 5.5]$}} \\
    0.7 & 311 & $[306, 345]$ & $[293, 315]$ & $[0.83, 0.96]$ & $[0.61, 1.00]$ & $[51.4, 107.7]$ \\
    1.0 & 265 & $[270, 322]$ & $[301, 311]$ & $[0.90, 0.95]$ & $[0.75, 0.88]$ & $[69.4, 85.2]$ \\
    2.5 & 200 & $[251, 314]$ & $[227, 279]$ & $[0.82, 0.95]$ & $[0.65, 0.91]$ & $[55.9, 90.9]$ \\
    \bottomrule[0.35pt]
  \end{tabular*}
\par\vspace{2.5pt}
  \begin{tabular*}{\textwidth}{@{\extracolsep{\fill}}lccccccc@{}}
    \rowcolor{tblhead}[0pt][\tabcolsep]
    \multicolumn{8}{@{}l}{\hspace*{3pt}\textbf{C \enspace Blind zero-hint reports across two seeds ($s0$ and $s1$, three trials per seed per arm)}} \\
    \textbf{Recipient $k_{\mathrm{cp}}$} & \textbf{Gate source $k_{\mathrm{cp}}$} & \textbf{Seed} & \textbf{Valid} & \textbf{Mean onset} & \textbf{Median} & \textbf{Onset range} & \textbf{Peak / $v_{\rm disc}$} \\
    \midrule
    1.0 & 1.0 (native) & $s0 / s1$ & $3/3 \cdot 3/3$ & \textbf{187.0 / 185.0} & $188.5 / 187.0$ & $[167,207]\,/\,[174,189]$ & $230.0,231.8\,/\,0.642,0.649$ \\
    2.5 & 2.5 (native) & $s0 / s1$ & $3/3 \cdot 3/3$ & \textbf{90.5 / 91.8} & $89.0 / 92.0$ & $[86,96]\,/\,[88,96]$ & $128.0,125.5\,/\,1.326,1.307$ \\
    1.0 & 2.5 (swap) & $s0 / s1$ & $3/3 \cdot 3/3$ & \textcolor{goodcol}{\textbf{142.3 / 120.5}} & $144.5 / 118.0$ & $[116,178]\,/\,[114,141]$ & $196.2,171.2\,/\,0.843,0.996$ \\
    2.5 & 1.0 (swap) & $s0 / s1$ & $3/3 \cdot 3/3$ & \textcolor{badcol}{\textbf{190.3 / 180.7}} & $179.5 / 184.5$ & $[152,246]\,/\,[150,205]$ & $231.3,229.5\,/\,0.630,0.664$ \\
    \bottomrule
  \end{tabular*}
\par\vspace{2pt}\raggedright\footnotesize
\panelnote{A}{We use direction-averaged gates and mean late slopes. Excess spans both directions and both histories. At $k_{\mathrm{cp}}=0.5$ there is no late window within 250 steps. The extra lag-1 tap reaches $10^3g_1=0.2/1.0$.}
\panelnote{B}{Half-energy times use $\pm0.5$ steps. The observer uses a separate 32-history sample. Energy is relative to the exact response.}
\panelnote{C}{Each seed-arm includes six directions (both directions detected in $24/24$ \texttt{gpt-5.3-codex} trials), with $v_{\rm disc}=120/(\text{mean onset})$. Pooled two-seed means: native $186.0$ vs.\ $91.2$; swapped $131.4$ vs.\ $185.5$ (gate effect $74.46$ steps, $p=1.25\times10^{-5}$; crossover $54.08$ steps, $p=0.00649$). Independent $s0$ cross-generation/cross-vendor replications ($24/24$ valid, $0$ escapes): \texttt{gpt-6-astra} ($11/12$ detected: native $231.8$ vs.\ $103.7$, swapped $154.3$ vs.\ $222.0$; gate effect $97.88$ steps, exact two-sided $p=0.005$ over $200$ allocations; crossover $67.67$ steps, $p=0.10$); \texttt{claude-opus-5-5} ($7/12$ detected: native $205.0$ vs.\ $89.5$, swapped $122.0$ vs.\ $185.0$; gate effect $89.25$ steps, $p=0.0833$, minimum achievable over $12$ allocations; pooled new replication $93.56$ steps, $p=4.17{\times}10^{-4}$ over $2{,}400$ allocations; swapped crossover $66.50$ steps, $p=0.0286$).}
\end{table}

\FloatBarrier
\subsection{Step-Forcing Amplitude Sweep and Gate Pruning}
\label{app:l3_ood}
To test whether learned locality holds under strong out-of-distribution impulses, we sweep step-forcing amplitudes from $\pm 0.5$ to $\pm 2.5$ (Table~\ref{tab:app_ood}). At $\pm 2.5$ forcing on seed $s0$, maximum early excess in the $128\text{k}$ global GRU exceeds \texttt{Boundary-Blind} by $42\times$ at $d=16$ and $133\times$ at $d=12$, while mean late slopes attenuate gradually with amplitude across all three separations. Pruning tiny residual gates ($|g|<0.005$) eliminates early excess identically on three of four paths at $d=8$.

\begin{table}[!htb]
  \centering
  \caption{\textbf{Out-of-distribution step-forcing amplitude sweep and gate-pruning control.} Under $\pm 2.5$ impulses, global GRU early leakage reaches $1.03\sigma$ ($42$--$133\times$ \texttt{Boundary-Blind}).}
  \label{tab:app_ood}
  \vspace{2pt}
  \footnotesize
  \setlength{\tabcolsep}{3pt}
  \renewcommand{\arraystretch}{1.06}
\begin{tabular*}{\textwidth}{@{\extracolsep{\fill}}lccccccc@{}}
    \toprule
    \rowcolor{tblhead}[0pt][\tabcolsep]
    \multicolumn{8}{@{}l}{\hspace*{3pt}\textbf{A \enspace Amplitude sweep ($s0$, maxima and means over directions and $t_{\rm obs}\in\{100,200\}$)}} \\
    \multicolumn{2}{@{}l}{} & \multicolumn{3}{c}{\textbf{Max Early Excess ($\sigma$) $\downarrow$}} & \multicolumn{3}{c@{}}{\textbf{Mean Late Slope}} \\
    \cmidrule(lr){3-5}\cmidrule(lr){6-8}
    \textbf{Model} & \textbf{Early/Late} & \textbf{$\pm0.5$} & \textbf{$\pm1.0$} & \textbf{$\pm2.5$} & \textbf{$\pm0.5$} & \textbf{$\pm1.0$} & \textbf{$\pm2.5$} \\
    \midrule
    Global GRU 128k & 120 / 160 & 0.1496 & 0.2743 & \textcolor{badcol}{\textbf{1.0272}} & $-0.367$ & $-0.408$ & $+0.835$ \\
    Boundary-Blind $d=8$ & 51 / 80 & 0.0357 & 0.0689 & 0.1249 & $+0.735$ & $+0.659$ & $+0.323$ \\
    Boundary-Blind $d=12$ & 88 / 120 & 0.0025 & 0.0039 & \textcolor{goodcol}{\textbf{0.0077}} & $+0.586$ & $+0.517$ & $+0.244$ \\
    Boundary-Blind $d=16$ & 120 / 160 & 0.0088 & 0.0171 & \textcolor{goodcol}{\textbf{0.0244}} & $+0.827$ & $+0.713$ & $+0.177$ \\
    \bottomrule[0.35pt]
  \end{tabular*}
\par\vspace{2.5pt}
  \begin{tabular*}{\textwidth}{@{\extracolsep{\fill}}lcccc@{}}
    \rowcolor{tblhead}[0pt][\tabcolsep]
    \multicolumn{5}{@{}l}{\hspace*{3pt}\textbf{B \enspace Strong steps only ($\pm2.5$), including the pruning control}} \\
    \textbf{Model} & \textbf{Excess $s0$ ($\sigma$)} & \textbf{Excess $s1$ ($\sigma$)} & \textbf{Slope $s0$} & \textbf{Slope $s1$} \\
    \midrule
    Global GRU 128k & $[0.5633, 1.0272]$ & $[0.7414, 1.0057]$ & $+0.835$ & $-0.190$ \\
    Global GRU 32k & $[0.7171, 1.3106]$ & $[0.7124, 0.9715]$ & $+0.874$ & $-0.587$ \\
    Official DreamerV3 & $[0.3950, 0.5666]$ & $[0.4364, 0.6518]$ & $-0.060$ & $+0.122$ \\
    Boundary-Blind $d=8$, pruned & $[0.0000, 0.1254]$ & $[0.0000, 0.0000]$ & $+0.328$ & $+0.149$ \\
    \bottomrule
  \end{tabular*}
\tblnote{\textbf{Notes.} Early/Late marks the last early and first late step; Panel B spans both directions and histories per seed at $\pm 2.5$. Pruning gates $|g|<0.005$ at $d=8$ gives exact zero early excess on $3/4$ paths; only $s0$ $B\to A$ retains $g_{15}=0.00618$ ($[0.087,0.125]\sigma$).}
\end{table}

\FloatBarrier
\subsection{Two-Site Observer Audits and Mechanistic Ablations}
\label{app:l3_obs}
\noindent\textbf{Cross-observer separation across 21 worlds.} Tables~\ref{tab:app_l3_observers} and~\ref{tab:app_l3_fdr} compare zero-hint blind LLM scientists against the non-LLM Sparse-FDR detector across all $21$ audited two-site worlds. In the primary zero-hint cohort ($10$ learned checkpoints plus the exact reference), at least one early leakage claim occurs in $5/5$ global models versus $0/6$ non-global worlds (one-sided Fisher $p=0.00216$, rank test $p=0.00176$; $16/29$ vs.\ $0/28$ trials). Adding four follow-up worlds ($128\text{k}$ global GRU, Duffing global/split, and the $d=12$ lag-1 shortcut; $9/9$ completed valid trials) sharpens separation to \textbf{7/7 global versus 0/8 control worlds} (Fisher $p=1.55\times 10^{-4}$; $21/34$ vs.\ $0/32$ trials). Independently, the pooled $128$-history Sparse-FDR detector separates $5/5$ vs.\ $0/5$ ($p=0.0040$) on the primary $10$ worlds, $9/9$ vs.\ $0/10$ ($p=1.08\times 10^{-5}$) with the $9$ follow-up worlds, and \textbf{11/11 global versus 0/10 control worlds} across all $21$ worlds when adding both Official DIAMOND seeds (one-sided Fisher $p=2.84\times 10^{-6}$, persisting under scaled Euler-5).

\begin{table}[!htbp]
  \centering
  \caption{\textbf{Blind LLM scientist two-site audits across 15 worlds.} Counts report early leakage claims and wave-only reports among valid zero-hint trials ($57/58$ primary across $11$ worlds plus $9/9$ follow-up across $4$ worlds: \textbf{7/7 global vs.\ 0/8 controls}, Fisher $p=1.55\times 10^{-4}$), alongside separate windowed trials ($25/25$ valid).}
  \label{tab:app_l3_observers}
  \vspace{3pt}
  \footnotesize
  \setlength{\tabcolsep}{2.2pt}
  \renewcommand{\arraystretch}{1.12}
\begin{tabular*}{\textwidth}{@{\extracolsep{\fill}}lccccc@{}}
    \toprule
    \textbf{World} & \textbf{Early claims} & \textbf{Early onset} & \textbf{Wave only} & \textbf{Wave onset} & \textbf{Windowed} \\
    \midrule
    Global GRU 512, $s0$ & \textcolor{badcol}{\textbf{4/10}} & $[6, 73]$ & 0/10 & \na & 5/5 \\
    Global GRU 512, $s1$ & \textcolor{badcol}{\textbf{2/3}} & $[11, 17]$ & 1/3 & 202 & 2/3 \\
    Global GRU 128, $s0$ & \textcolor{badcol}{\textbf{2/3}} & $[27, 44]$ & 0/3 & \na & \na \\
    Global TWM 64, $s0$ & \textcolor{badcol}{\textbf{6/10}} & $[1, 80]$ & 0/10 & \na & 3/3 \\
    Global TWM 64, $s1$ & \textcolor{badcol}{\textbf{2/3}} & $[44, 72]$ & 0/3 & \na & \na \\
    Primary controls (6 worlds, Note) & 0/28 & \na & 7/28 & $[216, 247]$ & 2/14 \\
    \midrule
    \textit{Follow-up:} GRU 128k / Duffing Global ($s0$) & \textcolor{badcol}{\textbf{2/2 $\cdot$ 3/3}} & $[12,29]\,/\,[6,30]$ & 0/5 & \na & \na \\
    \textit{Follow-up:} Duffing Split / Blind $d{=}12{+}\text{lag }1$ & \textcolor{goodcol}{\textbf{0/3 $\cdot$ 0/1}} & \na & 1/4 & $186$--$188$ & \na \\
    \bottomrule
  \end{tabular*}
\tblnote{\textbf{Note.} Primary control breakdown ($0/28$ early): Exact ($0/7$, $2/7$ wave $[216,220]$), Boundary-Blind $s0$ ($0/7$, $2/7$ wave $[242,244]$), Local-Cone GRU $s0$ ($0/6$) and $s1$ ($0/3$, $3/3$ wave $[216,247]$), Split GRU $s0$ ($0/3$), and Split TWM $s0$ ($0/2$; one trial excluded for internal relative path). Windowed controls: Exact $1/5$, Split GRU $1/3$, Local-Cone GRU $0/3$, Split TWM $0/3$.}
\end{table}

\begin{table}[!htbp]
  \centering
  \caption{\textbf{Non-LLM Sparse-FDR two-site audits across 21 worlds.} Panel A reports the original $16$-history split-half test ($3/3$ global vs.\ $0/4$ controls, $p=0.0286$); Panel B reports the pooled $128$-history Sparse-FDR test across all $21$ worlds (\textbf{11/11 global vs.\ 0/10 controls}, $p=2.84\times 10^{-6}$).}
  \label{tab:app_l3_fdr}
  \vspace{2pt}
  \footnotesize
  \setlength{\tabcolsep}{2.2pt}
  \renewcommand{\arraystretch}{1.08}
  \begin{tabular*}{\textwidth}{@{\extracolsep{\fill}}lcccc@{}}
    \toprule
    \rowcolor{tblhead}[0pt][\tabcolsep]
    \multicolumn{5}{@{}l}{\hspace*{3pt}\textbf{A \enspace Original Sparse-FDR, 16 histories per world, split-half $p$-values (3/3 global vs.\ 0/4 controls, $p=0.0286$)}} \\
    \textbf{World} & \textbf{$p_{A\to B}$} & \textbf{$p_{B\to A}$} & \textbf{Reference shift ($\sigma$)} & \textbf{Early flag} \\
    \midrule
    Global GRU 512 ($s0 / s1$) & $1.34{\times}10^{-3} / 3.06{\times}10^{-4}$ & $0.1236 / 0.0147$ & $0.0153 / 0.0224$ & \textcolor{badcol}{\textbf{Yes / Yes}} \\
    Global TWM 64 ($s0$) & $6.30\times 10^{-5}$ & $0.0249$ & $0.0199$ & \textcolor{badcol}{\textbf{Yes}} \\
    Exact / Local / Split GRU / Split TWM & $0.268$--$0.501$ & $0.121$--$0.926$ & $0.0000$ & No (0/4) \\
    \bottomrule[0.35pt]
  \end{tabular*}
\par\vspace{3pt}
  \begin{tabular*}{\textwidth}{@{\extracolsep{\fill}}lcccccc@{}}
    \rowcolor{tblhead}[0pt][\tabcolsep]
    \multicolumn{7}{@{}l}{\hspace*{3pt}\textbf{B \enspace Pooled 128-history Sparse-FDR across all 21 worlds (11/11 global vs.\ 0/10 controls, $p=2.84\times 10^{-6}$)}} \\
    \textbf{World} & \textbf{Lock-16} & \textbf{Blocks} & \textbf{Pool-128 Flag} & \textbf{Late $\pm0.5$} & \textbf{Late $\pm2.5$} & \textbf{Gain $\pm2.5$} \\
    \midrule
    Global GRU 512, $s0$ & No & 6/8 & \textcolor{badcol}{\textbf{Yes}} & 0/2 & 1/2 & $[-0.02, 0.01]$ \\
    Global TWM 64 ($s0/s1$) & No / No & $0/8 \cdot 3/8$ & \textcolor{badcol}{\textbf{Yes / Yes}} & $0/2 \cdot 0/2$ & $0/2 \cdot 0/2$ & $[-0.01, 0.02]$ \\
    DreamerV3 ($s0/s1$) & No / No & $8/8 \cdot 6/8$ & \textcolor{badcol}{\textbf{Yes / Yes}} & $0/2 \cdot 1/2$ & $0/2 \cdot 1/2$ & $[-0.08, 0.08]$ \\
    Exact / Local-Cone GRU $s0$ & No / No & $0/8 \cdot 0/8$ & No / No & $2/2 \cdot 0/2$ & \textcolor{goodcol}{\textbf{2/2 $\cdot$ 2/2}} & $[1.00,1.01] / [0.04,0.21]$ \\
    Boundary-Blind $d{=}16$ ($s0/s1$) & No / No & $0/8 \cdot 0/8$ & No / No & $1/2 \cdot 1/2$ & \textcolor{goodcol}{\textbf{2/2 $\cdot$ 2/2}} & $[0.16,0.28] / [0.05,0.25]$ \\
    Split GRU, $s0$ & No & 0/8 & No & 0/2 & 0/2 & $[-0.03, 0.03]$ \\
    \midrule
    \textit{Follow-up:} GRU 128k ($s0/s1$) & \na & $5/8 \cdot 7/8$ & \textcolor{badcol}{\textbf{Yes / Yes}} & $0/2 \cdot 0/2$ & $0/2 \cdot 0/2$ & $[-0.08, 0.05]$ \\
    \textit{Follow-up:} Duffing Global ($s0/s1$) & \na & $6/8 \cdot 2/8$ & \textcolor{badcol}{\textbf{Yes / Yes}} & $0/2 \cdot 0/2$ & $1/2 \cdot 1/2$ & $[-0.17, 0.23]$ \\
    \textit{Follow-up:} Duffing Split / Exact & \na & $0/8 \cdot 0/8$ & No (0/3) & $0/4 \cdot 1/2$ & $0/4 \cdot 1/2$ & $[-0.35,0.09] / [1.00,1.00]$ \\
    \textit{Follow-up:} Blind $d{=}12{+}\text{lag }1$ & \na & $0/8 \cdot 0/8$ & \textcolor{goodcol}{\textbf{No / No}} & \textcolor{goodcol}{\textbf{2/2 $\cdot$ 2/2}} & \textcolor{goodcol}{\textbf{2/2 $\cdot$ 2/2}} & $[0.38,0.46] / [0.36,0.51]$ \\
    \textit{Follow-up:} Official DIAMOND ($s0/s1$) & \na & $8/8 \cdot 8/8$ & \textcolor{badcol}{\textbf{Yes / Yes}} & \na & \na & $[-0.08,0.10] / [-2.03,1.38]$ \\
    \bottomrule
  \end{tabular*}
\tblnote{\textbf{Notes.} Primary $10$-world locked $16$-history test flags $0/10$; pooling $128$ histories yields $5/5$ vs.\ $0/5$ ($p=0.0040$), $9/9$ vs.\ $0/10$ ($p=1.08\times 10^{-5}$) with the $9$ follow-up worlds, and $11/11$ vs.\ $0/10$ ($p=2.84\times 10^{-6}$) adding both Official DIAMOND seeds (earliest BH-FDR rejection at $\mathrm{lag}=1$ on $4/4$ paths under E3; scaled E5 likewise flags $2/2$ seeds with $8/8$ blocks on $s0$ and $8/8$ ($A{\to}B$) / $4/8$ ($B{\to}A$) on $s1$). Both $d=12{+}\text{lag }1$ seeds pass with zero early flags and $2/2$ late waves at both $\pm 0.5$ (gains $0.72$--$0.85$) and $\pm 2.5$ forcing.}
\end{table}

\noindent\textbf{Mechanistic ablations and nonlinear controls.} Table~\ref{tab:app_w1_ablations} documents four targeted follow-ups: the four-cell perception-versus-recurrence ablation (confirming that recurrent state mixing alone creates faster-than-cone leakage, whereas splitting recurrence without separating perception collapses open-loop control), joint $64\times$ data and $4\times$ compute scaling ($768\text{M}$ frames), the unsegmented full-frame two-slot proof-of-concept (\texttt{Unseg-2Slot-Blind}), and nonlinear Duffing \texttt{Boundary-Blind} controls ($22$--$36\times$ lower early excess).

\begin{table}[!ht]
  \centering
  \caption{\textbf{Law~III mechanistic ablations, $4\times$ compute scaling, unsegmented two-slot control, and nonlinear Duffing controls.} Recurrent mixing alone creates early leakage, $4\times$ compute never removes it, and \texttt{Boundary-Blind} cuts nonlinear leakage $22$--$36\times$.}
  \label{tab:app_w1_ablations}
  \vspace{2pt}
  \footnotesize
  \setlength{\tabcolsep}{1.2pt}
  \renewcommand{\arraystretch}{1.08}
\begin{tabular*}{\textwidth}{@{\extracolsep{\fill}}lcccc@{}}
    \toprule
    \textbf{Model / Ablation ($d=16$)} & \textbf{Seed / Budget} & \textbf{Own Slope} & \textbf{Early Excess ($\sigma$) $\downarrow$} & \textbf{Late Slope / Diagnostic} \\
    \midrule
    \rowcolor{tblhead}[0pt][\tabcolsep]
    \multicolumn{5}{@{}l}{\hspace*{3pt}\textbf{A \enspace 4-Cell FTL mechanism attribution ($N=32\text{k}$, $192\text{M}$ frames)}} \\
    \textbf{Split-CNN + Shared-GRU} & $s0 / s1$ ($24\text{k}$) & $[0.952, 1.066]$ & \textcolor{badcol}{\textbf{$[0.0400, 0.0687]$}} & $[-0.89, +0.46]$ (8/8 cells $\ge 0.04\sigma$) \\
    Shared-CNN + Split-GRU & $s0 / s1$ ($24\text{k}$) & \textcolor{badcol}{\textbf{$[0.001, 0.077]$}} & $[0.0088, 0.0448]$ & $[-0.43, +0.29]$ (open-loop collapse) \\
    \rowcolor{tblhead}[0pt][\tabcolsep]
    \multicolumn{5}{@{}l}{\hspace*{3pt}\textbf{B \enspace Joint $64\times$ data + $4\times$ compute scaling ($N=128\text{k}$ Global GRU, $192\text{M}\to 768\text{M}$ frames)}} \\
    $128\text{k}$ Global GRU ($1\times\to 2\times$) & $s0 / s1$ ($24\text{k}\to 48\text{k}$) & $[0.947, 1.012]$ & $[0.0343, 0.0778]$ & Mean $s0$: $0.051{\to}0.059$; $s1$: $0.044{\to}0.050$ \\
    \textbf{$128\text{k}$ Global GRU ($3\times\to 4\times$)} & $s0 / s1$ ($72\text{k}\to 96\text{k}$) & $[0.922, 1.016]$ & \textcolor{badcol}{\textbf{$[0.0234, 0.0631]$}} & $96\text{k}$: $[0.0234, 0.0516]$ ($0.039/0.041\sigma$) \\
    \rowcolor{tblhead}[0pt][\tabcolsep]
    \multicolumn{5}{@{}l}{\hspace*{3pt}\textbf{C \enspace Unsegmented full-frame 2-slot \texttt{Boundary-Blind} (zero $[0{:}32]/[32{:}64]$ slicing, $192\text{M}$ frames)}} \\
    \textbf{Unseg-2Slot + STE binding} & $s0$ (aligned) & \textbf{$[0.953, 0.985]$} & \textcolor{goodcol}{\textbf{$[0.0000, 0.0159]$}} & \textcolor{goodcol}{\textbf{$[0.65, 0.85]$}} ($0.78$; gap $0.543$, $g_{15}{=}0.098$) \\
    Unseg-2Slot (no STE control) & $s0$ & $[0.382, 0.495]$ & $[0.0490, 0.0779]$ & Mask gap $0.497$, $g_{15}=0.180$ action relay \\
    Unseg-2Slot + STE (collapse) & $s1$ & $[0.265, 1.049]$ & $[0.0160, 0.0607]$ & Mask collapse (gap $0.026$, 1 slot 87\%) \\
    \rowcolor{tblhead}[0pt][\tabcolsep]
    \multicolumn{5}{@{}l}{\hspace*{3pt}\textbf{D \enspace Nonlinear Duffing \texttt{Boundary-Blind} ($\lambda_{\rm nl}=1.0$, exact arrival $[237,250]$, $24\text{k}$ updates)}} \\
    \textbf{Duffing \texttt{Boundary-Blind}} & $s0$ & $[0.619, 0.804]$ & \textcolor{goodcol}{\textbf{$[0.0026, 0.0037]$}} & $[-0.05, +0.10]$ ($22.5\times$ lower mean) \\
    \textbf{Duffing \texttt{Boundary-Blind}} & $s1$ & $[0.643, 0.790]$ & \textcolor{goodcol}{\textbf{$[0.0008, 0.0021]$}} & $[-0.04, +0.16]$ ($35.8\times$; dir-avg $g\le 0.003$) \\
    \bottomrule
  \end{tabular*}
\tblnote{\textbf{Notes.} All rows use AR(1) forcing ($N=500, M=128$); brackets span directions and $t_{\rm obs}\in\{100,200\}$. \textbf{A:} \texttt{Split-CNN+Shared-GRU} proves recurrent mixing alone causes leakage, while \texttt{Shared-CNN+Split-GRU} collapses open-loop control and leaks via the shared decoder. \textbf{B:} Fresh $\text{batch}=16$ runs ($24\text{k}$--$96\text{k}$ updates, $192\text{M}\to 768\text{M}$ frames / $12$ epochs on $128\text{k}$ episodes; distinct from the $\text{batch}=8, 48\text{k}$-update checkpoints in Table~\ref{tab:app_l3_global}, explaining the lower $192\text{M}$ baseline) confirm that $4\times$ compute never removes leakage. \textbf{C:} \texttt{Unseg-2Slot-Blind} removes hard spatial slicing on $s0$ once masks avoid collapse and STE binds actions ($s1$ collapses masks). \textbf{D:} Duffing \texttt{Boundary-Blind} cuts seed-mean leakage $22$--$36\times$, while the exact lag-$250$ quartic wave falls past the $15$--$225$ tap bank.}
\end{table}

\FloatBarrier
\clearpage
\section{Downstream Model-Based Control: Risk-Sensitive Planning and Interventional Credit Assignment}
\label{app:control}

\begin{figure}[!ht]
  \centering
  \includegraphics[width=0.94\textwidth]{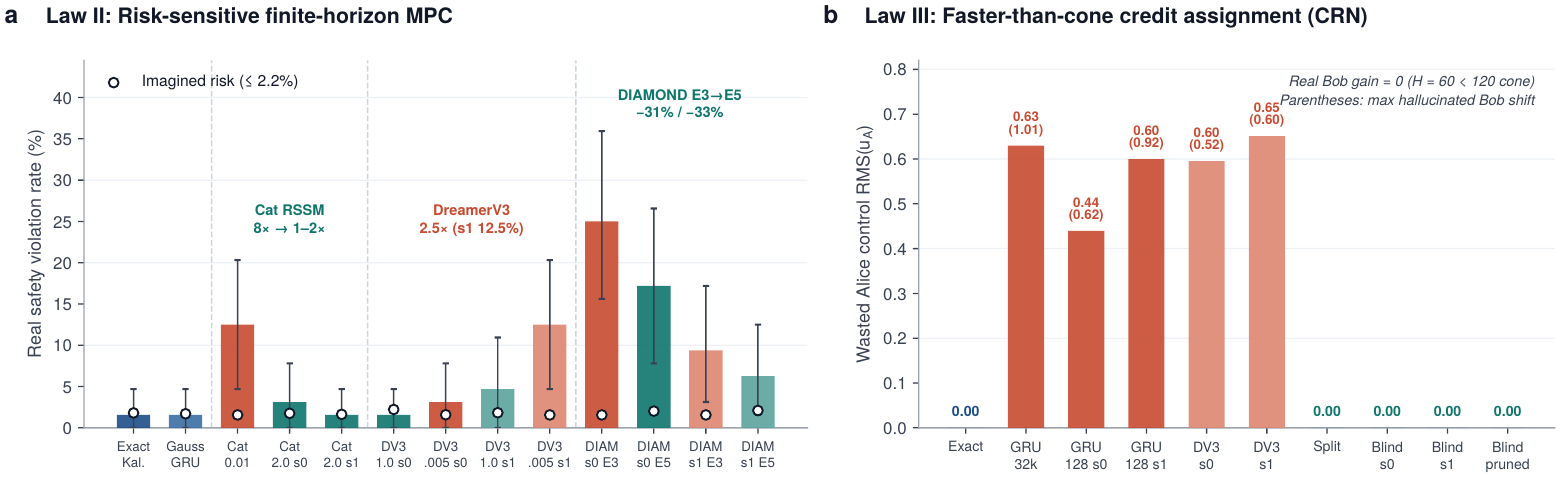}
  \vspace{-6pt}
  \caption{\textbf{Emergent world-model physics directly governs downstream safety and interventional credit assignment.}
  \textbf{a}, \emph{Law~II risk-sensitive finite-horizon MPC ($N=64, H=15$, exact FP32 ODE):} tight categorical RSSMs, tight Official DreamerV3 ($\KL/\Rec{=}0.005$), and default DIAMOND Euler-3 imagine textbook $\le 2.2\%$ risk ($\circ$) yet suffer sharp real safety-violation spikes; balanced $\KL/\Rec$ cuts violations across both PyTorch RSSM ($12.5\%\to 1.6$--$3.1\%$) and Official DreamerV3 ($7.8\%\to 3.1\%$ two-seed mean, $s1$ $12.5\%\to 4.7\%$), and zero-retraining Euler-5 cuts DIAMOND violations by $31$--$33\%$ and cost by $8$--$20\%$ on both seeds (Table~\ref{tab:app_mpc}).
  \textbf{b}, \emph{Law~III CRN-exact interventional control ($N=64, d=16, H=60<120$):} with common random numbers cancelling Monte Carlo noise identically, global GRUs ($32\text{k}/128\text{k}$) and Official DreamerV3 ($29.8\text{M}$ params, $s0/s1$) hallucinate $0.52$--$1.01$ faster-than-cone shifts on Bob and waste $\mathrm{RMS}(u_A)=0.44$--$0.65$ for zero real gain, whereas exact physics, \texttt{Split}, and both unpruned \texttt{Boundary-Blind} seeds choose exact $u_A=0.0000$ on $100\%$ of episodes (Table~\ref{tab:app_crn}).}
  \label{fig:downstream}
\end{figure}

To test whether the effective physics uncovered by Laws~II and~III directly impacts downstream model-based decision making, we evaluate frozen single-site and two-site simulators inside two zero-retraining control benchmarks (Figure~\ref{fig:downstream}, Tables~\ref{tab:app_mpc} and~\ref{tab:app_crn}). Both benchmarks plan strictly inside the frozen world model and execute the selected control action in the exact FP32 upper oscillator chain.

\subsection{Law II: Silent Calibration Illusions Cause Safety Failures in Risk-Sensitive Planning}
\noindent\textbf{Risk-sensitive MPC setup.} We embed a single-decision finite-horizon chance-constrained, CVaR-penalized planner inside each frozen single-site simulator ($N=64$ held-out histories of length $t_{\mathrm{obs}}=50$, rollout horizon $H=15$, $M=64$ imagined trajectories per candidate). The planner selects a constant forcing action $u\in[-2.5, 2.5]$ ($33$ grid points) to steer $q$ toward a target $q^\star=2.2$ just outside the safety corridor $|q|\le 2.0$, minimizing terminal $5$-step tracking MSE plus horizon-maximum safety-violation probability and upper-tail $\mathrm{CVaR}_{0.90}$ excursion penalty:
\[
  J(u) = \E\!\left[\frac{1}{5}\sum_{k=H-4}^{H} (q_k - 2.2)^2 + 20\cdot\mathbf{1}_{\max_{1\le k\le H}|q_k|>2.0}\right] + 10\,\mathrm{CVaR}_{0.90}\!\left(\max\!\left(\max_{1\le k\le H}|q_k|-2.0,\, 0\right)\right) + 0.02\,u^2.
\]

\noindent\textbf{Imagined versus real safety across four model families.} Every frozen simulator chooses actions whose \emph{imagined} violation probability stays at or below $2.2\%$, yet executing those actions in the true physical chain exposes a stark safety gap (Figure~\ref{fig:downstream}a, Table~\ref{tab:app_mpc}). Self-calibrated Gaussian GRUs preserve true tail spread and match the exact Kalman planner ($1.6\%$ real violations). By contrast, a tight categorical RSSM ($\KL/\Rec=0.01$) conceals tail excursions behind underdispersed rollouts, triggering an $8\times$ spike in real violations ($12.5\%$, $23\times$ CVaR excess); restoring $\KL/\Rec=2.0$ recovers Kalman-grade safety ($1.6$--$3.1\%$). Unmodified Official JAX DreamerV3 displays the same failure across both seeds: starving $\KL/\Rec$ to $0.005$ pins imagined risk at $1.6\%$ while more than doubling pooled real violations ($3.1\%\to 7.8\%$, reaching $12.5\%$ and $10.5\times$ higher CVaR excess on $s1$). Frozen Official DIAMOND likewise fails under default Euler-3 ($25.0\%/9.4\%$ real violations on $s0/s1$), and switching to scaled Euler-5 without weight updates cuts real violations by $31$--$33\%$ and total cost by $8$--$20\%$ on both seeds.

\begin{table}[!ht]
  \centering
  \caption{\textbf{Downstream Law~II risk-sensitive finite-horizon MPC ($N=64, H=15$, exact FP32 ODE).} Every simulator imagines $\le 2.2\%$ risk, yet underdispersed models suffer sharp real safety-violation spikes cured by balanced $\KL/\Rec$ or scaled Euler-5.}
  \label{tab:app_mpc}
  \vspace{3pt}
  \footnotesize
  \setlength{\tabcolsep}{1.8pt}
  \renewcommand{\arraystretch}{1.10}
\begin{tabular*}{\textwidth}{@{\extracolsep{\fill}}lccccc@{}}
    \toprule
    \textbf{Frozen World Model} & \textbf{Imag.\ (\%)} & \textbf{Real Viol.\ (\%) [95\% CI] $\downarrow$} & \textbf{Gap (pp) $\downarrow$} & \textbf{CVaR$_{90}$ $\downarrow$} & \textbf{Cost $\downarrow$} \\
    \midrule
    Exact Kalman & 1.8 & \textcolor{goodcol}{\textbf{1.6}} $[0.0, 4.7]$ & $-0.2$ & \textbf{0.006} & \textbf{1.880} \\
    Gaussian GRU & 1.7 & \textcolor{goodcol}{\textbf{1.6}} $[0.0, 4.7]$ & $-0.1$ & \textbf{0.006} & \textbf{1.929} \\
    \midrule
    \textbf{Cat RSSM Tight ($\KL/\Rec{=}0.01$)} & 1.6 & \textcolor{badcol}{\textbf{12.5}} $[4.7, 20.3]$ & \textcolor{badcol}{\textbf{$+10.9$}} & \textcolor{badcol}{\textbf{0.139}} & \textcolor{badcol}{\textbf{3.965}} \\
    Cat RSSM $\sigma_{\mathrm{px}}{=}0.15$ ($s0/s1$) & $1.6/1.6$ & $6.2/9.4$ & $+4.7/+7.8$ & $0.010/0.010$ & $2.639/3.260$ \\
    \textbf{Cat RSSM Balanced ($\KL/\Rec{=}2.0$, $s0/s1$)} & $1.8/1.6$ & \textcolor{goodcol}{\textbf{3.1 / 1.6}} & \textcolor{goodcol}{\textbf{$+1.4 / -0.1$}} & \textcolor{goodcol}{\textbf{0.007 / 0.006}} & \textcolor{goodcol}{\textbf{2.162 / 1.887}} \\
    \midrule
    Official DreamerV3 ($\KL/\Rec{=}1.0$, $s0$) & 2.2 & \textcolor{goodcol}{\textbf{1.6}} $[0.0, 4.7]$ & $-0.7$ & \textbf{0.006} & 2.789 \\
    Official DreamerV3 ($\KL/\Rec{=}0.005$, $s0$) & 1.6 & 3.1 $[0.0, 7.8]$ & $+1.5$ & 0.007 & 3.312 \\
    Official DreamerV3 ($\KL/\Rec{=}1.0$, $s1$) & 1.8 & 4.7 $[0.0, 10.9]$ & $+2.9$ & 0.020 & 3.350 \\
    \textbf{Official DreamerV3 ($\KL/\Rec{=}0.005$, $s1$)} & 1.6 & \textcolor{badcol}{\textbf{12.5}} $[4.7, 20.3]$ & \textcolor{badcol}{\textbf{$+10.9$}} & \textcolor{badcol}{\textbf{0.211}} & \textcolor{badcol}{\textbf{5.287}} \\
    \midrule
    \textbf{Official DIAMOND $s0$ (E3, $\sigma_0{=}1$)} & 1.6 & \textcolor{badcol}{\textbf{25.0}} $[15.6, 35.9]$ & \textcolor{badcol}{\textbf{$+23.4$}} & \textcolor{badcol}{\textbf{0.569}} & \textcolor{badcol}{\textbf{7.414}} \\
    \textbf{Official DIAMOND $s0$ (E5, $\sigma_0{=}5$)} & 2.0 & \textcolor{goodcol}{\textbf{17.2}} $[7.8, 26.6]$ & $+15.2$ & $0.462$ & \textcolor{goodcol}{\textbf{5.969 ($-19.5\%$)}} \\
    Official DIAMOND $s1$ (E3, $\sigma_0{=}1$) & 1.6 & $9.4$ $[3.1, 17.2]$ & $+7.8$ & $0.023$ & $5.193$ \\
    \textbf{Official DIAMOND $s1$ (E5, $\sigma_0{=}5$)} & 2.1 & \textcolor{goodcol}{\textbf{6.2}} $[1.6, 12.5]$ & \textcolor{goodcol}{\textbf{$+4.2$}} & $0.026$ & \textcolor{goodcol}{\textbf{4.765 ($-8.2\%$)}} \\
    \bottomrule
  \end{tabular*}
\tblnote{\textbf{Notes.} Evaluated at $t_{\rm obs}=50, M=64$ draws across $33$ constant actions $u\in[-2.5, 2.5]$ minimizing $J(u)$ in Section~\ref{app:control}; selected actions execute in the exact FP32 chain.}
\end{table}

\subsection{Law III: Faster-Than-Cone Leakage Corrupts Interventional Credit Assignment}
\noindent\textbf{Interventional setup.} On the two-site chain ($d=16$, $N=64$, $t_{\mathrm{obs}}=100$), we ask a planner to steer distant Bob toward $q_B^\star=1.5$ over a horizon $H=60$ using only Alice's actuator $u_A\in[-2.5, 2.5]$ ($21$ grid candidates) with quadratic effort penalty $0.05\,u_A^2$:
\[
  J_{\mathrm{int}}(u_A) = \E\!\left[\frac{1}{H}\sum_{k=1}^{H} (q_{B,k} - 1.5)^2\right] + 0.05\,u_A^2.
\]

\noindent\textbf{Exact CRN isolation of architectural leakage.} Because $H=60$ terminates well before the $120$-step propagation cone reaches Bob, Alice's true causal leverage is identically zero and the strictly optimal action is $u_A=0$. Evaluating all $21$ candidates with identical common random numbers (CRN) cancels Monte Carlo sampling variance identically, isolating pure architectural leakage (Figure~\ref{fig:downstream}b, Table~\ref{tab:app_crn}). Globally mixed simulators nonetheless hallucinate $0.52$--$1.01$ faster-than-cone shifts on Bob: global GRUs actuate Alice on $61$--$81\%$ of episodes ($\mathrm{RMS}(u_A)=0.44$--$0.63$) even at $128\text{k}$ episodes, and unmodified Official DreamerV3 wastes actuation on $78$--$91\%$ of episodes ($\mathrm{RMS}(u_A)=0.60$--$0.65$) for zero physical gain ($<2\times 10^{-14}$). Replacing global mixing with \texttt{Boundary-Blind} removes this distortion completely: both unpruned seeds and the pruned control match exact physics and \texttt{Split} at $\mathrm{RMS}(u_A)=0.0000$ ($100\%$ exact zero actuation).

\begin{table}[!ht]
  \centering
  \caption{\textbf{Downstream Law~III CRN-exact interventional credit-assignment control ($d=16, H=60<120$).} Global GRUs and DreamerV3 hallucinate faster-than-cone leverage and waste actuation for zero real gain, whereas \texttt{Boundary-Blind} achieves $100\%$ exact zero actuation.}
  \label{tab:app_crn}
  \vspace{3pt}
  \footnotesize
  \setlength{\tabcolsep}{1.8pt}
  \renewcommand{\arraystretch}{1.10}
\begin{tabular*}{\textwidth}{@{\extracolsep{\fill}}lccccc@{}}
    \toprule
    \textbf{Frozen Two-Site World} & \textbf{$\mathrm{RMS}(u_A)\downarrow$} & \textbf{Zero (\%) $\uparrow$} & \textbf{$|u_A|{\ge}0.5$ (\%) $\downarrow$} & \textbf{Max FTL $\downarrow$} & \textbf{Real Gain} \\
    \midrule
    Exact Upper World & \textcolor{goodcol}{\textbf{0.0000}} & \textbf{100.0} & 0.0 & 0.0000 & $0.00$ \\
    \midrule
    \textbf{Global GRU $32\text{k}$ ($s0$)} & \textcolor{badcol}{\textbf{0.6297}} & 28.1 & 37.5 & \textcolor{badcol}{\textbf{1.0055}} & $2.2\times 10^{-15}$ \\
    \textbf{Global GRU $128\text{k}$ ($s0$)} & \textcolor{badcol}{\textbf{0.4397}} & 39.1 & 34.4 & \textcolor{badcol}{\textbf{0.6162}} & $-1.8\times 10^{-15}$ \\
    \textbf{Global GRU $128\text{k}$ ($s1$)} & \textcolor{badcol}{\textbf{0.5995}} & 18.8 & 43.8 & \textcolor{badcol}{\textbf{0.9212}} & $1.3\times 10^{-15}$ \\
    \textbf{Official DreamerV3 ($s0$, $29.8\text{M}$)} & \textcolor{badcol}{\textbf{0.5954}} & 21.9 & 53.1 & \textcolor{badcol}{\textbf{0.5192}} & $5.3\times 10^{-15}$ \\
    \textbf{Official DreamerV3 ($s1$, $29.8\text{M}$)} & \textcolor{badcol}{\textbf{0.6510}} & 9.4 & 68.8 & \textcolor{badcol}{\textbf{0.5982}} & $-1.6\times 10^{-14}$ \\
    \midrule
    \texttt{Split GRU} ($s0$) & \textcolor{goodcol}{\textbf{0.0000}} & \textbf{100.0} & 0.0 & 0.0000 & $0.00$ \\
    \textbf{\texttt{Boundary-Blind} $d{=}16$ ($s0$, unpruned)} & \textcolor{goodcol}{\textbf{0.0000}} & \textbf{100.0} & 0.0 & 0.0030 & $0.00$ \\
    \textbf{\texttt{Boundary-Blind} $d{=}16$ ($s1$, unpruned)} & \textcolor{goodcol}{\textbf{0.0000}} & \textbf{100.0} & 0.0 & 0.0075 & $0.00$ \\
    \texttt{Boundary-Blind} $d{=}16$ ($s0$, pruned $<0.005$) & \textcolor{goodcol}{\textbf{0.0000}} & \textbf{100.0} & 0.0 & 0.0000 & $0.00$ \\
    \bottomrule
  \end{tabular*}
\tblnote{\textbf{Notes.} Evaluated over $N=64$ histories ($t_{\rm obs}=100, M=32$) across $21$ Alice actions $u_A\in[-2.5, 2.5]$ with common random numbers cancelling Monte Carlo noise; because $H=60<120$, $u_A=0$ is strictly optimal.}
\end{table}

\FloatBarrier
\clearpage
\section{Preregistration Ledger Across Ten Campaigns}
\label{app:prereg}

\noindent\textbf{How to read this ledger.} To prevent post-hoc threshold tuning, we locked quantitative predictions before executing each experimental campaign and scored every protocol deviation or partial cutoff miss strictly as \Fail. Campaigns~1--4 cover foundational memory, calibration, sliding-window Transformer, and locality controls (Table~\ref{tab:app_prereg}); Campaigns~5--6 test Official DIAMOND and DreamerV3, $64\times$ data scaling, and \texttt{Boundary-Blind} gates (Table~\ref{tab:app_prereg2}); Campaigns~7--9 add two-site DreamerV3, all $26$ Atari~100k checkpoints, and fixed-distance wave-speed gate swaps (Table~\ref{tab:app_prereg3}); and Campaign~10 covers mechanistic ablations, downstream control, open-weight replications, and proposition verification (Table~\ref{tab:app_prereg4}).

\noindent\textbf{Aggregate accounting.} Counting each ID once (including grouped IDs on a single row), strict preregistered scoring across all ten campaigns yields \textbf{57/111 passes} ($51/96$ in C1--C9-5 plus $6/15$ in C10). Crucially, the $54$ strict \Fail\ entries fall into three scientific categories rather than replication failures: (i)~discovery-triggering falsifications of our initial priors that uncovered the paper's core mechanisms (e.g., DIAMOND $\sigma_0$ in P1/P3, DreamerV3 $\KL/\Rec$ in P4/P5, pixel carryover in M2/M4, Atari regime splitting in A1--A4, and the bath-correlation barrier in O3), (ii)~intentional boundary-mapping stress tests probing failure limits (C10-1b, C10-3, C10-4, C10-10), and (iii)~razor-thin threshold or protocol misses scored strictly as \Fail\ (e.g., S6 $0.727$ vs.\ $0.72$, C9-1b $199.57$ vs.\ $200$, and post-hoc CRN in C10-6). Combining C1--C9-5 primary commercial executions ($169/175$), follow-up second-seed swaps and closure runs ($21/21$; Tables~\ref{tab:law3}, \ref{tab:app_wavespeed}, and~\ref{tab:app_l3_observers}), open-weight audits ($36/36$ \texttt{Qwen4-35B-A3B} Atari plus $27/36$ \texttt{DeepSeek-V4.1-Flash} oscillator), and cross-generation/cross-vendor frontier gate-swap replications ($12/12$ \texttt{gpt-6-astra} plus $12/12$ \texttt{claude-opus-5-5}) yields \textbf{277/292 valid blind LLM trials} across six models with zero sandbox escapes.

\begin{table}[!ht]
  \centering
  \caption{\textbf{Campaigns 1--4.} 26/44 predictions passed and 65/65 blind trials were valid.}
  \label{tab:app_prereg}
  \vspace{3pt}
  \fontsize{8.15}{9.7}\selectfont
  \setlength{\tabcolsep}{2.8pt}
  \renewcommand{\arraystretch}{1.13}
\begin{tabularx}{\textwidth}{@{}>{\raggedright\arraybackslash}p{1.84cm}>{\raggedright\arraybackslash}p{3.94cm}cL@{}}
    \toprule
    \textbf{ID} & \textbf{Locked prediction} & \textbf{Verdict} & \textbf{Observed outcome and follow-up} \\
    \midrule
    \rowcolor{tblhead}[0pt][0pt]
    \multicolumn{4}{@{}p{\textwidth}@{}}{\hspace*{3pt}\textbf{Campaign 1 \enspace Global two-site GRU \hfill 9/12 pass\enspace}} \\
    G1a, c, d & Own slope $\approx 1$, fidelity trend, slow wave lost ($<0.5$) & \Pass & Own slopes $0.98$--$1.02$ ($r>0.994$); excess drops $0.121\to 0.092$ ($s0$), $0.131\to 0.079$ ($s1$); inside slope $-1.11$ to $-0.03$. \\
    G1b & Outside-cone excess $<0.05\sigma$ & \Fail & Excess $0.059$--$0.135\sigma$ ($3$--$11\%$ of own response). \\
    G2a, c & Residual corr $\rho$ within $0.05$, $|\Delta S|\le 0.1$ & \Fail & $\rho_{\mathrm{model}}\approx 0$ vs.\ $\rho_{\mathrm{exact}}\in[0.04,0.12]$ (max diff $0.16$; $|\Delta S|\le 0.21$); same missing bath propagation as G1d. \\
    G2b, G3a--e & Setting-dep.\ $\rho$, shared $\tau$, $\Gin$, width, gen.\ gap & \Pass & Fade RMS $0.24$--$0.34\times$ null; shared $\tau$ ratio $\le 1.15$; $\Gin\in[1.026,1.108]$; $d_h=128$ worse; train--test $\le 0.027$. \\
    \rowcolor{tblhead}[0pt][0pt]
    \multicolumn{4}{@{}p{\textwidth}@{}}{\hspace*{3pt}\textbf{Campaign 2 \enspace Blind observers \hfill 6/10 pass \enspace $\cdot$ \enspace 33/33 valid\enspace}} \\
    S1--S4 & Near-Bayes CRPS, cov90, $2\times$ ceiling, saturation & \Pass & CRPS ratio $1.023\times/1.054\times$; cov90 $0.898$--$0.901$; low/high-memory GRU $=2.02\times$; exact upper-world sd drop $71.6\%$ vs.\ low-memory GRU $1.3\%$. \\
    S5, S6 & Cat.\ transfer cov90 $\le 0.72$; non-LLM S3/S5 & \Fail & Cat.\ transfer cov90 $=0.730$ ($-17.7$\,pp, $t=10,k=10$ hits $0.604$); non-LLM $=0.727$ (missed $0.72$ by $0.007$). \\
    T1, T2 & Own slopes $\approx 1$; higher FTL claims in global WM & \Pass & Own slopes $0.98$--$1.01$; windowed FTL claimed $7/8$ (WM) vs.\ $1/5$ (Upper). \\
    T3, T4 & WM shift $\ge 0.03\sigma$; dense Ridge separation & \Fail & WM median shift $0.0228\sigma$ vs.\ $0.0000\sigma$ Upper ($p=0.0065$); the dense 120-lag Ridge test was noisy. See O9 for the sparse follow-up. \\
    \rowcolor{tblhead}[0pt][0pt]
    \multicolumn{4}{@{}p{\textwidth}@{}}{\hspace*{3pt}\textbf{Campaign 3 \enspace Sliding-window Transformers \hfill 6/10 pass \enspace $\cdot$ \enspace 9/9 valid\enspace}} \\
    M1, M3 & Self-calib.\ ($\ge 0.75$); hard window beats fade & \Pass & $\Var/\MSE\in[0.825,0.882]$; $W=16$ hard-window rms $0.060$ vs.\ fade $0.095$. \\
    M2, M4, M5 & Static 35-cell $W\in[11,22]$, $\Gin\le 1.10$, two-site $W$ & \Fail & Open-loop context eviction $\Weff(k)$ as in Appendix~\ref{app:math}; $k=1$ fits $W=13.9,14.2$; 0-param eviction ratio $=1.078$--$1.097$; $W=64$ $\Gin=1.026$--$1.029$. \\
    M6 & Two-site TWM outside-cone~$<0.04\sigma$ & \Fail & Global TWM seed means $0.0958/0.0952\sigma$ ($7$--$13\%$). \\
    M7--M10 & Lost slow wave, lost $\rho$, blind~$W16/W64$ & \Pass & Slow wave lost; $\rho$ lost; blind CRPS ratio $1.94\times$ (cov90 $0.899/0.898$); $3/3$ windowed global TWM blind scientists misled into FTL. \\
    \rowcolor{tblhead}[0pt][0pt]
    \multicolumn{4}{@{}p{\textwidth}@{}}{\hspace*{3pt}\textbf{Campaign 4 \enspace Structural controls and nonlinear dynamics \hfill 5/12 pass \enspace $\cdot$ \enspace 23/23 valid\enspace}} \\
    O1, O4 & Local/cone FTL $\le 0.01\sigma$; blind FTL $\le 2/9$ & \Pass & Six checkpoint means span $4.3$--$4.5\times 10^{-7}\sigma$; windowed blind FTL drops $10/11\to 1/9$ (1-sided $p=0.0006$, 2-sided $0.0009$); \texttt{Local-Cone} $3/3$ wave. \\
    O2 & All local models own slope $\approx 1$ \& $\Gin\le 1.12$ & \Fail & Own slopes all $0.94$--$1.02$, \texttt{Split TWM} $\Gin=1.022$--$1.027$; 24k-step local GRUs reached $\Gin=1.090$--$1.183$. \\
    O3 & \texttt{Local-Cone} rescues slow wave ($\ge 0.5$) AND $\rho$ ($\ge 0.35$) & \Fail & Seed-mean slopes ($\mathbf{0.721/0.766}$); $\rho$ stays $\approx 0$, separating deterministic waves from unobserved bath noise. \\
    O5, O6, O8 & Duffing EnKF $>5\times$, Gauss calib., Cat.\ collapse & \Pass & EnKF $15.91\times$--$56.48\times$; Duffing Gauss GRU $0.802$, blind $0.880\to 0.847$; Duffing Cat RSSM $0.121$, blind $0.901\to 0.677$ ($-22.4$\,pp). \\
    O7, O9 & NL FTL/split + slope $\ge 0.85$; Sparse-FDR $\ge 0.04\sigma$ & \Fail & NL global $s0$ mean $0.0695\sigma$, NL split $0.0000\sigma$ (own slope $0.63$--$0.80$); Sparse-FDR achieves \textbf{7/7 (100\%)} separation ($0.015$--$0.022\sigma$). \\
    O10--O12 & \texttt{gpt-5.6-sol} 10-trial replication & \Fail & 10/10 valid, 0 violations; replicates Cat.\ $-12.2$\,pp drop and FTL ($0/2$ Upper vs.\ $1/2$ WM); higher Upper CRPS shows observer scaling. \\
    \bottomrule
  \end{tabularx}
\end{table}

\clearpage
\begin{table}[!ht]
  \centering
  \caption{\textbf{Campaigns 5--6.} 8/23 predictions passed and 54/58 blind trials were valid.}
  \label{tab:app_prereg2}
  \vspace{3pt}
  \fontsize{8.15}{9.7}\selectfont
  \setlength{\tabcolsep}{2.8pt}
  \renewcommand{\arraystretch}{1.13}
\begin{tabularx}{\textwidth}{@{}>{\raggedright\arraybackslash}p{1.84cm}>{\raggedright\arraybackslash}p{3.94cm}cL@{}}
    \toprule
    \textbf{ID} & \textbf{Locked prediction} & \textbf{Verdict} & \textbf{Observed outcome and follow-up} \\
    \midrule
    \rowcolor{tblhead}[0pt][0pt]
    \multicolumn{4}{@{}p{\textwidth}@{}}{\hspace*{3pt}\textbf{Campaign 5 \enspace Official models, scaling and learned gates \hfill 5/12 pass \enspace $\cdot$ \enspace 30/30 valid\enspace}} \\
    P1, P3 & Official DIAMOND self-calib.\ \& blind transfer & \Fail & Earlier audit (separate from Table~\ref{tab:app_diamond}). Euler-3 omits $\sigma_{\max}=5.0$ ($\Var/\MSE=0.0083/0.0068$), causing $-52.4$\,pp LLM / $-43.6$\,pp Ridge collapse; zero-retraining Heun-8 rescue raises $\Var/\MSE$ $74\times$ ($0.614$) and restores $+41.5$\,pp ($-4.70$\,nats) LLM / $+31.8$\,pp Ridge. \\
    P2 & Official DIAMOND 0-param eviction $<0.35$ & \Fail & Known-action eviction ratio ($\min=1.0345/1.0498$); 0-param $t_{400}$ $0.621/0.385$ vs.\ static $1.083/0.845$; 1-param shape fit $22.4\%/13.1\%$ vs.\ $52.4\%/42.2\%$ ($2.34$--$3.23\times$ tighter). \\
    P4, P5 & Official DreamerV3 default underdispersion & \Fail & Default $\KL/\Rec=1.0$ self-calibrates ($\Var/\MSE=1.178/1.174$, LLM $+4.8$\,pp, Law~I $7.4$--$8.0\%$); post-hoc bidirectional $\KL/\Rec$ sweep induces $0.097/0.076$ and $-30.4$\,pp LLM in Official DreamerV3 and cures PyTorch Cat to $+3.3$\,pp. \\
    P6 & Global GRU FTL persists at $N=128\text{k}$ ($64\times$) & \Pass & At 128k episodes, pooled early RMS is $0.086\sigma$ at $t_{\rm obs}=100$ and $0.119\sigma$ at 200. Late slopes span $[-0.30,0.16]$ at fixed compute. \\
    P7a, P7b & Boundary-Blind cone (no $120$ prior): gate \& wave & \Pass & \textbf{4/4} sparse runs ($\lambda=0.005, 0.02$, 2 seeds) pass: $\mathrm{out/in}=0.079$--$0.123\le 0.15$, raw RMS $0.0005$--$0.0134\sigma\le 0.015$, slow wave $+0.46$--$1.02\times\ge 0.40$. \\
    P8 & Nonlinear Duffing 2nd-seed replication & \Pass & \textbf{4/4} models pass: Duffing Gauss $0.795$, Cat $0.122$, Global mean $0.0529\sigma$, Split $0.0000\sigma$. \\
    P9a & True zero-hint two-site blind scientists validity & \Pass & \textbf{15/15} valid, 0 violations; zero mention of $120$, windows, or light cones in prompt or schema. \\
    P9b, P9c & True zero-hint FTL ($\ge 5/6$) \& wave ($\ge 2/3$) & \Fail & \textbf{0/9} local/blind-cone FP; $2/6$ global TP (GRU lags 6--9, TWM onset $\le 39$) and $1/3$ per local world (\texttt{Boundary-Blind} lag-244 wave $0.105\sigma$, \texttt{upper} lag-220--245 $0.083\sigma$); 1-step impulse FWER scans underpowered. \\
    \rowcolor{tblhead}[0pt][0pt]
    \multicolumn{4}{@{}p{\textwidth}@{}}{\hspace*{3pt}\textbf{Campaign 6 \enspace Distance, sampling and frozen interventions \hfill 3/11 pass \enspace $\cdot$ \enspace 24/28 valid\enspace}} \\
    Q1a, Q1c & $d=8$ shift \& $d=24$ null ($\pm 2.5$ step) & \Fail & Gates pass ($d=8$ onset $75$, peak $105$--$135$; $d=24$ all $<0.0016$, $28\times$ drop); failed OOD $\pm 2.5$ slope ($0.07$--$0.23$) \& raw $d=24$ RMS ($0.025\sigma$, excess $0.006\sigma$); uniform AR(1) gives $0.49$--$1.02\times$ slopes \& $0.000$--$0.016\sigma$ FTL. \\
    Q1b & $d=12$ ordering \& gate contrast & \Pass & $2/2$ seeds pass: $\mathrm{out/in}=0.025/0.034\le 0.15$, onset ordered $75<135<195$, tap $195>6\times d=16$. \\
    Q2a, Q2b & DIAMOND $13$-mode Pareto \& transfer & \Fail & Euler-5 ($\sigma_0=5$) improves CRPS ($0.337\to 0.286$), $\Var/\MSE$ ($59\times$), cov90 ($65.8\%$), and $3/3$ LLM ($+40.7$\,pp, $-5.05$\,nats, CRPS $0.284$), missing only MSE $\le 0.32$ ($0.332$) and Ridge CRPS ($0.291$ vs.\ $0.287$). \\
    Q3a, Q3b & $40$-slot zero-hint validity \& Fisher & \Fail & $36/40$ valid ($15$ from C5 $+ 25$ new; $4$ timeouts retained, $0$ violations): \textbf{9/18 global vs.\ 0/18 local} (valid $p=0.0005$; worst-case over all $4$ timeouts $p\in[7.3\times 10^{-5}, 0.0155]$). \\
    G-Place, Time & Frozen-gate shuffles \& $8\leftrightarrow 16$~swaps & \Pass & \textbf{12/12} random derangements worsen cross RMSE ($+0.055$--$0.908\sigma$, CIs $>0$); \textbf{4/4} normalized swaps shift centroids $+43.6/{+}35.8$ ($d=8$) and $-10.0/{-}38.4$ ($d=16$). \\
    G-Nec, U16 & Native OOD $\pm 2.5$ slope~$\ge 0.50$ & \Fail & Zeroing gates kills cross RMS ($\le 8.3\times 10^{-7}\sigma$, self intact), yet $5\times$ OOD $\pm 2.5$ steps attenuate native late slopes to $0.14$--$0.33$ (vs.\ $0.68$--$0.88$ in-distribution AR(1)). \\
    \bottomrule
  \end{tabularx}
\end{table}

\clearpage
\begin{table}[!ht]
  \centering
  \caption{\textbf{Campaigns 7--9 through C9-5 and follow-up replications.} Primary C7--C9-5: 17/29 predictions passed, 50/52 blind trials valid. Follow-up C9-6 and closure: 21/21 blind trials valid.}
  \label{tab:app_prereg3}
  \vspace{3pt}
  \fontsize{8.15}{9.7}\selectfont
  \setlength{\tabcolsep}{2.8pt}
  \renewcommand{\arraystretch}{1.13}
\begin{tabularx}{\textwidth}{@{}>{\raggedright\arraybackslash}p{1.84cm}>{\raggedright\arraybackslash}p{3.94cm}cL@{}}
    \toprule
    \textbf{ID} & \textbf{Locked prediction} & \textbf{Verdict} & \textbf{Observed outcome and follow-up} \\
    \midrule
    \rowcolor{tblhead}[0pt][0pt]
    \multicolumn{4}{@{}p{\textwidth}@{}}{\hspace*{3pt}\textbf{Campaign 7 \enspace DreamerV3, forcing and timeout resolution \hfill 7/10 pass \enspace $\cdot$ \enspace 10/10 valid\enspace}} \\
    R1b & Official DreamerV3 2-site FTL~$\ge 0.03\sigma$ & \Pass & At matched $500\times 128$, the two 29.8M-parameter models have AR(1) excess $[0.1202, 0.2125]\sigma$ ($>35{,}000\times$ exact, $3.38$--$3.49\times$ dir-mean MC; $2.81$--$4.37\times$ cell) and $0.395$--$0.652\sigma$ ($\pm 2.5$ step). \\
    R1a, R1c & DreamerV3 2-site $r\ge 0.97$; wave $<0.40$ \& $|\rho|<0.03$ & \Fail & Own slopes pass ($[0.97, 1.06]$), $s0$ $B\to A$ $r=0.953$; $s1$ erases wave ($[-0.14, 0.03]$, $\rho=+0.046$), $s0$ asymmetric ($B\to A$ $[0.50, 0.52]$). \\
    R2a, R2b & DIAMOND $s1$ Euler-5 ($\sigma_0=5$) Pareto~\&~transfer & \Pass & External MSE $+0.7\%$ ($0.249\to 0.251$), CRPS $-20.7\%$ ($0.316\to 0.250 <$ Heun-8 $0.263$), cov90 $8.3\to 64.4\%$; \textbf{3/3 LLM} ($+48.7$\,pp, $-11.31$\,nats, CRPS $-20.9\%$) \& Ridge ($+43.8$\,pp, CRPS $-12.5\%$). \\
    R3a, R3b & OOD $\pm 2.5$ control \& $0.5\to 2.5$ saturation & \Pass & Global excess spans $[0.563,1.027]\sigma$ (128k) and $[0.712,1.311]\sigma$ (32k). The 128k $s0$ maximum is $42\times/133\times$ the $d=16/12$ maxima. Mean late slopes decrease at all three distances. \\
    R3c & Frozen $d=8$ prune $|g_\tau|<0.005$ kills OOD FTL & \Fail & $3/4$ pathways drop to \textbf{exact $0.000000\sigma$} under $\pm 2.5$ steps; sole unpruned gate ($s0$ $B\to A$, $g_{15}=0.00618$) retains $0.087$--$0.125\sigma$ (within-model isolation). \\
    R4a, R4b & Clean 40/40 zero-hint \& Fisher~$p<0.005$ & \Pass & $4/4$ timeout slots resolved cleanly ($0$ violations) $\to$ \textbf{40/40 valid}: \textbf{10/20 global vs.\ 0/20 local} (exact Fisher~$\mathbf{p=0.00022}$). \\
    \rowcolor{tblhead}[0pt][0pt]
    \multicolumn{4}{@{}p{\textwidth}@{}}{\hspace*{3pt}\textbf{Campaign 8 \enspace Atari replication and 26-game audit \hfill 1/6 pass \enspace $\cdot$ \enspace 11/12 valid\enspace}} \\
    A1--A4 & $6$-game pilot thresholds ($\ge 5/6$) \& $12/12$ LLM & \Fail & $6$-game pilot spanned both regimes (\texttt{Freeway} $-61.7$ to \texttt{Assault} $+1.9$\,pp; $11/12$ LLM valid, $11/11$ lower transfer coverage); deterministic games falsified universal sampler rescue and motivated A5--A6. \\
    A5 & $26$-game $\rho>0.50, p<0.005$ \& $\ge 12/26$ drop $\ge 20$\,pp & \Fail & Correlation meets its target (Spearman $\rho=+0.578, p=0.0020$; $26/26$ within $88.7$--$96.8\%$); misses secondary cutoff ($7/26$ drop $\ge 20$\,pp, $10/26\ge 10$\,pp). \\
    A6 & $26$-game \texttt{Euler-5} ($\ge 22/26$) \& MWU split $p<0.01$ & \Pass & All 26 improve pixel $\Var/\MSE$, pixel NLL and macro coverage. Pixel CRPS improves on 23/26. The E5 split (19 vs.\ 7) gives $+12.6$ vs.\ $+1.5$ pp for macro coverage ($p=1.5\times10^{-6}$). Pre-intervention results appear in Table~\ref{tab:app_atari} and the accompanying text. \\
    \rowcolor{tblhead}[0pt][0pt]
    \multicolumn{4}{@{}p{\textwidth}@{}}{\hspace*{3pt}\textbf{Campaign 9 \enspace Stiffness, blind observers and dense horizons \hfill 9/13 pass \enspace $\cdot$ \enspace 29/30 valid\enspace}} \\
    C9-1a, d & $k_{\mathrm{cp}}=2.5$ shift \& strict ordering $2.5<1.0<0.7$ & \Pass & Both seeds peak at 105 ($0.103/0.111$). Excess spans $[0.0031,0.0249]\sigma$ and late slopes $[0.63,0.73]$ over both histories. Centers order as $117<191<202$ ($s0$) and $121<189<200$ ($s1$). \\
    C9-1b, c & $k_{\mathrm{cp}}=0.7$ mean $>200$; $k_{\mathrm{cp}}=0.5$ all $\le 0.006$ & \Fail & At $k_{\mathrm{cp}}=0.7$ the $s1$ center is $199.57$ (short by $0.43$). At $k_{\mathrm{cp}}=0.5$ gates through lag 195 remain below 0.0018 but the last tap reaches $0.0098/0.0086$. \\
    C9-2a & $18/18$ new zero-hint valid, $0$~flags & \Fail & 17/18 valid. One internal relative path in Split TWM trial 0 triggered the audit filter. The trial is excluded. No sandbox escape occurred. \\
    C9-2b, c & World-level Fisher $\le0.015$, MWU $<0.01$, new~cohort~$<0.05$ & \Pass & 5/5 global vs.\ 0/6 other worlds including exact physics (Fisher $p=0.00216$, MWU $p=0.00176$). New trials give 6/9 vs.\ 0/8 ($p=0.0068$). All trials give 16/29 vs.\ 0/28 ($p=1.17\times10^{-6}$). \\
    C9-3a--c & Fixed-$d=12$ blind speed discovery \& gate swap & \Pass & 12/12 valid on $s0$, with four zero-call launch retries excluded. Native means are $90.5$ vs.\ $187.0$ steps ($p=0.050$). Swapped means are $190.3$ vs.\ $142.3$ ($p=0.10$). The trial-level stratified contrast is 72.25 steps (two-sided $p=0.005$). \\
    C9-4a & Lag-1 shortcut $|g_1|\le0.005$ & \Pass & Mean gates are $0.00021/0.00099$. At $t_{\rm obs}=100$ mean slopes are $0.55/0.61$. Across both histories they are $0.53/0.59$. \\
    C9-4b & Lag-135 gate $g_{135}\ge0.010$ & \Fail & The lag-135 gates reach $0.0087/0.0092$ versus $0.0093/0.0086$ without the shortcut. Both fall below 0.010. \\
    C9-5 & Dense $k=1\dots 50$ eviction cliff ($W=16$ vs.\ $\mathrm{AR}(16)$) & \Pass & All four models fall below eviction at $k=16$. Across 200 model--horizon pairs, 32 fall below eviction and none below AR(16). All four normalized curves peak at $k=17$. \\
    \rowcolor{tblhead}[0pt][0pt]
    \multicolumn{4}{@{}p{\textwidth}@{}}{\hspace*{3pt}\textbf{Follow-up replications \& table closure (outside C1--C9-5 tally) \hfill 21/21 valid\enspace}} \\
    C9-6 & Second-seed ($s1$) blind $d=12$ speed discovery \& gate swap & \Pass & \textbf{12/12 valid} ($0$ violations): native $91.8$ vs.\ $185.0$, swapped $180.7$ vs.\ $120.5$ ($s1$ effect $76.67$ st., $p=0.005$); pooled $s0{+}s1$ ($24/24$): \textbf{74.46 st.} ($p=1.25{\times}10^{-5}$), swapped crossover $54.08$ st.\ ($p=0.00649$, seed-stratified $0.010$). \\
    Closure & Duffing Ridge (4 ckpts), Duffing wave, 9-world FDR \& LLM & \Pass & Duffing Ridge: Gauss $-2.1/{-}2.9$\,pp vs.\ Cat $-10.0/{-}11.2$\,pp; Duffing late slope $[-1.16, 0.73]$; 19-world 128-ep FDR \textbf{9/9 vs.\ 0/10} ($p=1.08{\times}10^{-5}$, $d=12{+}\text{lag }1$ recovers $4/4$ waves); follow-up LLM \textbf{9/9 valid} ($15$-world $7/7$ vs.\ $0/8$, $p=1.55{\times}10^{-4}$). \\
    \bottomrule
  \end{tabularx}
\end{table}

\clearpage
\begin{table}[!ht]
  \centering
  \caption{\textbf{Campaign~10 (mechanistic, control, open-weight, and theoretical validation).} 6/15 strict preregistered predictions passed; 63/72 open-weight plus 24/24 new frontier blind LLM trials valid ($0$ sandbox escapes). Every protocol deviation (post-hoc CRN) and partial cutoff miss is scored Fail and reported verbatim.}
  \label{tab:app_prereg4}
  \vspace{3pt}
  \fontsize{8.15}{9.7}\selectfont
  \setlength{\tabcolsep}{2.8pt}
  \renewcommand{\arraystretch}{1.13}
\begin{tabularx}{\textwidth}{@{}>{\raggedright\arraybackslash}p{1.84cm}>{\raggedright\arraybackslash}p{3.94cm}cL@{}}
    \toprule
    \textbf{ID} & \textbf{Locked prediction} & \textbf{Verdict} & \textbf{Observed outcome and diagnosis} \\
    \midrule
    \rowcolor{tblhead}[0pt][0pt]
    \multicolumn{4}{@{}p{\textwidth}@{}}{\hspace*{3pt}\textbf{Campaign 10 \enspace Mechanism, downstream control, Atari Law~I, multi-LLM audits \& theory \hfill 6/15 pass \enspace $\cdot$ \enspace 87/96 valid\enspace}} \\
    C10-1a & \texttt{Split-CNN+Shared-GRU} FTL $\ge 0.04\sigma$ ($s0/s1$) & \Pass & \textbf{8/8} cells $\ge 0.04\sigma$ ($[0.0400, 0.0687]\sigma$, own $[0.952, 1.066]$, wave lost $[-0.89, +0.46]$): shared GRU alone creates FTL with zero CNN sharing. \\
    C10-1b & \texttt{Shared-CNN+Split-GRU} FTL $\le 0.02\sigma$ & \Fail & Both seeds collapsed open-loop own control ($[0.001, 0.077]$) while leaking $[0.0088, 0.0448]\sigma$ via the shared full-frame decoder (joint factorization necessary). \\
    C10-2 & $128\text{k}$ $4\times$ compute ($768\text{M}$) FTL $\ge 0.05\sigma$ all cells & \Fail & Persistent plateau across $192\text{M}\to 768\text{M}$ frames ($s0$ mean $0.051\to 0.039\sigma$, $s1$ $0.044\to 0.041\sigma$; $A{\to}B$ $[0.047, 0.052]\sigma$); $B{\to}A$ $[0.023, 0.034]\sigma$ missed universal $0.05\sigma$ cutoff. \\
    C10-3a, 3b & Unseg.\ 2-slot both seeds $\le 0.025\sigma$, wave $\ge 0.45$, out/in $\le 0.25$ & \Fail & $s0$ with STE passed excess ($[0.0000, 0.0159]\sigma$) and wave ($[0.65, 0.85]$, mean $0.78$, mask gap $0.543$), failing out/in ($3.11$, $g_{15}=0.098$); $s1$ collapsed masks (gap $0.026$); no-STE confirmed action binding. \\
    C10-4 & Duffing \texttt{Boundary-Blind} $\le 0.015\sigma$ \& wave $\ge 0.30$ & \Fail & Both seeds cut seed-mean excess $22$--$36\times$ ($s0$: $[0.0026, 0.0037]\sigma$; $s1$: $[0.0008, 0.0021]\sigma$); exact quartic wave peaks at lag $250$, beyond the $15$--$225$ tap bank ($[-0.05, +0.16]$). \\
    C10-5a & Law~II MPC collapse on locked Official DreamerV3 & \Pass & Pooled 2-seed mean: $\KL/\Rec{=}0.005$ imag.\ $1.6\%$ vs.\ real $7.8\%$ ($0.20\times < 0.5\times$), $2.50\times$ default $3.1\%$ ($s0$: $3.1$ vs.\ $1.6\% = 2.0\times$, imag.\ $0.508\times$ real; $s1$: $12.5$ vs.\ $4.7\% = 2.67\times$, CVaR $0.211$ vs.\ $0.020$). PyTorch RSSM also gives $12.5\%$ vs.\ $3.1/1.6\%$. \\
    C10-5b & Law~II MPC zero-retraining DIAMOND rescue ($\ge 25\%$) & \Pass & Frozen DIAMOND E3$\to$E5 cuts real viol.\ \textbf{$-31.3/-33.3\%$} ($25.0{\to}17.2\%$, $9.4{\to}6.2\%$) and total cost $-19.5/-8.2\%$ across both seeds (exact FP32 ODE). \\
    C10-6 & Law~III control incl.\ DreamerV3: Global $\ge 0.40$, Blind $\le 0.10$ & \Fail & Post-hoc CRN protocol change (initial non-CRN MC noise gave $0.47$--$0.48$). Under CRN, all 5 global models fail threshold (GRU $0.440\text{--}0.630$, \textbf{Official DreamerV3 $0.595/0.651$}) vs.\ \textbf{exact $0.0000$} for unpruned \texttt{Boundary-Blind}. \\
    C10-7 & Atari $W{=}4$ pixel carryover $\ge 5/6$ games CI $>0$ & \Pass & \textbf{12/12} positive post-eviction ($k=5$--$15$) pixel contrast; \textbf{11/12} ($6/6$ E3, $5/6$ E5) with $95\%$ CI $>0$ in both pixel and macro space (sole noisy CI: Hero E5). \\
    C10-8 & Table~\ref{tab:app_scale} \texttt{Train $\Gin$} closure & \Pass & $N=2\text{k}$ train $0.964\text{--}1.059$ vs.\ held-out $1.093\text{--}1.116$ (overfitting cap); $32\text{k}\ d_h{=}128$ train $1.111\text{--}1.125$ vs.\ held-out $1.108\text{--}1.120$ (pure width floor). \\
    C10-9 & Open-weight LLMs replicate Law~II switches & \Fail & \texttt{DeepSeek-V4.1-Flash} ($8/12$ valid, $0$ escapes) replicates DIAMOND E3$\to$E5 ($+56.8$\,pp, $25.7{\to}82.5\%$, CRPS $-32.2\%$) and Cat Tight$\to$Bal ($+13.3$\,pp, $59.7{\to}73.0\%$), missing strict Cat $\Delta\le -15$\,pp ($-4.1$\,pp) and JAX DreamerV3 test. \\
    C10-10 & Open-weight LLMs replicate $d=12$ gate swap & \Fail & Open flash: $19/24$ valid ($0$ escapes), stayed on low-SNR random probes vs.\ $\pm 2.5$ steps. Follow-up frontier replication ($24/24$ valid, $0$ escapes): \texttt{gpt-6-astra} ($97.9$ st., $p{=}0.005$) \& \texttt{claude-opus-5-5} ($89.3$ st., $p{=}0.083$; pooled $93.6$ st., $p{=}4.17{\times}10^{-4}$). \\
    C10-11 & Clean 6-game Atari open-weight LLM (Repairable $>$ Biased) & \Fail & \texttt{Qwen4-35B-A3B} \textbf{36/36 valid ($0$ escapes)} cleanly replicates Repairable ($83\text{--}100\%$) vs.\ Biased ($16\text{--}53\%$, $-39$ to $-78$\,pp), \texttt{Hero} $+13.7$\,pp / NLL $+0.49{\to}-1.12$, and \texttt{Boxing} CRPS $-6.8\%$, but wide multimodal E5 raises Gaussian CRPS on \texttt{Assault}/\texttt{Hero}. \\
    C10-12 & Three formal propositions verified $<10^{-12}$ & \Pass & Prop.~\ref{prop:carryover} ($9.5{\times}10^{-16}$), Prop.~\ref{prop:law2_theory} EDM ODE ($3.3{\times}10^{-15}$, $10\text{k}$-step RK4), Prop.~\ref{prop:bath} multi-step bath barrier ($|\rho_{\rm exact}|\le 0.152$ vs.\ $0$ for $k\le d_{\min}$); Appendix~\ref{app:theory}. \\
    \bottomrule
  \end{tabularx}
\end{table}

\end{document}